\documentclass[10pt,twocolumn,letterpaper]{article}

\usepackage[pagenumbers]{cvpr} %

\usepackage{cuted} %

\usepackage{currfile} %

\usepackage{caption} %
\usepackage{placeins} %
\usepackage{colortbl}   %
\definecolor{tabhead}{HTML}{EEF1F6}    %
\definecolor{tabgroup}{HTML}{F6F7F9}   %
\definecolor{tabours}{HTML}{E5EEFC}    %
\definecolor{tabbase}{HTML}{FBEFE2}    %
\definecolor{tabbest}{HTML}{BFE3C6}    %
\definecolor{tabsecond}{HTML}{E3F3E6}  %
\definecolor{tabtext}{HTML}{3B4A5A}    %
\newcommand{\best}[1]{\cellcolor{tabbest}\textbf{#1}}
\newcommand{\second}[1]{\cellcolor{tabsecond}#1}
\newcommand{\headcol}[1]{\textcolor{tabtext}{\textbf{#1}}}
\newcommand{\headgroup}[1]{\textcolor{tabtext}{\textsc{#1}}}
\newcommand{\grouplabel}[1]{\textcolor{tabtext}{\textit{#1}}}
\newcommand{\tablesetup}{\setlength{\aboverulesep}{0pt}\setlength{\belowrulesep}{0pt}%
  \setlength{\extrarowheight}{1.5pt}\renewcommand{\arraystretch}{1.12}}

\usepackage{soul}
\usepackage{microtype}
\usepackage{comment}

\newcommand{\name}{Program2Video\xspace}
\newcommand{\prog}{\mathcal{P}}          %
\newcommand{\cam}{\mathcal{C}}           %
\newcommand{\state}{\mathbf{s}}          %
\newcommand{\kf}{\mathcal{K}}            %
\newcommand{\hue}{\mathbf{h}}            %
\newcommand{\orient}{\mathbf{o}}         %
\newcommand{\focal}{\gamma}              %
\newcommand{\proj}{\pi}                  %
\newcommand{\warp}{\omega}               %
\newcommand{\op}{\tau}                   %
\newcommand{\raster}{\mathcal{R}}        %
\newcommand{\gen}{\mathcal{G}}           %
\newcommand{\agent}{\mathcal{A}}         %
\newcommand{\plan}{\mathcal{S}}          %
\newcommand{\ctrl}{\mathbf{c}}           %
\newcommand{\vid}{\mathbf{x}}            %
\newcommand{\vae}{\mathcal{V}}           %

\newcommand{\src}{\mathcal{D}}               %
\newcommand{\compile}{\operatorname{compile}} %

\newcommand{\para}[1]{\medskip\noindent\textbf{#1}}

\newcommand{\nAuthScenes}{50}

\newcommand{\nRealItems}{150}

\newcommand{\nMGClips}{150}
\newcommand{\nMGTemplates}{64}

\newcommand{\nStudyItems}{15}
\newcommand{\nEditItems}{52}

\definecolor{cvprblue}{rgb}{0.21,0.49,0.74}
\usepackage[pagebackref,breaklinks,colorlinks,allcolors=cvprblue]{hyperref}

\def\confName{CVPR}
\def\confYear{2027}

\title{\name: Visual Programs as a Unified Vocabulary \\for Controllable Video Generation}

\author{
Niladri Shekhar Dutt$^{1,2,*}$ \quad
Hyeonho Jeong$^{1}$ \quad
Niloy J. Mitra$^{1,2}$ \quad
Jakub Fiser$^{1}$ \\[4pt]
$^{1}$Adobe Research \qquad $^{2}$University College London \\[4pt]
\href{https://program2video.github.io}{\text{program2video.github.io}}
}



\begin{document}

\maketitle
\renewcommand{\thefootnote}{\fnsymbol{footnote}}
\footnotetext[1]{Work done during an internship at Adobe Research.}
\renewcommand{\thefootnote}{\arabic{footnote}}

\begin{strip}
\centering
\vspace{-4em}
\includegraphics[width=\textwidth]{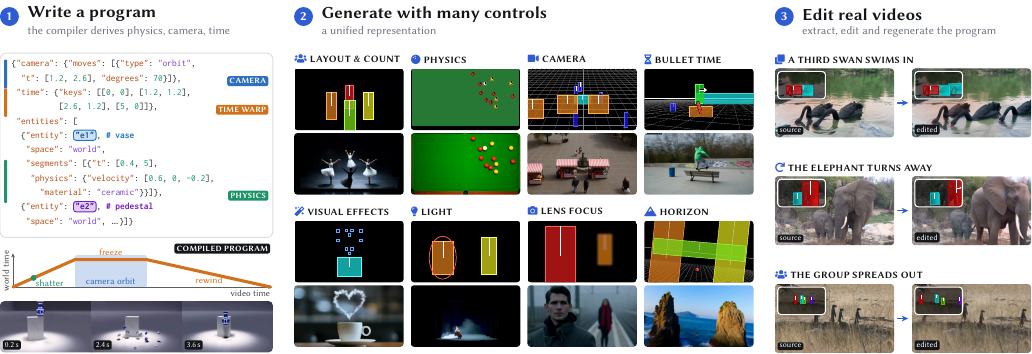}
\captionsetup{hypcap=false}
\captionof{figure}{\textbf{Program2Video: Programmatically generate and edit real videos.} \textbf{(1)}~A short program declares entities, a camera orbit, a time warp and a physics event. The compiler resolves them into one world-time schedule (shatter, freeze and orbit, rewind), rasterizes it as a control video, and the model generates the frames below. \textbf{(2)}~The same representation exposes varied controls over layout and count, physics, camera motion, bullet time, visual effects, light, lens focus and horizon; each tile shows the rasterized control over the generated frame. All are produced by one model trained only on motion-graphics templates. \textbf{(3)}~For a real video, we extract its program, make edits such as adding an entity, reversing its facing or spreading a group, and regenerate.}
\captionsetup{hypcap=true}
\label{fig:\currfilebase}%
\end{strip}

\begin{abstract}
Precise spatiotemporal control is essential for creative video generation, yet text and image prompts leave layout, motion, and timing largely underspecified. Denser controls such as point tracks or 3D proxies over time are hard to author and edit predictably when several objects move together. We argue that a control representation should (i)~encode multiple factors (such as identity, location, motion, timing, stacking order, and camera movement) in a unified control space that can be used to supervise a video generator,  and (ii)~be easy for users and LLM agents to author and revise predictably. We introduce \name, which controls video with compact visual programs written in our domain-specific language~(DSL), from which a compiler computes the motion.
The compiled program is rasterized into a control video that can be previewed and edited before a video model is invoked. Heterogeneous controls compile into one shared vocabulary and can be combined, and users edit the programs directly, either as text or through an interactive control UI.
For training, we extract keyframes from augmented professional motion-graphics templates, whose deterministic execution gives the exact geometry and timing of every entity, and fine-tune a pretrained video diffusion transformer with low-rank adapters. Trained solely on motion graphics, the model follows these programs more closely than existing controls, including on realistic videos and editing. 
On realistic and motion-graphics benchmarks with exact spatiotemporal references, \name achieves better geometric and temporal accuracy than multiple baselines and commonly used input representations, which a user study and a VLM judge additionally confirm. On Physics-IQ Verified, it lifts the base model Wan 2.2 by +12 pts. The code and benchmarks will be released upon acceptance.

\end{abstract}

\section{Introduction}
\label{sec:intro}

Video generation models produce convincing footage from text or images, but give users limited control over when and how things move. A prompt such as ``two cars cross an intersection, the red one first'' leaves the paths, speeds, timing and occlusion order to the model, and a new seed usually gives a different arrangement.
The problem grows with the number of moving elements. An artist may want objects to spiral inward while rotating, pulse in synchrony, or swap places while passing each other. Such motion needs an explicit specification that the user can check and revise \textit{before} generating, and reuse with different visual content.

Recent work gives video generators more direct motion controls. Point trajectories~\cite{geng2025motionprompting} and coarse 3D proxies~\cite{bhat2026loosecontrolvideo} guide object and camera motion, and language-driven planners~\cite{kizil2026lamp,liao2025motionagent,kizil2026auteur} turn a text request into such controls.
These controls describe object movement but leave the coordination between objects to the user, and each covers only some axes of control. %
We focus on authoring this coordination, i.e., how the transformations of several elements unfold together, how their timings relate, and which element is in front when they overlap. 
Learning to follow such coordination requires supervision of each element's path and timing, which tracks estimated from natural videos can only approximate.

We show that many kinds of video control can be compiled into a common vocabulary of persistent entities whose states change over time. We use \textit{motion graphics} as both the representation and the source of training data. A motion-graphics composition is a layered timeline in which graphical elements are animated through keyframed transformations and stacked in an order that can change. Written as a program, such a composition is explicit for both a person and an LLM to read and edit, and can be previewed \textit{before} any video is generated.
The program moves simple proxies such as 2D boxes and polygons, so motion is authored separately from the appearance of the subjects and from their secondary motion, such as the legs of a dog whose box crosses the frame.
Rendering professional motion-graphics templates gives videos paired with their exact transformations and timing. Our hypothesis is that \textit{motion authored on these proxies can guide the generation and editing of realistic scenes, while preserving the intended spatiotemporal effects}.

We present \name, where an LLM agent writes a visual program in our domain-specific language~(DSL) from a text request for video generation. The compiler expands it into keyframes of persistent entities and reports contacts and errors that the agent checks against its plan. Rasterizing the keyframes gives a control video, which is the preview the agent and the user see, and the user can change the program in an interactive editor.
We adapt Wan2.2-Fun-Control~\cite{wan2025wan,videoxfun2025} with low-rank adapters trained on control videos and renders of motion-graphics templates. Text tagged with each entity's color describes what the entity is, and the model generates from text alone or from a start image (\Cref{fig:teaser}).

We evaluate on realistic videos and motion-graphics templates with ground truth along with physics benchmarks. We compare with video models trained on real videos, VACE~\cite{jiang2025vace}, Fun-Control~\cite{videoxfun2025} and LCV~\cite{bhat2026loosecontrolvideo}, and with the same model fine-tuned on our data with text or box inputs. \name places entities and times their actions most accurately on both benchmarks (\Cref{tab:eval-real,tab:mgbench}). One-factor edits succeed more often with our representation than with boxes (\Cref{tab:edits}), and our DSL and compiler substantially simplify control-video authoring for LLMs (\Cref{tab:authoring}). Finally, a VLM judge and a user study show strong preference for our results (\Cref{tab:preference}).

\textit{Our contributions are}:
\begin{itemize}
    \item visual programs as a control vocabulary that unifies layout, timing, rotation, depth, camera motion and physical events of multiple entities in one control video, and a video model adapted to follow it, including user-input video editing;
    \item a DSL and compiler with which a user or an LLM agent writes and edits programs, so that physics, camera projection, and occlusion follow from a few predictable choices;
    \item training data extracted from professional motion-graphics templates, which pairs rendered videos with their exact keyframes, and an evaluation of control, edits and authoring on motion graphics and realistic videos.
\end{itemize}

\section{Related Work}
\label{sec:related}

\para{Geometric controls for video generation.}
Point trajectories control object and camera motion in image-to-video synthesis and video-to-video editing~\cite{geng2025motionprompting,lee2026editbytrack,burgert2026motionv2v, jeong2025track4gen}, and bounding boxes give coarser object-level constraints~\cite{wang2024boximator, jeong2023ground, chhatre2026trajectorymover}.
LCV uses oriented 3D boxes as blocking proxies, and Diffusion-as-Shader uses 3D tracking videos for mesh animation, motion transfer, and camera and object control~\cite{bhat2026loosecontrolvideo, gu2025diffusionasshader}.
These representations guide motion precisely, but coordinating several transformations and their timing is left to the user~\cite{bhat2026loosecontrolvideo}, and the control signal is hard to write or edit from text, especially in 3D. Our programs are readable yet precise and compile to one editable control video.

\para{Temporal and relational video control.}
MinT and TIE associate event descriptions with temporal intervals~\cite{wu2025mint,shu2026tie}, and CineOrchestra conditions subjects, events, camera behavior and shot transitions with timestamps~\cite{girish2026cineorchestra}; the controls remain hard to author. In our programs, transform curves, scheduling and layer order fix the timing and visibility of each entity, and the generator is trained to preserve them.

\para{Language-guided motion planning and control.}
LLM-based planners automate the construction of motion controls.
MotionAgent translates text descriptions of object and camera motion into motion fields~\cite{liao2025motionagent}, VideoDirectorGPT plans scenes and layouts with an LLM before synthesis~\cite{lin2024videodirectorgpt}, LAMP writes programs in a camera DSL and converts them to 3D trajectories and control clips for a pretrained generator~\cite{kizil2026lamp}, and CinemaTraj grounds an LLM agent in a 3D scene graph to produce parametric camera trajectories~\cite{li2026cinematraj}.
Our programs also coordinate the transformations, timing and layer order of many entities, and the video model is trained with exact supervision of our proposed vocabulary.

\begin{figure*}[!t]
    \centering
    \includegraphics[width=\textwidth]{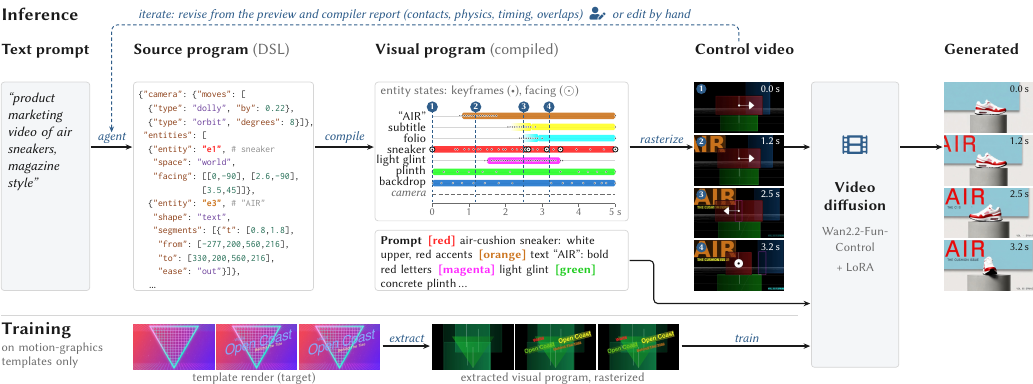}
    \caption{\textbf{Overview of \name.} \emph{Inference} (top): an LLM agent writes a visual program in our DSL from a text prompt, the compiler expands it into keyframes, and the rasterizer draws them as a control video. The agent revises the program from this preview and the compiler report, and a user can edit it by hand. A video diffusion model generates the output video from the control video and a prompt that names each entity by its color. \emph{Training} (bottom): keyframes extracted exactly from motion-graphics templates are rasterized in the same way, and LoRAs learn to map control video and prompt to the rendered template.}
    \label{fig:overview}
\end{figure*}

\para{Motion graphics authoring and effects.}
LLMs also synthesize editable graphical animations. LogoMotion and MG-Gen generate animation code from layered visual content~\cite{liu2025logomotion,shirakawa2025mggen}, MoVer verifies spatial and temporal properties during animation synthesis~\cite{ma2025mover}, LottieGPT and OmniLottie generate editable vector animations~\cite{chen2026lottiegpt,yang2026omnilottie}, and KineTy generates kinetic typography~\cite{park2024kinety}. %
VFX Creator and Omni-Effects offer spatial, temporal or multi-effect conditioning of generated effects~\cite{liu2025vfxcreator,mao2026omnieffects}. 
We use motion graphics instead as exact supervision for a general video generator, and their (code) structure keeps the controls readable and editable.

\section{Method}
\label{sec:method}

\subsection{Overview}
\label{sec:overview}
We control a video generator along many axes using a unified vocabulary. Control is expressed as a \emph{visual program} in our DSL, specifying persistent entities and their timed actions (\Cref{sec:language}).
It should be
(i)~\emph{expressive}, covering layout, timing, motion, orientation, depth, camera motion and physical events;
(ii)~\emph{exact}, so that training videos can be paired with the ground-truth keyframes that produced them (\Cref{sec:mgsource}); and
(iii)~\emph{easy to author, understand and edit} by users and LLMs.
The program is the interface between an LLM that plans the scene and a video model that acts as a \emph{renderer} of the plan. Video models encode the geometry of the visible world~\cite{wang2026genception} but not how physical events unfold~\cite{motamed2025physicsiq,kang2025howfar}, so a compiler computes physical motion with simple proxies (\Cref{sec:compile}) and the video model follows it.

Given a text request $q$, an LLM agent $\agent$ writes a visual program $\src$ in our DSL~(\Cref{sec:language}). A compiler expands $\src$ into keyframes $\prog$, the image-plane states of every entity (\Cref{sec:vocabulary}). A rasterizer $\raster$ draws $\prog$ as a control video $\ctrl$, and a video diffusion model $\gen$ generates the output video $\vid$ from $\ctrl$ and a text prompt $y$ (\Cref{fig:overview}), where $\gen$ is learned,
\begin{equation} \label{eq:pipeline} \src\!:=\!\agent(q),\quad \prog\!:=\!\compile(\src),\quad \vid\!:=\!\gen\!\big(\raster(\prog),y\big). \end{equation}

\subsection{Motion Graphics as a Source of Controlled Data} \label{sec:mgsource} 
Training a video model to follow control videos requires rendered videos paired with accurate spatiotemporal controls. In natural videos, layout, depth order, and camera motion must be estimated from pixels, often unreliably under complex motion. Motion graphics provide these controls directly. During rendering, we record each entity's trajectory, timing, shape, stacking order, and effects, using an identity color pass to obtain exact positions and visibility. We also vary template parameters to produce new clips (\Cref{supp:mgdata}). \textit{Crucially, source templates provide supervision that is hard to capture from natural videos, including exact spin, time-varying order under occlusion, complex motion trajectories, orientation, and the states of multiple parts belonging to one persistent entity.} Templates with 3D layers under moving cameras and rigged characters give exact camera projections and out-of-plane facing, so 3D cues are supervised too (\Cref{supp:mgdata,supp:rasterization}). Trained only on motion graphics, our model generalizes to realistic and cinematic videos (\Cref{tab:eval-real}).

\subsection{A Language for Visual Programs}
\label{sec:language}
Keyframes describe every entity at every frame, which makes them a precise control signal for the video model but a tedious one to author. A five-second shot of a ball striking three pins has 1{,}944 per-frame state values, most of which follow from a few creative choices, such as where the ball is thrown, how fast, and where the camera stands. In our DSL, the author writes only these actions, and a deterministic compiler derives the keyframes from them (\Cref{sec:compile}). With the DSL, LLMs get camera moves and collisions right more often than with keyframes (\Cref{sec:eval-authoring}). The DSL sits between text, which leaves open where and when entities act, and keyframes, which fix every frame, and it compiles to the keyframed form of motion graphics (\Cref{sec:mgsource}).
\begin{figure}[b!]
\centering
\includegraphics[width=\linewidth]{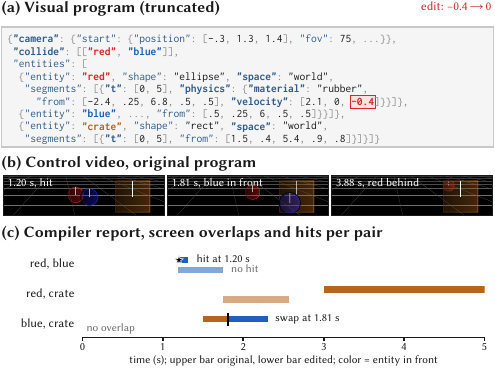}
\vspace{-1.5em}
\caption{\textbf{A visual program and the consequences the compiler derives from it.} (a)~Two balls in a collision group and a static crate, placed in the world (truncated). (b)~Control video. (c)~Compiler report describing when entities overlap on screen, which is in front, when the order swaps, and when they hit. Changing one velocity component (red box) makes the red ball miss, so the report shows no hit, and the blue ball no longer moves in front of the crate.}
\label{fig:dsl}
\vspace{-1em}
\end{figure}

\para{Programs.}
A program and each of its actions $a_k \in \mathcal{A}$ are
\begin{equation}
\label{eq:source}
\src := (\mathcal{E}, \mathcal{A}, \cam, \warp), \quad a_k := \big(i_k, [t_0^k, t_1^k], \kappa_k, \boldsymbol{\lambda}_k\big).
\end{equation}
Each entity $e_i \in \mathcal{E}$ is placed either on the screen in pixels or in the world in meters, and has a shape and, for physics, a material. Action $a_k$ applies an operator of type $\kappa_k$, such as move, spin, orbit, face, reorder or simulate, with parameters $\boldsymbol{\lambda}_k$ to entity $e_{i_k}$ over an interval in seconds. The camera $\cam$ is a sequence of timed moves, such as a dolly, a pan or an orbit, and the time warp $\warp$ maps video time to world time for all entities, optionally followed by a per-entity warp, $\warp_i := \warp_i^{e} \circ \warp$ (\Cref{fig:dsl}a). Action intervals are in world time and camera moves in video time.

An action records the intent of the author and leaves its consequences to the compiler. A physical action gives an initial state, a velocity and a material, and the compiler determines how the object bounces, rolls or breaks; a camera move gives a type, an amount, and an interval, and the compiler projects every world entity through it. In our evaluation, a program is typically 5--17$\times$ smaller than its keyframes and 30--50$\times$ smaller than the per-frame states.

\begin{figure*}[t]
\centering
\includegraphics[width=\textwidth]{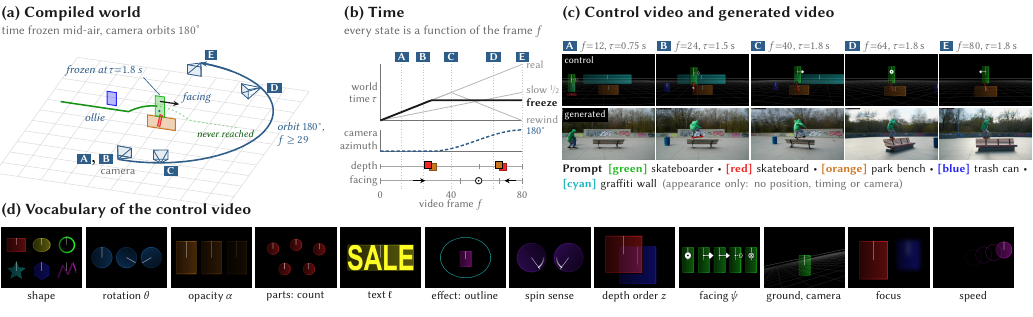}
\caption{\textbf{The control space of \name.} (a)~Time freezes with the skater mid-air ($\tau = 1.8$\,s) while the camera orbits $180^\circ$ around him; world time $\tau$ and video frame $f$ are separate clocks. (b)~Every state is a function of the frame: time warp, camera azimuth, depth order of board and bench, and facing of the skater. (c)~Control frames as the model receives them, and the output video. (d)~Each term of the vocabulary has its own rasterization (full list in \Cref{supp:rasterization}).}
\label{fig:controlspace}
\end{figure*}

\para{Relations and derived consequences.}
Actions can refer to other entities. An entity can face another or pass behind it from a given time on, entities in a collision group collide, and the camera can orbit or track an entity. The compiler derives the outcome of each relation, so it holds when either entity is edited, and edits propagate only along stated relations. For every pair of entities, the compiler also reports when they overlap on screen, which entity is in front, when this order swaps, how long one is fully hidden and when they hit (\Cref{fig:dsl}c). A screen overlap and a contact look the same in the image plane but differ in the program, as for the edited red ball in \Cref{fig:dsl}. The agent checks this report against its plan instead of reading consequences off the control video. Evaluating entities, camera and time jointly also yields compound effects such as bullet time, a freeze of world time during a camera orbit.

\para{Editing.}
Each decision of the author appears once in the program $\src$, so an edit changes a single action and the compiler propagates it to every frame compared to per-frame controls. In \Cref{fig:dsl}, one changed number removes the hit and the depth swap that followed from it. With the prompt and seed fixed, an edited program differs from the original in one factor and its stated consequences, so the effect of an edit can be measured (\Cref{sec:eval-edits}).

\subsection{From Programs to Control Videos} %
\label{sec:compile}

\para{Compilation.}
The compiler evaluates every action at every frame and composes the results into dense trajectories. An action that moves a part from state $\mathbf{q}_a$ to $\mathbf{q}_b$ over the world-time interval $[t_0,t_1]$ yields, for $\warp_i(f) \in [t_0, t_1]$,
\begin{equation}
\label{eq:action}
\mathbf{q}_{ij}(f) := \big(1-e(u)\big)\,\mathbf{q}_a + e(u)\,\mathbf{q}_b, \quad u := \frac{\warp_i(f)-t_0}{t_1-t_0},
\end{equation}
where $\mathbf{q}$ is the screen state $\state$ or the world state $\mathbf{X}$, the easing $e$, with $e(0)=0$ and $e(1)=1$, shapes speed within the action, and $\warp_i$ maps output frame $f$ to the world time of entity $e_i$; its rate is zero in a freeze, negative in a rewind, and below or above one in slow motion or a time-lapse. Each part follows one action at a time, spin adds to $\theta$, and facing, depth and blur have their own keys, making actions composable on different channels. The compiler then reduces each trajectory to a compact set of keyframes within a per-channel tolerance (\Cref{supp:compilation}).
The report adds validation errors and motion statistics, so the agent can catch consequences it did not anticipate before any video is generated.

Physical actions need no keyframes. The author sets a velocity, a material and a collision group, and the compiler computes the motion of sphere proxies under gravity with per-material constants, including bounces, contacts within the group and the shattering of breakable materials into fragments, which become new parts of the same entity (\Cref{supp:physics}). The shattering vase of \Cref{fig:teaser} is a single simulate action, and its freeze and rewind come from the time warp $\warp$, which the fragments share. Physics is solved on the shared world clock before warping, and the video model follows the rasterized trajectories without simulating physics itself. For a world-space part with state $\mathbf{X}_{ij}(t) := (X, Y, Z, W, H, \theta, \alpha)$ at world time $t$ and a camera $\cam(f)$ at frame $f$, the compiler computes
\begin{equation}
\label{eq:project}
\state_{ij}(f) := \proj_{\cam(f)}\big(\mathbf{X}_{ij}(\warp_i(f))\big),
\end{equation}
where $\proj$ projects the part as a billboard facing the camera (\Cref{supp:compilation}). The projection also gives the camera depth, which determines the depth rank and camera-relative facing providing perspective scaling and parallax.

\subsection{Control Vocabulary}
\label{sec:vocabulary}

\begin{table*}[t]
  \centering
  \tablesetup
  \small
  \caption{\textbf{Comparison and representation ablation on \nRealItems{} realistic scenes.} Each video is tracked and compared with the control its method received. Boxes learned from motion graphics already outperform models trained on real video, and \name leads on most metrics, at visual quality (VBench~\cite{huang2024vbench}) comparable to the other models. Both the training data and the representation contribute to the gains.}
  \setlength{\tabcolsep}{3.5pt}
  \resizebox{\linewidth}{!}{%
  \begin{tabular}{@{}llccccccccccc@{}}
    \toprule
    \rowcolor{tabhead} & & \multicolumn{1}{c}{\headgroup{Space}} & \multicolumn{2}{c}{\headgroup{Motion}} & \multicolumn{3}{c}{\headgroup{Time}} & \multicolumn{3}{c}{\headgroup{Geometry}} & \multicolumn{2}{c}{\headgroup{Quality}} \\
    \cmidrule(lr){3-3} \cmidrule(lr){4-5} \cmidrule(lr){6-8} \cmidrule(lr){9-11} \cmidrule(lr){12-13}
    \rowcolor{tabhead}\headcol{Method} & \headcol{Input representation} & \headcol{mIoU}$\uparrow$ & \headcol{Path}$\downarrow$ & \headcol{Direction}$\uparrow$ & \headcol{Onset (s)}$\downarrow$ & \headcol{Timing (s)}$\downarrow$ & \headcol{Order}$\uparrow$ & \headcol{Spin}$\uparrow$ & \headcol{Z-order}$\uparrow$ & \headcol{Persist}$\uparrow$ & \headcol{Aesthetics}$\uparrow$ & \headcol{Imaging}$\uparrow$ \\
    \midrule
    \rowcolor{tabgroup}\multicolumn{13}{@{}l}{\grouplabel{Trained on real videos}} \\
    Wan2.2-T2V~\cite{wan2025wan} & Dense text + timeline & 0.135 & 15.27 & 0.469 & 0.69 & 0.70 & 0.529 & 0.401 & 0.008 & 0.076 & \second{0.601} & \best{0.700} \\
    VACE~\cite{jiang2025vace} & Object boxes & 0.347 & 9.27 & 0.726 & 0.48 & 0.35 & 0.728 & 0.185 & 0.219 & 0.567 & 0.575 & 0.664 \\
    Fun-Control~\cite{videoxfun2025} & Object boxes & 0.235 & 10.73 & 0.634 & 0.49 & 0.43 & 0.621 & 0.123 & 0.188 & 0.504 & 0.503 & 0.543 \\
    LooseControlVideo~\cite{bhat2026loosecontrolvideo} & Oriented 3D boxes (DNOCS) & 0.355 & 7.60 & 0.786 & 0.40 & 0.27 & 0.750 & \best{0.667} & 0.281 & 0.520 & \best{0.607} & \second{0.698} \\
    VACE~\cite{jiang2025vace} & Optical flow & 0.357 & 7.84 & 0.856 & 0.37 & 0.24 & 0.814 & 0.452 & 0.274 & 0.673 & 0.556 & 0.656 \\
    \midrule
    \rowcolor{tabgroup}\multicolumn{13}{@{}l}{\grouplabel{Fine-tuned on our motion graphics dataset}} \\
    Fun-Control~\cite{videoxfun2025} & Dense text + timeline & 0.132 & 16.00 & 0.365 & 0.64 & 0.74 & 0.513 & 0.275 & 0.015 & 0.033 & 0.585 & 0.671 \\
    Fun-Control~\cite{videoxfun2025} & Text with box coordinates + timeline & 0.126 & 16.54 & 0.382 & 0.70 & 0.73 & 0.492 & 0.355 & 0.021 & 0.047 & 0.582 & 0.666 \\
    Fun-Control~\cite{videoxfun2025} & Translucent colored object boxes & \second{0.487} & \second{5.16} & \second{0.852} & \second{0.29} & \second{0.22} & \second{0.825} & 0.269 & \second{0.437} & \best{0.866} & 0.581 & 0.651 \\
    \rowcolor{tabours}\textbf{\name (ours)} & Visual programs & \best{0.531} & \best{3.93} & \best{0.904} & \best{0.24} & \best{0.16} & \best{0.882} & \second{0.577} & \best{0.483} & \second{0.844} & 0.586 & 0.648 \\
    \bottomrule
  \end{tabular}}
  \label{tab:eval-real}
\end{table*}

The keyframes specify which entities are present, where they are and when they act, and delegate appearance to the text prompt and the generative prior. Their vocabulary consists of persistent entities with time-varying image-plane states, augmented with depth order and facing, which spatial extent alone cannot express (\Cref{fig:controlspace}). Entities live on the screen, like motion-graphics layers, or in a 3D world that the compiler projects through the camera (\Cref{eq:project}), so physics, time warps and camera motion reach the model only as the motion they induce, which it interprets in 3D. %

\para{Entities and states.}
The keyframes $\prog := \{e_i\}_{i=1}^{N}$ describe a set of entities. An entity is an object perceived as a single unit, whose identity persists through motion, occlusion and cuts. Each entity carries an identity color $\hue_i$, a primitive shape, an optional text string $\ell_i$ and one or more parts $p_{ij}$, which represent replicated instances or coarse articulation under a shared identity. At frame $f$, each part has the state
\begin{equation}
\label{eq:state}
\state_{ij}(f) := (x, y, w, h, \theta, \alpha),
\end{equation}
comprising its center, size, image-plane rotation and opacity. The rasterizer draws each part as a translucent, outlined primitive in the color of its entity, with a mark for rotation, and text as its glyphs. The text prompt describes each entity by binding its color, \eg, ``[red] woman in a yellow raincoat''

\para{Time.}
States are stored as keyframes and interpolated linearly. A part exists only between its first and last keyframe and while its opacity is positive. Keyframe intervals define onsets, durations, and the order of events, disjoint intervals of one entity's parts define cuts, and keyframe spacing defines speed and easing. Compilation adaptively places keyframes.

\para{Depth.}
Boxes alone do not say which of two overlapping entities is in front. A depth rank $z_i(f)$ specifies the compositing order, with smaller ranks in front, so that overlapping entities coexist and an occluded entity retains its state. The program, rather than the generator, therefore determines where an occluded entity reappears. In motion graphics, the rank is the stacking order of layers, whereas in compiled world-space scenes it is derived from camera depth. The rasterizer composites entities from back to front, so occluded regions stay visible through translucent fills.

\para{Direction and facing.}
In-plane rotation does not determine whether an entity faces toward or away from the viewer. A facing $\orient_i(f) := (\psi_i(f), \phi_i(f))$, drawn as a projected 3D arrow specifies yaw and pitch relative to the camera.

\begin{table*}[!t]
  \centering
  \tablesetup
  \small
  \caption{\textbf{Control accuracy on the Motion-graphics benchmark.} Held-out templates with exact keyframes and reference renders. \name leads on every metric, following the keyframes most closely, with text and appearance closest to the reference render.}
  \setlength{\tabcolsep}{3.2pt}
  \resizebox{\linewidth}{!}{%
  \begin{tabular}{@{}llcccccccccc@{}}
    \toprule
    \rowcolor{tabhead} & & \multicolumn{1}{c}{\headgroup{Space}} & \multicolumn{2}{c}{\headgroup{Motion}} & \multicolumn{3}{c}{\headgroup{Time}} & \multicolumn{1}{c}{\headgroup{Occlusion}} & \multicolumn{1}{c}{\headgroup{Text}} & \multicolumn{2}{c}{\headgroup{Similarity to reference}} \\
    \cmidrule(lr){3-3} \cmidrule(lr){4-5} \cmidrule(lr){6-8} \cmidrule(lr){9-9} \cmidrule(lr){10-10} \cmidrule(lr){11-12}
    \rowcolor{tabhead}\headcol{Method} & \headcol{Input representation} & \headcol{mIoU}$\uparrow$ & \headcol{Path}$\downarrow$ & \headcol{Direction}$\uparrow$ & \headcol{Onset (s)}$\downarrow$ & \headcol{Timing (s)}$\downarrow$ & \headcol{Order}$\uparrow$ & \headcol{Persist}$\uparrow$ & \headcol{OCR}$\uparrow$ & \headcol{V-JEPA}$\uparrow$ & \headcol{DINO}$\uparrow$ \\
    \midrule
    \rowcolor{tabgroup}\multicolumn{12}{@{}l}{\grouplabel{Trained on real videos}} \\
    VACE~\cite{jiang2025vace} & Object boxes & 0.263 & 8.40 & 0.487 & 0.41 & 0.44 & 0.535 & 0.464 & 0.717 & 0.797 & 0.527 \\
    VACE~\cite{jiang2025vace} & Optical flow & 0.299 & 7.25 & 0.516 & 0.40 & 0.43 & 0.521 & 0.457 & 0.698 & \second{0.833} & 0.576 \\
    \midrule
    \rowcolor{tabgroup}\multicolumn{12}{@{}l}{\grouplabel{Fine-tuned on our motion graphics dataset}} \\
    Fun-Control~\cite{videoxfun2025} & Dense text + timeline & 0.125 & 12.08 & 0.244 & 0.51 & 0.66 & 0.417 & 0.190 & 0.764 & 0.752 & 0.528 \\
    Fun-Control~\cite{videoxfun2025} & Translucent colored object boxes & \second{0.332} & \second{6.64} & \second{0.578} & \second{0.30} & \second{0.37} & \second{0.617} & \second{0.559} & \second{0.781} & 0.832 & \second{0.584} \\
    \rowcolor{tabours}\textbf{\name (ours)} & Visual programs & \best{0.365} & \best{6.03} & \best{0.581} & \best{0.29} & \best{0.33} & \best{0.650} & \best{0.655} & \best{0.818} & \best{0.840} & \best{0.595} \\
    \bottomrule
  \end{tabular}}
  \label{tab:mgbench}
\end{table*}

\subsection{Generating Videos from Control}
\label{sec:renderer}
We fine-tune $\gen$ only on motion graphics, on triples $(\vid, \ctrl, y)$ of a rendered clip (\Cref{sec:mgsource}). 
We build on Wan2.2-Fun-Control~\cite{wan2025wan,videoxfun2025}, a latent video diffusion transformer pretrained to follow dense controls such as edge, depth, and pose. It concatenates the encoded control video and noisy latent along channels. We train low-rank adapters~\cite{hu2022lora} with the flow-matching objective~\cite{lipman2023flow} (\Cref{supp:training}).

\subsection{Editing Real Videos}
\label{sec:editing}
The same model edits real videos without further training. We extract a program from the video by tracking its entities (see \Cref{supp:editing-more} for extraction details), and give every visible entity its own box, so unchanged boxes tell the model what stays in place. The user or the agent edits the program, \eg, to add, remove, move or turn an entity or move the camera. The generator receives the edited control video with the source video through the masked-video conditioning channels of the base model. For an entity edit, only the dilated union of the original and edited boxes of the entity is regenerated, and all other regions and the frames before the edit come from the source video. Camera edits regenerate the full frame, with tracked entities approximated as planar proxies and reprojected under the new camera.

\section{Evaluation}
\label{sec:eval}

\subsection{Implementation Details}
\label{sec:implementation}

\para{Data.}
From about 70k stock motion-graphics templates, a VLM (Gemma~4-31B-it~\cite{gemmateam2026gemma4technicalreport}) filters for visual fidelity and writes a dense text prompt for each. This yields about 11k rendered videos from $\sim$3k templates. The control video of each clip is rasterized from its ground-truth keyframes, extracted from the template (\Cref{sec:mgsource}).

\para{Training.}
We train rank-64 LoRA adapters~\cite{hu2022lora} in the attention and feed-forward layers of both experts of Wan2.2-Fun-A14B-Control~\cite{wan2025wan,videoxfun2025} and keep the base frozen. We use AdamW with a learning rate of $10^{-4}$ and a batch of 8 clips on 8 A100 GPUs, and train each expert for 2k steps at 45\,s per step, about 30\,h in total. We sample with 50 steps and a CFG scale of 5 and video generation for 81 frames at 480p takes  $\sim$14\,min on 1 A100. More details in \Cref{supp:training}.

\para{Baselines.}
\emph{Trained on real videos.} VACE~\cite{jiang2025vace} is trained on large-scale real videos for many control tasks, among them layout and box-guided generation, and receives the object boxes of the program as outlines. Fun-Control~\cite{videoxfun2025}, our base model, is trained on real video with dense controls such as edges, depth and pose, and receives the edge map of the same boxes. Optical flow and oriented 3D boxes state more, such as rotation and depth, but come with no way to turn a request into a control; the authors of LCV~\cite{bhat2026loosecontrolvideo} draw its 3D boxes by hand. From the same request, an LLM agent (Claude Opus 5.5) therefore writes a rough animated storyboard (animatic) whose RAFT flow~\cite{teed2020raft} drives VACE after inspecting and revising its rendered frames, and a scene of oriented 3D boxes for LCV with iterations on visual feedback. The program-based metrics compare each video with the exact control its method received and so measure \emph{generator adherence}, whereas the human and VLM judgments compare all videos with the same request and also judge \emph{control authoring}. On motion graphics, VACE receives the optical flow of the reference render.

\emph{Fine-tuned on our motion graphics.} To separate the data from the representation, we fine-tune the same base model on the same clips with three other inputs, a dense description with a timeline, the same text with box coordinates, and one translucent colored box per object. The box baseline is drawn by our DSL and compiler from the same programs, so it shares their layout, timing, camera and compiler-derived motion, and differs from ours only in the rasterization lacking cues shown in \Cref{fig:controlspace}.

\para{Benchmarks.}
\emph{Realistic scenes}: \nRealItems{} realistic and cinematic natural-language prompts generated independently of and without access to our DSL design, spanning occlusion and depth reordering, camera motion, physical events, and time warps. For each prompt, agents derive our DSL program and the corresponding controls for every baseline. Without a reference video, this benchmark measures control fidelity to the program; realism, visual quality and structure are judged by humans and a VLM (\Cref{tab:preference}). \emph{Motion graphics}: \nMGClips{} clips of \nMGTemplates{} templates excluded from training, rendered with variations (\Cref{sec:mgsource}), each with its exact keyframes and reference render. We will release both benchmarks.

\para{Metrics.}
Each color-tagged entity of the prompt is tracked in the generated video and compared with its box in the program. Grounding DINO~\cite{liu2024groundingdino} finds the entity once, where the program shows it large and unoccluded, and SAM~2~\cite{ravi2025sam2} follows it through the video. An entity counts toward the box overlap (\emph{mIoU}) only if SigLIP~\cite{zhai2023siglip} recognizes its crops as the named entity, so a box on the wrong object scores zero. We also report the centroid error in percent of the frame diagonal (\emph{Path}), whether each move goes in the programmed direction within $45^\circ$ (\emph{Direction}), the error in seconds of appearances (\emph{Onset}) and of the time at which each move reaches its midpoint (\emph{Timing}), the share of event pairs in the programmed order (\emph{Order}), the sense of each rotation measured from optical flow (\emph{Spin}), which of two overlapping entities stays in front (\emph{Z-order}) and whether a hidden entity reappears (\emph{Persist}). On motion graphics, we add the share of requested words that OCR reads in the video (\emph{OCR}) and its similarity to the reference render, frame by frame with DINOv2~\cite{oquab2024dinov2} and over time with V-JEPA~2~\cite{assran2025vjepa2}. We use Gemini 3.1 Pro~\cite{google_gemini31pro_2026} as a VLM judge due to its native support for video input. More details are in \Cref{supp:benchmarks,supp:preference}.

\subsection{Discussion}
\label{sec:eval-control}
\para{Quantitative.} On realistic scenes (\Cref{tab:eval-real}), models trained on real video follow box controls only loosely. Fine-tuning the same base model with the same boxes (using our compiler) on motion graphics raises mIoU from 0.235 to 0.487, although none of its training clips is realistic, and also outperforms VACE, which is trained on real video with box guidance; exact keyframes alone thus account for much of the gain. Our full representation improves almost every metric again, most of all what a box cannot state such as the sense of rotation (Spin) is correct twice as often (0.27 to 0.58) and the layering of overlapping entities improves (0.44 to 0.48). Text-based controls, even with box coordinates and a timeline, give the lowest accuracy. Flow and LCV, scored against their own controls, place entities less accurately; LCV turns objects more reliably (Spin) with its oriented boxes, but its colors encode coordinates rather than identity. Aesthetic and imaging scores stay within the range of models trained on real video, so training on motion graphics with LoRA does not make realistic videos look synthetic.

On motion graphics (\Cref{tab:mgbench}), we lead on every metric. The margin over boxes is smaller, likely because many templates animate flat layers that a box describes well; the largest gains are again in what boxes leave out: occluded entities reappear more reliably (Persist, 0.56 to 0.66), and requested words are rendered more accurately (OCR).

\para{Qualitative.}
In a two-alternative user study (\Cref{tab:preference}), 20 participants compared our video with each baseline on \nStudyItems{} realistic scenes totalling 600 trials, shown side by side in random order. They chose which video follows the described motion, which looks more realistic, and which follows the primary instruction of the scene (extracted by an LLM). Both users and a VLM judge (on all 150 videos) showed strong preference for \name against other baselines. On the study's pairs, the judge agrees with a participant's choice about as often as two participants agree with each other (76\% vs.\ 78\%; \Cref{supp:results-pref}). We also repeat the study on the motion graphics benchmark of 150 videos in \Cref{supp:results-pref}, where the VLM judge (Gemini 3.1 Pro for native video) also sees the reference render, and observe a similar trend. Please refer to the \href{https://program2video.github.io}{project webpage} for video results, including creative abstract edits like changing light direction. 

\begin{table}[h]
  \centering
  \tablesetup
  \caption{\textbf{Preference for \name{} on realistic scenes.} Share of two-alternative comparisons in which people and a VLM judge prefer our video for its structure, its realism and the scene's key instruction. Both prefer \name{} over every baseline.}
  \label{tab:preference}
  \setlength{\tabcolsep}{3pt}
  \resizebox{\linewidth}{!}{%
  \begin{tabular}{@{}lcccccc@{}}
    \toprule
    \rowcolor{tabhead} & \multicolumn{3}{c}{\headgroup{Human}} & \multicolumn{3}{c}{\headgroup{VLM judge}} \\
    \cmidrule(lr){2-4} \cmidrule(l){5-7}
    \rowcolor{tabhead}\headcol{\name vs.} & \headcol{Structure} & \headcol{Realism} & \headcol{Instruction} & \headcol{Structure} & \headcol{Realism} & \headcol{Instruction} \\
    \midrule
    Translucent colored object boxes & 0.80 & 0.76 & 0.78 & 0.59 & 0.56 & 0.57 \\
    VACE, boxes & 0.88 & 0.88 & 0.89 & 0.73 & 0.67 & 0.71 \\
    VACE, optical flow & 0.82 & 0.73 & 0.86 & 0.75 & 0.75 & 0.73 \\
    LooseControlVideo & 0.87 & 0.78 & 0.92 & 0.77 & 0.74 & 0.73 \\
    \bottomrule
  \end{tabular}}
\end{table}

\para{Advantages of DSL and Compiler.}
\label{sec:eval-authoring}
An LLM (Opus 5.5) writes programs for scenes with camera moves, collisions, gravity and materials, or time warps, from the same plan and with up to five compiles for every method; a scene is correct when its program passes every check of the scene, such as contacts at the planned time or a parallax consistent with one camera (\Cref{tab:authoring}). Only with the DSL and compiler are nearly all scenes correct, at the lowest token cost. Without the compiler, the author has to animate collisions, gravity, camera projection and time warps by hand, and does no better than with keyframes. Feeding back our compiler's report and physics diagnostics shows improvement, and writing every frame costs an order of magnitude more tokens. Shown the plan and two control videos in a two-alternative forced-choice (2AFC), a VLM judge prefers ours in 70--80\% of pairwise comparisons. All rows use our rasterizer; without it, the token cost grows further.

\begin{table}[h]
  \centering
  \tablesetup
  \small
\caption{\textbf{Authoring with the DSL and compiler.} Across varied scenes, LLMs using our DSL and compiler yield nearly all correct programs at the lowest token cost, while a VLM judge prefers our resulting control videos in 70--80\% of pairwise comparisons.}
  \setlength{\tabcolsep}{4pt}
  \resizebox{\linewidth}{!}{%
  \begin{tabular}{@{}lccc@{}}
    \toprule
    \rowcolor{tabhead}\headcol{Authoring} & \headcol{Correct}$\uparrow$ & \headcol{Output tokens}$\downarrow$ & \headcol{2AFC VLM preference for ours}$\uparrow$ \\
    \midrule
    \name{} (DSL + compiler) & \best{96\%} & \best{2.5k} & -- \\
    DSL, no compiler & 58\% & 4.2k & 0.72 \\
    Keyframes & 60\% & \second{4.0k} & 0.70 \\
    Keyframes + compiler & 68\% & 6.0k & 0.70 \\
    From scratch (w/o DSL and compiler) & \second{70\%} & 24.5k & 0.80 \\
    \bottomrule
  \end{tabular}}
  \label{tab:authoring}
\end{table}
\vspace{-0.6em}

\begin{figure}[b]
\centering
\includegraphics[width=\linewidth]{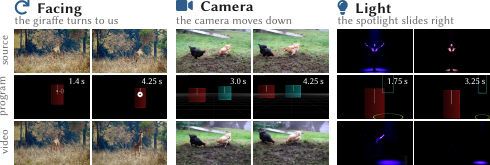}
\vspace{-1.6em}
\caption{\textbf{Editing real videos.} We extract a program from the source video (top) by tracking its entities, edit the DSL (middle), and generate the edited video (bottom) from the edited control.}
\vspace{-0.8em}
\label{fig:editing}
\end{figure}

\para{Editing Real Videos.}
We edit \nEditItems{} real clips across a wide range of edit prompts independently composed by an LLM from the source video (\Cref{fig:editing,tab:realedit}). LCV and VACE get the same edited controls as 3D boxes or outlines. In a 2AFC user study, 20 participants compared our edits with both baselines on 15 clips (600 trials) and preferred ours on every question in 72--85\% of the trials. The VLM judge also prefers our edits, by a wide margin over LCV. Tracked against the edited control, ours places entities most accurately in space and time. VACE keeps the background closest in PSNR and for the VLM judge, partly as it often barely edits, whereas people prefer ours for keeping the rest; LCV leaves a visible seam around the boundary.

\begin{table}[h]
  \centering
  \tablesetup
  \small
  \caption{\textbf{Editing real videos.} Fraction of 2AFC comparisons in which ours is preferred for the instruction (Edit), background preservation (Keep) and realism; tracking against edited control; background preservation outside edited entities; Seam: PSNR drop (dB) from background to a 16\,px band outside each method's mask.}
  \vspace{-0.5em}
  \setlength{\tabcolsep}{3pt}
  \resizebox{\linewidth}{!}{%
  \begin{tabular}{@{}lcccccccccccc@{}}
    \toprule
    \rowcolor{tabhead} & \multicolumn{3}{c}{\headgroup{Human}} & \multicolumn{3}{c}{\headgroup{VLM judge}} & \multicolumn{4}{c}{\headgroup{Control}} & \multicolumn{2}{c}{\headgroup{Background}} \\
    \cmidrule(lr){2-4} \cmidrule(lr){5-7} \cmidrule(lr){8-11} \cmidrule(l){12-13}
    \rowcolor{tabhead}\headcol{Method} & \headcol{Edit} & \headcol{Keep} & \headcol{Real.} & \headcol{Edit} & \headcol{Keep} & \headcol{Real.} & \headcol{mIoU}$\uparrow$ & \headcol{Path}$\downarrow$ & \headcol{Dir.}$\uparrow$ & \headcol{Timing}$\downarrow$ & \headcol{PSNR}$\uparrow$ & \headcol{Seam}$\downarrow$ \\
    \midrule
    LCV & 0.84 & 0.79 & 0.72 & 0.87 & 0.75 & 0.67 & 0.541 & 5.95 & 0.78 & 0.47 & 26.5 & 5.9 \\
    VACE & 0.85 & 0.72 & 0.74 & 0.69 & 0.44 & 0.48 & 0.589 & 5.27 & 0.88 & 0.40 & \best{31.5} & \best{3.2} \\
    Ours & -- & -- & -- & -- & -- & -- & \best{0.665} & \best{2.65} & \best{0.93} & \best{0.26} & 28.5 & 3.4 \\
    \bottomrule
  \end{tabular}}
  \label{tab:realedit}
\end{table}

\begin{table}[h]
  \centering
  \tablesetup
  \small
  \caption{\textbf{Program edits.} One factor of a program is edited while the prompt and seed stay fixed. With our visual programs, edits succeed most often while the rest of the video stays stable.}
  \setlength{\tabcolsep}{2.5pt}
  \resizebox{\linewidth}{!}{%
  \begin{tabular}{@{}llccccccccccc@{}}
    \toprule
    \rowcolor{tabhead}\headcol{Control} & & \headcol{Time} & \headcol{Order} & \headcol{Speed} & \headcol{Dir.} & \headcol{Path} & \headcol{Size} & \headcol{Spin} & \headcol{Facing} & \headcol{Z-order} & \headcol{Blur} & \headcol{All} \\
    \midrule
    Timed text & Succ.$\uparrow$ & 0.64 & 0.67 & 0.11 & 0.86 & 0.38 & 0.00 & 0.00 & 0.33 & 0.10 & 0.00 & 0.43 \\
     & Drift$\downarrow$ & 0.02 & 0.02 & 0.00 & 0.04 & 0.00 & 0.00 & 0.00 & 0.00 & 0.01 & 0.00 & 0.02 \\
    \midrule
    Object boxes & Succ.$\uparrow$ & 0.89 & \best{0.99} & 1.00 & 1.00 & 1.00 & 1.00 & 0.50 & 0.33 & 0.20 & 0.00 & 0.76 \\
     & Drift$\downarrow$ & 0.15 & 0.11 & 0.00 & 0.16 & 0.01 & 0.11 & 0.00 & 0.00 & 0.17 & 0.00 & 0.09 \\
    \midrule
    Ours & Succ.$\uparrow$ & \best{1.00} & 0.95 & 1.00 & 1.00 & 1.00 & 1.00 & \best{1.00} & \best{0.67} & \best{0.80} & \best{0.50} & \best{0.92} \\
     & Drift$\downarrow$ & 0.01 & 0.11 & 0.03 & 0.03 & 0.07 & 0.06 & 0.00 & 0.08 & 0.05 & 0.08 & 0.06 \\
    \bottomrule
  \end{tabular}}
  \label{tab:edits}
\end{table}

\begin{figure}[t]
\centering
\includegraphics[width=\linewidth]{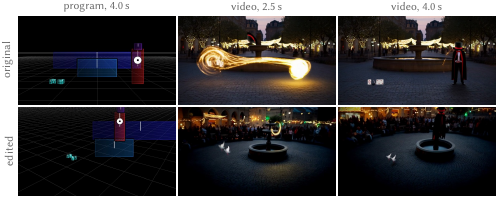}
\vspace{-1.6em}
\caption{\textbf{Editing a program.} A few changed lines add a camera crane and orbit, move the magician on the fountain, and add doves.}
\vspace{-1em}
\label{fig:progedit}
\end{figure}

\para{Editing Programs.}
\label{sec:eval-edits}
Our DSL allows single-factor edits to a program by keeping the prompt and seed unchanged (\Cref{tab:edits,fig:progedit}). An edit succeeds when the edited frames show the tracked entity to be closer to it than the original; \emph{Drift} is the drop in mIoU of the entities the edit does not modify. Edits succeed most often with our representation, at low drift. Object boxes follow spatial changes but miss facing, spin, Z-order and blur, which is present in our cues.

\para{Physical Reasoning.}
\label{sec:eval-physics}
Our DSL\,+\,compiler design allows an LLM agent $\agent$ to reason about physical interactions and review the outcome from compiler feedback, yielding plausible dynamics. We test \name on Physics-IQ Verified~\cite{raedsch2026physicsiqverified}, where the agent writes a program from the start frame and standard prompt alone. Conditioning our open-source base model Wan~2.2 on the compiled control lifts its score substantially from 32.2 to 44.2\,$\pm$\,1.5 over four seeds ($+12.0$ points, winning 51 of 66 scenarios; \Cref{tab:piq-verified-main}). \name outperforms models trained on physical-interaction video such as Cosmos-3-Super and Physis-Lang on Cosmos-3-Nano, even though our adapters are trained only on motion graphics and never see real physics clips. We also evaluate on Physics-IQ Original and Morpheus~\cite{tragoudaras2026morpheus} Newtonian mechanics in the supplement (\Cref{supp:physics-all}), with full video results on the \href{https://program2video.github.io}{project webpage}.

\begin{table}[h]
  \centering
  \tablesetup
  \small
  \setlength{\tabcolsep}{3.5pt}
  \caption{\textbf{Physical prediction on Physics-IQ Verified~\cite{raedsch2026physicsiqverified}.} Single-sample image-to-video scores on all 198 real videos (mean\,$\pm$\,std over runs). Conditioning base Wan~2.2 (shaded) on compiled visual programs lifts it by $+12.0$ points using adapters trained only on motion graphics. See \Cref{supp:physics-all} for Physics-IQ Original, Morpheus, and category breakdowns.}
  \label{tab:piq-verified-main}
  \resizebox{\linewidth}{!}{%
  \begin{tabular}{@{}lllc@{}}
    \toprule
    \rowcolor{tabhead}\headcol{Model} & \headcol{Access} & \headcol{Prompt} & \headcol{Score}$\uparrow$ \\
    \midrule
    Sora~2~\cite{openai2025sora2} & proprietary & standard & 26.5\,{\scriptsize$\pm$0.8} \\
    Veo 3.1 Fast & proprietary & standard & 30.0\,{\scriptsize$\pm$0.5} \\
    CogVideoX-5B~\cite{yang2024cogvideox} & open & standard & 31.8\,{\scriptsize$\pm$1.5} \\
    \rowcolor{tabbase}Wan~2.2 14B~\cite{wan2025wan} & open & standard & 32.2\,{\scriptsize$\pm$0.6} \\
    HunyuanVideo 1.5 & open & standard & 33.4\,{\scriptsize$\pm$0.8} \\
    Gemini Omni 1.1 Flash & proprietary & standard & 35.3\,{\scriptsize$\pm$0.4} \\
    Cosmos-3-Nano~\cite{nvidia2026cosmos3} & open & custom & 37.3\,{\scriptsize$\pm$0.9} \\
    MiniMax H3 & proprietary & standard & 39.8\,{\scriptsize$\pm$0.3} \\
    Odyssey-3 & proprietary & standard & 41.0\,{\scriptsize$\pm$0.8} \\
    Seedance 2.5 & proprietary & standard & 42.4\,{\scriptsize$\pm$0.8} \\
    Cosmos-3-Super~\cite{nvidia2026cosmos3} & open & custom & 42.7\,{\scriptsize$\pm$0.8} \\
    Physis-Lang (Cosmos-3 Nano) & open & custom & 43.3\,{\scriptsize$\pm$1.5} \\
    \rowcolor{tabours}\textbf{\name (ours)} & open & std.\ + program & \textbf{44.2}\,{\scriptsize$\pm$1.5} \\
    Physis-Lang (Cosmos-3 Super) & open & custom & 48.2\,{\scriptsize$\pm$1.4} \\
    Cosmos~3 Super (Astra) & open & custom & 48.6\,{\scriptsize$\pm$0.5} \\
    Odyssey-3 & proprietary & custom & 48.8\,{\scriptsize$\pm$0.8} \\
    Odyssey-3 Pro & proprietary & custom & 50.0\,{\scriptsize$\pm$0.4} \\
    FLUX 3 [large] & proprietary & custom & 51.1\,{\scriptsize$\pm$0.4} \\
    \bottomrule
  \end{tabular}}
\end{table}

\FloatBarrier

\section{Conclusion}
\label{sec:conclusion}

\para{Conclusion.}
We presented \name, which controls video generation through visual programs written in a compact DSL, compiled deterministically and rasterized into a control video. Trained only on motion graphics with exact keyframes, the model follows these programs more closely than existing controls, transfers to realistic scenes and to the editing of real videos, and lets an LLM author complex scenes reliably using our DSL and compiler.

\FloatBarrier

{
    \small
    \bibliographystyle{ieeenat_fullname}
    \bibliography{main}
}

\clearpage
\appendix
\setcounter{table}{0}
\renewcommand{\thetable}{A\arabic{table}}
\setcounter{figure}{0}
\renewcommand{\thefigure}{A\arabic{figure}}
\setcounter{equation}{0}
\renewcommand{\theequation}{A\arabic{equation}}
\crefname{appendix}{Sec.}{Secs.}
\Crefname{appendix}{Section}{Sections}
\crefname{subappendix}{Sec.}{Secs.}
\Crefname{subappendix}{Section}{Sections}

\maketitlesupplementary
\renewcommand{\dblfloatpagefraction}{0.6}
\renewcommand{\floatpagefraction}{0.6}

\newcommand{\yes}{$\checkmark$}
\newcommand{\some}{$\circ$}
\newcommand{\no}{--}

\ifdefined\nolinenumbers\nolinenumbers\fi %
\noindent\begin{minipage}{\columnwidth}
\textbf{Contents}\par\vspace{2pt}
{\footnotesize\renewcommand{\arraystretch}{0.84}\noindent
\begin{tabular*}{\columnwidth}{@{}l@{\extracolsep{\fill}}r@{}}
\textbf{\ref{supp:physics-all}\enspace\hyperref[supp:physics-all]{Physical Reasoning}} & \textbf{\pageref{supp:physics-all}} \\
\quad\ref{supp:physics-iq}\enspace\hyperref[supp:physics-iq]{Physics-IQ and Physics-IQ Verified} & \pageref{supp:physics-iq} \\
\quad\ref{supp:results-physics}\enspace\hyperref[supp:results-physics]{Evaluation on Morpheus Physics Benchmark} & \pageref{supp:results-physics} \\
\quad\ref{supp:priors}\enspace\hyperref[supp:priors]{Visual Priors of the Base Model} & \pageref{supp:priors} \\
\quad\ref{supp:physics}\enspace\hyperref[supp:physics]{Physics and Interactions in the Compiler} & \pageref{supp:physics} \\
\textbf{\ref{supp:discussion}\enspace\hyperref[supp:discussion]{Discussion}} & \textbf{\pageref{supp:discussion}} \\
\quad\ref{supp:rationale}\enspace\hyperref[supp:rationale]{Why Combine a Compiler with a Video Model} & \pageref{supp:rationale} \\
\quad\ref{supp:sliders}\enspace\hyperref[supp:sliders]{Natural Parameters for Interactive Control} & \pageref{supp:sliders} \\
\quad\ref{supp:failures}\enspace\hyperref[supp:failures]{Limitations and Failure Modes} & \pageref{supp:failures} \\
\textbf{\ref{supp:results}\enspace\hyperref[supp:results]{Additional Results}} & \textbf{\pageref{supp:results}} \\
\quad\ref{supp:results-cat}\enspace\hyperref[supp:results-cat]{Realistic Scenes} & \pageref{supp:results-cat} \\
\quad\ref{supp:results-edit}\enspace\hyperref[supp:results-edit]{Real-Video Editing} & \pageref{supp:results-edit} \\
\quad\ref{supp:results-pref}\enspace\hyperref[supp:results-pref]{Preference Study Statistics} & \pageref{supp:results-pref} \\
\quad\ref{supp:results-mg}\enspace\hyperref[supp:results-mg]{Motion Graphics and Program Edits} & \pageref{supp:results-mg} \\
\textbf{\ref{supp:method-more}\enspace\hyperref[supp:method-more]{Method and Implementation Details}} & \textbf{\pageref{supp:method-more}} \\
\quad\ref{supp:dsl}\enspace\hyperref[supp:dsl]{Visual Programs and the DSL} & \pageref{supp:dsl} \\
\quad\ref{supp:compilation}\enspace\hyperref[supp:compilation]{Compiler, Projection, and Keyframes} & \pageref{supp:compilation} \\
\quad\ref{supp:rasterization}\enspace\hyperref[supp:rasterization]{Control Rasterization and Vocabulary} & \pageref{supp:rasterization} \\
\quad\ref{supp:mgdata}\enspace\hyperref[supp:mgdata]{Motion-Graphics Data Pipeline} & \pageref{supp:mgdata} \\
\quad\ref{supp:training}\enspace\hyperref[supp:training]{Training Objective and Inference} & \pageref{supp:training} \\
\quad\ref{supp:agent-more}\enspace\hyperref[supp:agent-more]{Agent Loop and Start-Frame Grounding} & \pageref{supp:agent-more} \\
\quad\ref{supp:ui}\enspace\hyperref[supp:ui]{Interactive UI and Automatic DSL Sliders} & \pageref{supp:ui} \\
\quad\ref{supp:editing-more}\enspace\hyperref[supp:editing-more]{Real-Video Editing} & \pageref{supp:editing-more} \\
\textbf{\ref{supp:eval-more}\enspace\hyperref[supp:eval-more]{Evaluation Details}} & \textbf{\pageref{supp:eval-more}} \\
\quad\ref{supp:benchmarks}\enspace\hyperref[supp:benchmarks]{Baselines and Metrics} & \pageref{supp:benchmarks} \\
\quad\ref{supp:preference}\enspace\hyperref[supp:preference]{User Studies and VLM Evaluation} & \pageref{supp:preference} \\
\textbf{\ref{supp:gallery}\enspace\hyperref[supp:gallery]{Gallery}} & \textbf{\pageref{supp:gallery}} \\
\textbf{\ref{supp:prompts}\enspace\hyperref[supp:prompts]{VLM Judge Prompts}} & \textbf{\pageref{supp:prompts}} \\
\textbf{\hyperref[supp:refs]{References}} & \textbf{\pageref{supp:refs}} \\
\end{tabular*}\par}
\end{minipage}
\vspace{1.4em}

\section{Physical Reasoning}
\label{supp:physics-all}
Can a visual program make a video model predict physical outcomes? In \name{}, an LLM agent writes a visual program from the start frame and text description, the compiler computes trajectories, contacts, and timing, and the video model renders the resulting control video. Physical interactions are therefore decided before any pixel is generated. We test this on three benchmarks built from real recordings: Physics-IQ~\cite{motamed2025physicsiq}, Physics-IQ Verified~\cite{raedsch2026physicsiqverified}, and Morpheus~\cite{tragoudaras2026morpheus}. Built on an open-source backbone, \name{} sets the best image-to-video score on Physics-IQ and improves substantially over its base model Wan~2.2 across all three benchmarks.

\begin{strip}
  \centering
  \vspace{0.9em}
  \tablesetup
  \footnotesize
  \renewcommand{\arraystretch}{0.92}
  \setlength{\tabcolsep}{3.5pt}
  \captionsetup{type=table,hypcap=false}
  \captionof{table}{\textbf{Physical prediction on Physics-IQ and Physics-IQ Verified.} Image-to-video scores across all 198 videos. Left: original leaderboard~\cite{motamed2025physicsiq}. Rows marked BoN use WMReward~\cite{yuan2026wmreward}, which generates several candidates per video and keeps the one a V-JEPA~2 reward model scores highest; \name{} uses a single sample and still achieves the highest score. Right: Physics-IQ Verified~\cite{raedsch2026physicsiqverified} leaderboard (mean\,$\pm$\,std over runs, sorted from low to high; full list on the \href{https://program2video.github.io}{project webpage}). \name{} lifts our open-source base model Wan~2.2 (shaded) by $+12.0$ points and outperforms every model run with the standard benchmark prompt, while every entry above it uses LLM-written custom prompts.}
  \label{tab:physics-iq}%
  \vspace{0.3em}
  \begin{minipage}[t]{0.40\textwidth}
  \centering
  \begin{tabular}[t]{@{}lc@{}}
    \toprule
    \rowcolor{tabhead}\headcol{Physics-IQ Original} & \headcol{Score}$\uparrow$ \\
    \midrule
    Sora & 10.0 \\
    Pika 1.0 & 13.0 \\
    Stable Video Diffusion~\cite{blattmann2023svd} & 14.8 \\
    Lumiere~\cite{bartal2024lumiere} & 19.0 \\
    VideoPoet~\cite{kondratyuk2024videopoet} & 20.3 \\
    Frozen start frame & 21.6 \\
    Runway Gen~3 & 22.8 \\
    Magi-1~\cite{sandai2025magi1} & 30.2 \\
    CogVideoX-5B~\cite{yang2024cogvideox} & 32.3 \\
    Cosmos~3-Edge & 34.1 \\
    \rowcolor{tabbase}Wan~2.2~\cite{wan2025wan} & 38.3 \\
    Cosmos~3-Nano~\cite{nvidia2026cosmos3} & 40.2 \\
    Sora~2~\cite{openai2025sora2} & 42.3 \\
    Cosmos~3-Super~\cite{nvidia2026cosmos3} & 43.8 \\
    Wan~2.2 + WMReward (BoN)~\cite{yuan2026wmreward} & 44.4 \\
    Sora~2 + WMReward (BoN)~\cite{yuan2026wmreward} & 46.4 \\
    Cosmos~3-Super + WMReward (BoN)~\cite{nvidia2026cosmos3} & 48.9 \\
    \rowcolor{tabours}\textbf{\name (ours, single sample)} & \best{49.1} \\
    \bottomrule
  \end{tabular}
  \end{minipage}\hfill
  \begin{minipage}[t]{0.57\textwidth}
  \centering
  \begin{tabular}[t]{@{}lllc@{}}
    \toprule
    \rowcolor{tabhead}\headcol{Physics-IQ Verified} & \headcol{Model} & \headcol{Prompt} & \headcol{Score}$\uparrow$ \\
    \midrule
    Sora~2~\cite{openai2025sora2} & proprietary & standard & 26.5\,{\scriptsize$\pm$0.8} \\
    Veo 3.1 Fast & proprietary & standard & 30.0\,{\scriptsize$\pm$0.5} \\
    CogVideoX-5B~\cite{yang2024cogvideox} & open & standard & 31.8\,{\scriptsize$\pm$1.5} \\
    Veo 3.1 Lite & proprietary & standard & 31.8\,{\scriptsize$\pm$0.3} \\
    \rowcolor{tabbase}Wan~2.2 14B~\cite{wan2025wan} & open & standard & 32.2\,{\scriptsize$\pm$0.6} \\
    HunyuanVideo 1.5 & open & standard & 33.4\,{\scriptsize$\pm$0.8} \\
    Gemini Omni 1.1 Flash & proprietary & standard & 35.3\,{\scriptsize$\pm$0.4} \\
    Cosmos-3-Nano~\cite{nvidia2026cosmos3} & open & custom & 37.3\,{\scriptsize$\pm$0.9} \\
    MiniMax H3 & proprietary & standard & 39.8\,{\scriptsize$\pm$0.3} \\
    Odyssey-3 & proprietary & standard & 41.0\,{\scriptsize$\pm$0.8} \\
    Seedance 2.5 & proprietary & standard & 42.4\,{\scriptsize$\pm$0.8} \\
    Cosmos-3-Super~\cite{nvidia2026cosmos3} & open & custom & 42.7\,{\scriptsize$\pm$0.8} \\
    Physis-Lang (Cosmos-3 Nano) & open & custom & 43.3\,{\scriptsize$\pm$1.5} \\
    \rowcolor{tabours}\textbf{\name (ours)} & open & standard + program & \textbf{44.2}\,{\scriptsize$\pm$1.5} \\
    Physis-Lang (Cosmos-3 Super) & open & custom & 48.2\,{\scriptsize$\pm$1.4} \\
    Cosmos~3 Super (Astra) & open & custom & 48.6\,{\scriptsize$\pm$0.5} \\
    Odyssey-3 & proprietary & custom & 48.8\,{\scriptsize$\pm$0.8} \\
    Odyssey-3 Pro & proprietary & custom & 50.0\,{\scriptsize$\pm$0.4} \\
    FLUX 3 [large] & proprietary & custom & 51.1\,{\scriptsize$\pm$0.4} \\
    \bottomrule
  \end{tabular}
  \end{minipage}
  \captionsetup{hypcap=true}
  \vspace{-0.4em}
\end{strip}
\ifdefined\linenumbers\linenumbers\fi

\subsection{Physics-IQ and Physics-IQ Verified}
\label{supp:physics-iq}
Physics-IQ~\cite{motamed2025physicsiq} evaluates physical prediction across 66 real tabletop setups filmed from three views (198 videos), where a model predicts the next 5\,s from a single start frame and text description. Physics-IQ Verified~\cite{raedsch2026physicsiqverified} cleans ground-truth mask artifacts, standardizes prompt templates, and weights spatial, spatiotemporal, and weighted-spatial motion IoU equally alongside an inverse pixel-MSE term.

\begin{figure*}[p]
\centering
\includegraphics[width=\linewidth]{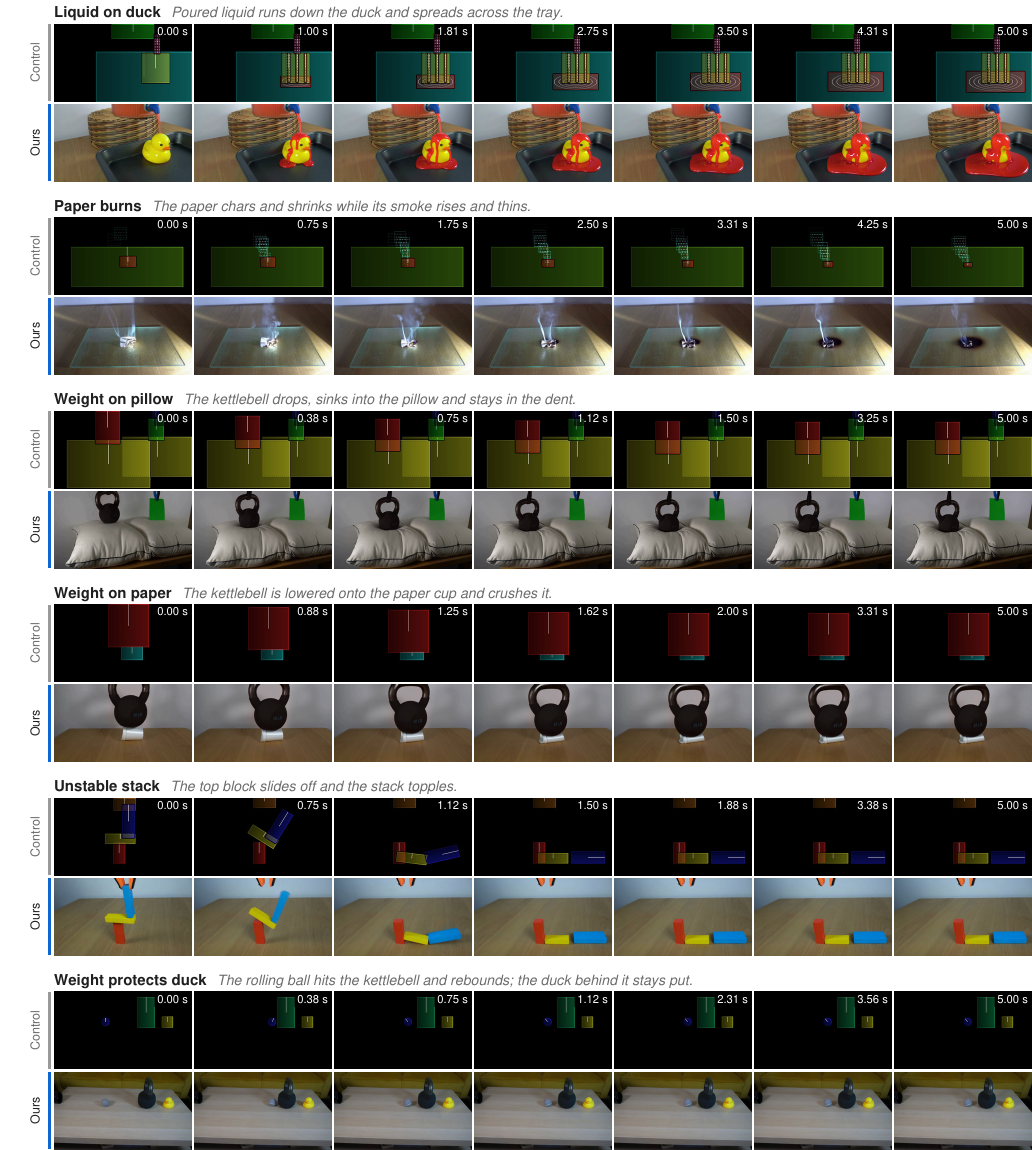}
\caption{\textbf{Qualitative predictions on Physics-IQ.} From a single start frame, our compiled control video (top) and generated output (bottom) capture pouring and spreading liquids, burning paper with rising smoke, soft-surface impacts, crushing, toppling stacks, and multi-body collisions.}
\label{fig:physics-iq}
\end{figure*}

\begin{table}[t]
  \centering
  \tablesetup
  \small
  \setlength{\tabcolsep}{4.5pt}
  \caption{\textbf{Subscores and category scores on Physics-IQ.} Top: Verified subscores show that visual programs improve motion IoU while leaving start-frame pixel drift (Inverse MSE) unchanged. Bottom: per-category scores show the largest gains in solid mechanics and fluids.}
  \label{tab:physics-iq-verified}
  \begin{tabular}{@{}l>{\columncolor{tabbase}}cc@{}}
    \toprule
    \rowcolor{tabhead}\headcol{Verified subscores} & \headcol{Wan~2.2} & \headcol{Ours} \\
    \midrule
    Spatial IoU & 48.6 & \best{57.7}\,{\scriptsize$\pm$0.9} \\
    Spatiotemporal IoU & 27.4 & \best{48.0}\,{\scriptsize$\pm$2.8} \\
    Weighted spatial IoU & 28.5 & \best{44.1}\,{\scriptsize$\pm$1.3} \\
    Inverse MSE & 27.1 & 27.1\,{\scriptsize$\pm$1.3} \\
    \bottomrule
  \end{tabular}

  \vspace{6pt}
  \begin{tabular}{@{}l>{\columncolor{tabbase}}ccc@{}}
    \toprule
    \rowcolor{tabhead}\headcol{Category ($n$)} & \headcol{Wan~2.2} & \headcol{Verified} & \headcol{Original} \\
    \midrule
    Solid mechanics (114) & 34.3 & \textbf{49.8} & 59.7 \\
    Fluids (45) & 35.2 & \textbf{43.2} & 43.9 \\
    Thermodynamics (9) & \textbf{43.2} & 41.8 & 38.4 \\
    Optics (24) & 22.6 & \textbf{26.0} & 28.9 \\
    Magnetism (6) & 14.4 & \textbf{22.5} & 26.1 \\
    \midrule
    All (198) & 32.2 & \textbf{44.2} & 49.1 \\
    \bottomrule
  \end{tabular}
\end{table}

\para{Setup.}
For each scenario, our agent writes one visual program from the start frame and prompt alone, without access to test recordings. All 198 videos are evaluated at 16\,fps (5\,s) with the official benchmark code, using one sample on Original and four seeds on Verified. On Verified, prompts follow the benchmark template with entity color tags. We use the standard text prompt for the video model.

\para{Discussion.}
Conditioning our open-source Wan~2.2 base model on compiled visual programs yields large gains on both benchmarks (\Cref{tab:physics-iq}), setting the top image-to-video score on Original and winning 51 of 66 scenarios on Verified. On Verified, \name{} achieves an impressive rank beating several models including proprietary systems such as Seedance~2.5, Odyssey-3, Veo~3.1, and Sora~2, as well as open-source models specifically trained for physics understanding such as Cosmos-3-Super and Physis-Lang on Cosmos-3-Nano. Note the top three (FLUX~3, Odyssey-3 Pro, and Odyssey-3) are closed proprietary models. The only open-source entries ahead of us build on Cosmos~3 Super, whose base model already starts more than 10 points above Wan~2.2. Measured by the improvement added to the underlying backbone, our $+12.0$ gain over Wan~2.2 is roughly twice what Physis-Lang adds to Cosmos~3 Super or Nano.

Every entry above us on Verified has a strong LLM rewrite the benchmark prompt (prompt upsampling for the Astra entries, custom LLM prompts for FLUX~3 and Odyssey-3), and the WMReward rows on Original generate several candidates per video and keep the best (best-of-$N$). \name{} uses one sample per video; best-of-$N$ selection is orthogonal to our method and would likely raise our score as well. Original reports one sample per video, as its leaderboard does, while Verified reports the mean\,$\pm$\,std over four seeds (averaged, not selected), as its leaderboard requires for a robust estimate of mean and variance. Cosmos~3 and the models built on it are world models trained on large collections of real physical-interaction video, whereas our adapters are trained only on motion graphics and never see a physics clip. Wan~2.2 scores 32.2 on Physics-IQ Verified on its own, and 44.2 with adapters trained only on motion graphics and a visual program, still using the benchmark's standard description with only the program's entity tags added. The gain therefore does not come from a generator that has learned physics, but from stating the predicted outcome as a visual program whose physical trajectories our DSL and compiler make exact. This result directly supports our system design.

\Cref{tab:physics-iq-verified} explains where this gain comes from. Spatiotemporal IoU nearly doubles over Wan~2.2 while inverse MSE is unchanged: visual programs govern where and when objects move rather than altering pixel appearance. Gains are therefore largest in solid mechanics and fluids (\Cref{fig:physics-iq,fig:piq-wan22}), where base video models often stall, miss collisions, or lose object permanence, whereas our compiler supplies exact contact timing, rebounds, and rising liquid levels. Thermodynamics and optics change less because subtle lighting, reflections, and shadows depend primarily on pixel synthesis rather than programmed motion.

\subsection{Evaluation on Morpheus Physics Benchmark}
\label{supp:results-physics}
Morpheus~\cite{tragoudaras2026morpheus} tests Newtonian mechanics on 16 real laboratory setups (falling bodies, rail collisions, inclined rolling, projectiles, pendulums, and springs) from a single start frame at 100\,fps. A physics-informed network fits the equation of motion to tracked trajectories (\emph{Dynamical} score), while conservation of energy or momentum gives \emph{Physical Invariance}. Clips where the tracked object vanishes, duplicates, or fails to move are discarded and scored as zero.

\begin{table}[t]
  \centering
  \tablesetup
  \small
  \setlength{\tabcolsep}{3pt}
  \caption{\textbf{Evaluation on the Morpheus physics benchmark.} Single-frame conditioning across 16 Newtonian experiments (96 videos, 95\% bootstrap intervals in brackets). Visual programs substantially improve conservation of energy and momentum (Physical Invariance) and halve the discard rate over base Wan~2.2-I2V.}
  \label{tab:morpheus}
  \resizebox{\linewidth}{!}{%
  \begin{tabular}{@{}lcccc@{}}
    \toprule
    \rowcolor{tabhead}\headcol{Model} & \headcol{Dynamical}$\uparrow$ & \headcol{Phys.\ inv.}$\uparrow$ & \headcol{Total}$\uparrow$ & \headcol{Discarded} \\
    \midrule
    Wan~2.1 (released videos) & 0.63 & 0.45 & 0.54 {\scriptsize[0.46, 0.63]} & 33\% \\
    \rowcolor{tabbase}Wan~2.2-I2V-A14B (base) & \best{0.82} & 0.51 & 0.67 {\scriptsize[0.60, 0.72]} & 8\% \\
    \rowcolor{tabours}\textbf{\name (ours)} & 0.81 & \best{0.77} & \best{0.79} {\scriptsize[0.73, 0.85]} & 4\% \\
    \midrule
    \rowcolor{tabgroup}\multicolumn{5}{@{}l}{\grouplabel{By category, Dynamical\,/\,Phys.\ inv.: ours (left) and base (right)}} \\
    Falling (4) & \multicolumn{2}{c}{0.89\,/\,0.77} & \multicolumn{2}{c}{0.89\,/\,0.56} \\
    Collision (3) & \multicolumn{2}{c}{1.00\,/\,0.94} & \multicolumn{2}{c}{0.78\,/\,0.71} \\
    Rolling (3) & \multicolumn{2}{c}{0.94\,/\,0.57} & \multicolumn{2}{c}{1.00\,/\,0.48} \\
    Bouncing & \multicolumn{2}{c}{0.98\,/\,0.83} & \multicolumn{2}{c}{0.95\,/\,0.78} \\
    Projectile & \multicolumn{2}{c}{0.93\,/\,0.95} & \multicolumn{2}{c}{0.72\,/\,0.63} \\
    Pendulum & \multicolumn{2}{c}{0.71\,/\,0.82} & \multicolumn{2}{c}{0.80\,/\,0.53} \\
    Double pendulum & \multicolumn{2}{c}{0.66\,/\,0.51} & \multicolumn{2}{c}{0.66\,/\,0.43} \\
    Sliding & \multicolumn{2}{c}{0.94\,/\,0.53} & \multicolumn{2}{c}{0.99\,/\,0.34} \\
    Spring & \multicolumn{2}{c}{0.29\,/\,0.99} & \multicolumn{2}{c}{0.63\,/\,0.14} \\
    \bottomrule
  \end{tabular}}
\end{table}

\para{Setup and discussion.}
We evaluate \name{} and base Wan2.2-I2V-A14B~\cite{wan2025wan} on all 16 start frames across both prompt styles and 3 seeds (96 videos per model), alongside the released Wan~2.1 videos (\Cref{tab:morpheus}). Base Wan~2.2 generates locally smooth curves that fit generic motion families well, giving a high Dynamical score, yet it routinely violates energy and momentum conservation: falling apples drift at constant speed, bouncing balls accelerate upward out of frame, and colliding spheres spawn extra objects. Grounding trajectories in a compiled visual program raises Physical Invariance from 0.51 to 0.77, lifts the total score from 0.67 to 0.79, and cuts discards in half. Dynamical accuracy nearly matches the base model overall (0.81 vs.\ 0.82) and leads (0.88 vs.\ 0.85) outside the spring setup, where the benchmark fits only the first 9 frames as the mass is released from rest (while our spring Physical Invariance reaches 0.99 vs.\ 0.14).

\subsection{Visual Priors of the Base Model}
\label{supp:priors}
\begin{figure*}[t]
\centering
\includegraphics[width=\linewidth]{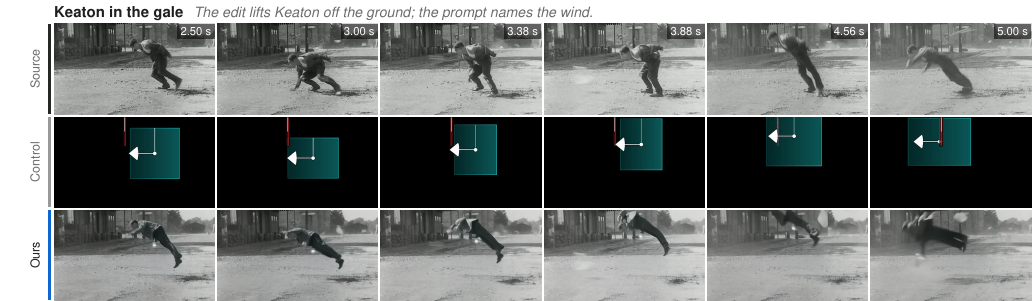}
\caption{\textbf{Visual priors of the base video model.} On a clip from \emph{Steamboat Bill, Jr.}~(1928), our edited control only lifts an upright 2D box facing left. The generator supplies the secondary physics, tilting Keaton flat into the gale with trailing legs and a grounded shadow.}
\label{fig:keaton}
\end{figure*}

Because pretrained video generators already encode strong priors over 3D pose, lighting, and secondary motion, a visual program does not need 3D meshes or cloth simulation. The program specifies coarse placement and timing, while the generator supplies the physical details that fit the scene. In \Cref{fig:keaton}, our edit on \emph{Steamboat Bill, Jr.}~(1928) simply lifts Buster Keaton's 2D box into the air with a left-facing arrow. Although the control is an upright rectangle, the model infers the gale from the clip and prompt, tilting Keaton's body horizontally into the wind with trailing legs, blowing street debris past him, and keeping his shadow on the ground.

\subsection{Physics and Interactions in the Compiler}
\label{supp:physics}
Instead of keyframing contacts by hand, the author declares initial velocities, materials, and collision groups, and the compiler integrates sphere proxies at 480\,Hz under gravity ($9.81\,\mathrm{m/s^2}$). Material presets fix restitution, friction, density, and fragility (\Cref{supp:compilation}), so a rubber ball rebounds, clay stops dead, and breakable objects striking above $1.6\,\mathrm{m/s}$ shatter into part trajectories. Collision groups exchange momentum along their line of centers, so a heavy body barely shifts when struck by a light one while sending a lighter target away faster. The solver also handles inclined rolling with acceleration $g\sin\phi/(1+k)$ for inertia factor $k$, deformation, and buoyancy from relative density. Because physics is integrated on the world clock before time warping, freezes, rewinds, and slow motion replay the exact same contacts. Phenomena beyond rigid bodies follow kinematic rules: anchored box growth by height, area, or volume for pouring, spreading, or inflating. We use part entities to represent other effects like effervescence or smoke.

\section{Discussion}
\label{supp:discussion}

\subsection{Why Combine a Compiler with a Video Model}
\label{supp:rationale}
Pretrained video generators model local appearance and 3D scene geometry well~\cite{wang2026genception}, but struggle to coordinate multiple objects, time interactions, or obey conservation laws~\cite{motamed2025physicsiq,kang2025howfar}. Prior controllable generators either ask users to hand-craft dense 3D proxies or point tracks~\cite{geng2025motionprompting,bhat2026loosecontrolvideo} or restrict LLM planning to coarse boxes or camera paths~\cite{lin2024videodirectorgpt,kizil2026lamp}. \name{} divides the task along each module's strength: a deterministic compiler resolves multi-object trajectories, camera projection, and physics into one 2D control video, and the diffusion model renders pixels. This lets a single authorable representation span layout, timing, rotation, occlusion, camera motion, physics, text, and video editing (\Cref{tab:capabilities}).

\begin{table}[t]
  \centering
  \tablesetup
  \small
  \caption{\textbf{Capabilities of controllable video representations.} \name{} unifies layout, timing, rotation, camera motion, physics, text, and editing in one representation authorable from text (\yes{}~supported, \some{}~partial or manual, \no{}~unsupported).}
  \setlength{\tabcolsep}{2.5pt}
  \resizebox{\linewidth}{!}{%
  \begin{tabular}{@{}lcccccccc@{}}
    \toprule
    \rowcolor{tabhead}\headcol{Method} & \headcol{Layout} & \headcol{Timing} & \headcol{Rotation} & \headcol{Depth} & \headcol{Camera} & \headcol{Physics} & \headcol{Text} & \headcol{Edit} \\
    \midrule
    Boximator~\cite{wang2024boximator} & \yes & \some & \no & \no & \no & \no & \no & \no \\
    Motion Prompting~\cite{geng2025motionprompting} & \yes & \yes & \yes & \some & \yes & \no & \no & \no \\
    LooseControlVideo~\cite{bhat2026loosecontrolvideo} & \yes & \some & \yes & \yes & \yes & \no & \no & \some \\
    MinT~\cite{wu2025mint} & \no & \yes & \no & \no & \no & \no & \yes & \no \\
    VideoDirectorGPT~\cite{lin2024videodirectorgpt} & \yes & \some & \no & \no & \no & \no & \yes & \no \\
    MotionAgent~\cite{liao2025motionagent} & \yes & \some & \no & \no & \yes & \no & \yes & \no \\
    LAMP~\cite{kizil2026lamp} & \no & \yes & \no & \no & \yes & \no & \yes & \some \\
    \rowcolor{tabours}\textbf{\name (ours)} & \yes & \yes & \yes & \some & \yes & \some & \yes & \yes \\
    \bottomrule
  \end{tabular}}
  \label{tab:capabilities}
\end{table}

\subsection{Natural Parameters for Interactive Control}
\label{supp:sliders}
With point tracks or per-frame boxes, changing an object's speed or path curvature requires editing dozens of frames simultaneously. In our DSL, high-level choices such as onset time, easing, path bend, spin rate, orbit angle, launch speed, and material appear as single symbolic parameters. Because compilation takes milliseconds and CPU rasterization under a second, numeric arguments map automatically to live UI sliders (\Cref{fig:ui-studio,supp:ui}) that propagate causal consequences at once: raising a ball's launch speed updates both impact timing and downstream scatter, and changing its material from rubber to clay removes the bounce. Varying one parameter under a fixed prompt and seed likewise produces clean counterfactual pairs (Table~6).

\begin{table*}[t]
  \centering
  \tablesetup
  \small
  \setlength{\tabcolsep}{3pt}
  \caption{\textbf{Category breakdown on the \nRealItems{} realistic scenes.} Tracking compares fine-tuned translucent boxes with \name{} (boxes\,/\,ours). All 150 prompts were independently composed by an LLM without access to our DSL. Preference columns show how often the VLM judge and human raters prefer \name{} pooled across all baselines on Structure, Realism, and Instruction (S\,/\,R\,/\,I), and VLM Structure preference over boxes alone (user-study scene counts in parentheses).}
  \label{tab:real-categories}
  \resizebox{\linewidth}{!}{%
  \begin{tabular}{@{}llccccccc@{}}
    \toprule
    \rowcolor{tabhead} & & & \multicolumn{3}{c}{\headgroup{Boxes\,/\,ours}} & \multicolumn{2}{c}{\headgroup{VLM prefers ours}} & \headgroup{Human prefers ours} \\
    \cmidrule(lr){4-6} \cmidrule(lr){7-8} \cmidrule(l){9-9}
    \rowcolor{tabhead}\headcol{Category} & \headcol{Example scenes} & \headcol{$n$} & \headcol{mIoU}$\uparrow$ & \headcol{Path}$\downarrow$ & \headcol{Timing (s)}$\downarrow$ & \headcol{S\,/\,R\,/\,I, all} & \headcol{S, boxes} & \headcol{S\,/\,R\,/\,I (scenes)} \\
    \midrule
    Camera moves & dolly, crane, orbit, whip pan, dolly zoom & 16 & 0.42\,/\,0.47 & 7.50\,/\,4.39 & 0.35\,/\,0.19 & 0.75\,/\,0.67\,/\,0.69 & 0.75 & 0.74\,/\,0.76\,/\,0.77 (1)  \\
    Occlusion and depth & passing behind, swaps, shell game & 15 & 0.55\,/\,0.58 & 2.26\,/\,1.91 & 0.15\,/\,0.17 & 0.77\,/\,0.73\,/\,0.77 & 0.60 & 1.00\,/\,1.00\,/\,1.00 (1) \\
    Direction and paths & diagonal traffic, parking, races & 20 & 0.45\,/\,0.45 & 7.42\,/\,6.20 & 0.26\,/\,0.19 & 0.65\,/\,0.68\,/\,0.62 & 0.45 & 0.84\,/\,0.73\,/\,0.92 (1) \\
    Spin and turning & gears, carousel, reversing fan & 13 & 0.50\,/\,0.62 & 4.68\,/\,2.15 & 0.18\,/\,0.10 & 0.63\,/\,0.52\,/\,0.62 & 0.54 & 0.87\,/\,0.84\,/\,0.89 (1) \\
    Facing, gaze, articulation & turning heads, robot arm, hands & 21 & 0.56\,/\,0.60 & 3.20\,/\,2.51 & 0.18\,/\,0.11 & 0.76\,/\,0.75\,/\,0.70 & 0.67 & 0.77\,/\,0.79\,/\,0.80 (2) \\
    Physics and contacts & billiards, curling, falling glass & 18 & 0.56\,/\,0.57 & 3.71\,/\,3.52 & 0.10\,/\,0.16 & 0.64\,/\,0.64\,/\,0.61 & 0.44 & 0.91\,/\,0.83\,/\,0.88 (3) \\
    Time warps & freeze, rewind, slow motion, loop & 11 & 0.46\,/\,0.50 & 5.71\,/\,6.08 & 0.14\,/\,0.18 & 0.73\,/\,0.70\,/\,0.70 & 0.64 & 0.82\,/\,0.70\,/\,0.91 (2) \\
    Crowds (7--9 entities) & market street, reef, airport apron & 9 & 0.34\,/\,0.36 & 7.87\,/\,6.02 & 0.35\,/\,0.21 & 0.53\,/\,0.67\,/\,0.58 & 0.33 & 0.84\,/\,0.84\,/\,0.76 (1) \\
    Effects and stylized shots & wipes, dissolves, portal, camera shake & 17 & 0.49\,/\,0.58 & 4.20\,/\,3.56 & 0.36\,/\,0.23 & 0.81\,/\,0.74\,/\,0.75 & 0.82 & 0.87\,/\,0.76\,/\,0.95 (2) \\
    Cuts, focus, creative & jump cuts, focus pull, nesting dolls & 10 & 0.42\,/\,0.52 & 7.22\,/\,4.15 & 0.13\,/\,0.07 & 0.82\,/\,0.68\,/\,0.80 & 0.60 & 0.68\,/\,0.57\,/\,0.68 (1) \\
    \midrule
    All & & 150 & 0.49\,/\,0.53 & 5.16\,/\,3.93 & 0.22\,/\,0.16 & 0.71\,/\,0.68\,/\,0.68 & 0.59 & 0.84\,/\,0.79\,/\,0.86 (15) \\
    \bottomrule
  \end{tabular}}
\end{table*}

\subsection{Limitations and Failure Modes}
\label{supp:failures}
The compiler computes physical events with simple sphere proxies and material priors, and the generator follows the resulting trajectories rather than enforcing physical laws itself. While sphere proxies capture center-of-mass contacts faithfully, shape-dependent interactions such as toppling domino chains still require explicit keyframes; a full physics simulator would make this more faithful. We train on motion graphics alone to show that they are a rich source of exact spatiotemporal supervision; mixing them with real videos and inferred controls is left to future work. Entities are drawn as 2D boxes, which are easy to manipulate but convey rotation in depth only through the facing cue; oriented 3D boxes could be drawn where needed. Overlapping entities with similar textures can also briefly blend during long occlusions. Finally, in real-video editing, removing a large foreground object relies on the generator's background prior to fill the uncovered region and can occasionally leave a box outline (inherited from the base editing pipeline and also seen in other methods like LCV~\cite{bhat2026loosecontrolvideo}).

\section{Additional Results}
\label{supp:results}

\subsection{Realistic Scenes}
\label{supp:results-cat}
\label{supp:results-real}

\begin{figure*}[p]
\centering
\includegraphics[width=\linewidth]{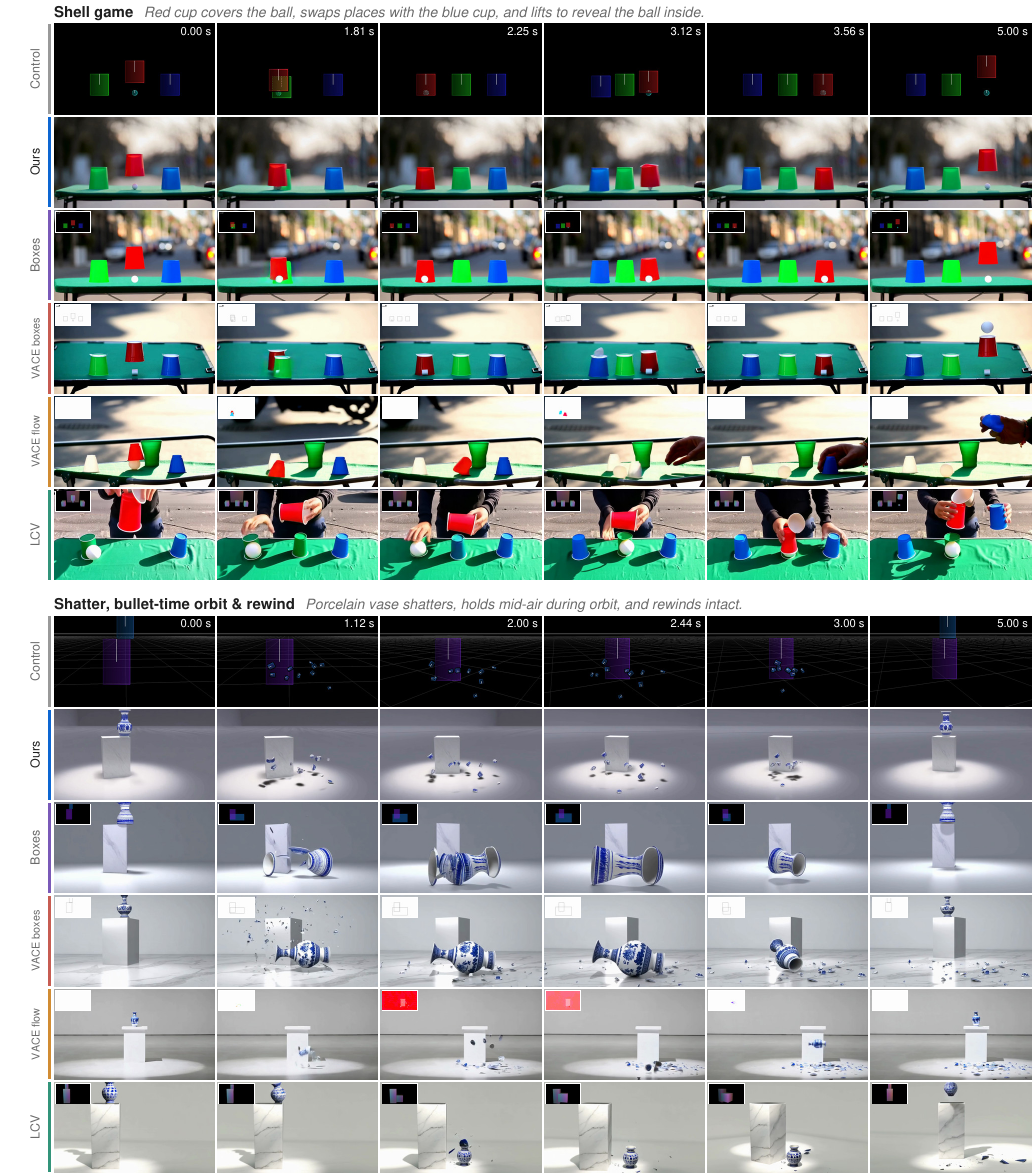}
\caption{\textbf{Comparison on realistic generation.} Compiled control and output of \name{} alongside all four baselines, with each baseline's control input shown as a corner inset. \name{} tracks the hidden ball across cup swaps (\emph{Shell game}) and shatters, freezes during a camera orbit, and reassembles the vase (\emph{Shatter, bullet-time orbit \& rewind}).}
\label{fig:comp-t2v-a}
\end{figure*}

\Cref{fig:comp-t2v-a,fig:comp-t2v-b} compare \name{} with all four controllable baselines on scenes requiring multi-step occlusion tracking, bullet-time fracture and rewind, progressive stroke reveals, and explicit spin direction. External baselines swap object identities when cups cross, paint the entire mural on frame~0 instead of following the brush, or stall during camera orbits and spins, whereas \name{} tracks every stage of the program. \Cref{fig:t2v-a,fig:t2v-b} show further generations across camera rigs, buoyancy, and visual effects.

\para{Where visual programs add the most over boxes.}
In Table~1, fine-tuning Fun-Control on motion-graphics boxes already outperforms box models trained on natural video, confirming that exact template trajectories transfer zero-shot to realistic footage without degrading VBench quality. Splitting the 150 scenes by category (\Cref{tab:real-categories}) shows where our full cue vocabulary adds further gains over those same compiled boxes. On pure translation and collision categories, boxes and visual programs perform similarly because both share the compiler's trajectories. By contrast, path error drops sharply on camera moves, spin and turning, focus and cuts, visual effects, and multi-entity crowds, where plain boxes leave orientation, depth layering, camera horizon, or effect regions underspecified. Both human raters and the VLM judge prefer \name{} across most categories.

\para{Significance over boxes.} A paired bootstrap over the 150 scenes (\Cref{tab:boot-boxes}) confirms significant gains over compiled boxes on placement, path, direction, timing, ordering, and spin after Holm correction. \name{} is also ahead on onset and Z-order, both on average and in more scenes (24 vs.\ 12, 27 vs.\ 17), with intervals that include zero at these scene counts; persistence is on par.

\begin{table}[!ht]
  \centering
  \tablesetup
  \small
  \setlength{\tabcolsep}{2.5pt}
  \caption{\textbf{Paired comparison with translucent colored object boxes on the 150 realistic scenes.} $\Delta$ is the mean per-scene difference (ours $-$ boxes) with a 95\% bootstrap interval (20{,}000 scene resamples); $p$ is the two-sided bootstrap $p$-value, Holm-corrected over the nine metrics. $n$ counts scenes where the metric is defined; the last column counts scenes where ours is better\,/\,worse.}
  \label{tab:boot-boxes}
  \resizebox{\linewidth}{!}{%
  \begin{tabular}{@{}lcccccc@{}}
    \toprule
    \rowcolor{tabhead}\headcol{Metric} & \headcol{$n$} & \headcol{Ours} & \headcol{Boxes} & \headcol{$\Delta$ [95\% CI]} & \headcol{$p$} & \headcol{B\,/\,W} \\
    \midrule
    mIoU $\uparrow$ & 150 & 0.531 & 0.487 & $+$0.044 {\scriptsize[$+$0.020, $+$0.068]} & $<$0.001 & 90\,/\,60 \\
    Path $\downarrow$ & 150 & 3.93 & 5.16 & $-$1.23 {\scriptsize[$-$2.03, $-$0.49]} & 0.007 & 88\,/\,62 \\
    Direction $\uparrow$ & 138 & 0.904 & 0.852 & $+$0.051 {\scriptsize[$+$0.017, $+$0.087]} & 0.016 & 27\,/\,10 \\
    Timing $\downarrow$ & 139 & 0.164 & 0.221 & $-$0.057 {\scriptsize[$-$0.100, $-$0.016]} & 0.026 & 68\,/\,48 \\
    Order $\uparrow$ & 122 & 0.882 & 0.825 & $+$0.057 {\scriptsize[$+$0.017, $+$0.101]} & 0.026 & 33\,/\,15 \\
    Spin $\uparrow$ & 27 & 0.577 & 0.269 & $+$0.309 {\scriptsize[$+$0.117, $+$0.491]} & 0.017 & 16\,/\,3 \\
    Onset $\downarrow$ & 63 & 0.242 & 0.290 & $-$0.048 {\scriptsize[$-$0.112, $+$0.014]} & 0.377 & 24\,/\,12 \\
    Z-order $\uparrow$ & 54 & 0.483 & 0.437 & $+$0.029 {\scriptsize[$-$0.058, $+$0.112]} & 1.000 & 27\,/\,17 \\
    Persist $\uparrow$ & 46 & 0.844 & 0.866 & $-$0.022 {\scriptsize[$-$0.109, $+$0.054]} & 1.000 & 2\,/\,3 \\
    \bottomrule
  \end{tabular}}
\end{table}

\subsection{Real-Video Editing}
\label{supp:results-edit}
\begin{figure*}[p]
\centering
\includegraphics[width=\linewidth]{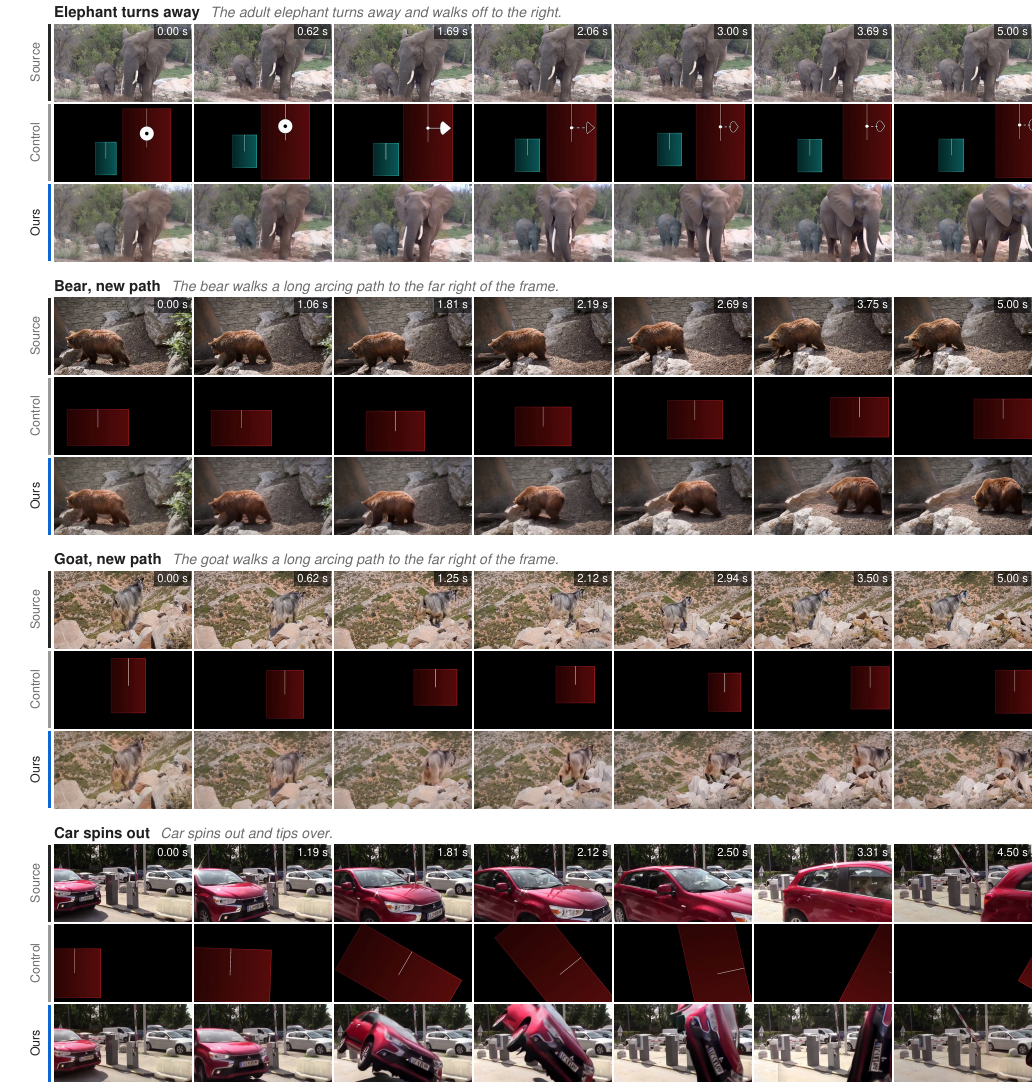}
\caption{\textbf{Real-video editing: trajectories and motion.} Source video, edited control, and our edited output for turning an elephant away, rerouting a bear and a goat, and spinning out a parked car.}
\label{fig:edits-a}
\end{figure*}

\Cref{fig:comp-edit-b,fig:comp-edit-a} compare \name{} against VACE and LCV on real-video edits spanning occlusion-ordered paths, object insertion, rack focus, and bullet-time freezes. \Cref{fig:edits-a,fig:edits-b} show further trajectory, removal, and manipulation edits, and \Cref{fig:edits-meerkats,fig:edits-light} apply four distinct program edits to a single input video, including group choreography and stage relighting.

\begin{table}[!ht]
  \centering
  \tablesetup
  \small
  \setlength{\tabcolsep}{3pt}
  \caption{\textbf{Real-video editing preference by category.} VLM columns count clips out of 52 where \name{} is preferred on instruction following. Human columns show the share of user-study trials preferring \name{} pooled across both baselines.}
  \label{tab:edit-categories}
  \resizebox{\linewidth}{!}{%
  \begin{tabular}{@{}lccccc@{}}
    \toprule
    \rowcolor{tabhead} & & \multicolumn{2}{c}{\headgroup{VLM}} & \multicolumn{2}{c}{\headgroup{Human}} \\
    \cmidrule(lr){3-4} \cmidrule(l){5-6}
    \rowcolor{tabhead}\headcol{Category} & \headcol{Clips} & \headcol{vs.\ LCV} & \headcol{vs.\ VACE} & \headcol{Clips} & \headcol{Prefer ours} \\
    \midrule
    Change location or path & 11 & 11 & 9 & 2 & 0.82 \\
    Add or remove & 10 & 9 & 4 & 2 & 0.67 \\
    Camera move & 7 & 5 & 6 & 2 & 0.63 \\
    Change count & 6 & 5 & 2 & 2 & 0.90 \\
    Move and turn & 5 & 2 & 4 & 1 & 0.95 \\
    Lighting & 4 & 4 & 4 & 2 & 0.90 \\
    Visual effect & 3 & 3 & 3 & 1 & 1.00 \\
    Speed & 2 & 2 & 0 & -- & -- \\
    In front or behind & 2 & 2 & 2 & 1 & 1.00 \\
    Time freeze & 1 & 1 & 1 & 1 & 0.95 \\
    Focus & 1 & 1 & 1 & 1 & 1.00 \\
    \midrule
    All & 52 & 45 & 36 & 15 & 0.85 \\
    \bottomrule
  \end{tabular}}
\end{table}

Across the eleven edit categories in \Cref{tab:edit-categories}, \name{} wins consistently on trajectory changes, camera moves, turning, lighting, visual effects, depth ordering, time freezes, and focus pulls, while VACE is competitive mainly on simple additions or removals that reduce to local inpainting. This also explains the difference between pixel and human metrics in Table~5. Tracking each changed entity against the edited program on the 48 clips with a tracked changed entity (removals and one speed edit have none), VACE leaves the unedited entities in place slightly better than \name{} (mIoU 0.83 vs.\ 0.80) but reaches the edited state much less often: the edited entity's mIoU is 0.51 for VACE and 0.66 for ours, and the edit is not carried out (edited-entity mIoU $<0.3$) in 13 of 48 clips for VACE and 13 for LCV, against 3 for ours. In pixels, on the 37 local edits VACE changes the edited region less than ours (mean absolute difference from the source 23.6 vs.\ 27.1 grey levels) and the background much less (5.3 vs.\ 7.5). VACE's higher background PSNR thus comes partly from editing less, which also looks clean to a frame-level VLM judge, whereas human raters prefer \name{} on edit completion, background preservation, and realism alike. Compared with LCV, whose expanded 3D-box masks leave visible boundary seams, our masked conditioning blends smoothly into unedited regions.

\subsection{Preference Study Statistics}
\label{supp:results-pref}
Across both user studies, participants prefer \name{} over every baseline on every criterion, with every 95\% interval above chance (\Cref{tab:stats-human}). Because each participant answers many trials on only 15 scenes, the intervals come from a two-way cluster bootstrap that resamples participants and scenes, and the participant-level sign test (one preference per participant) gives $p \le 0.031$ after Holm correction. The VLM judge shows the same clear margin over all external baselines on realistic generation and on the 150-clip motion-graphics benchmark (\Cref{tab:stats-vlm}). Against our fine-tuned box baseline, human preference is stronger than VLM preference (76--80\% vs.\ 55--62\%), perhaps because human raters can notice nuances like reversed spins, flat depth ordering, and missing facing turns that VLMs might overlook. On the 60 pairs evaluated by both (\Cref{tab:vlm-human}), VLM choices match individual human votes 76\% of the time, nearly matching the 78\% agreement between two human participants.

\begin{table}[!ht]
  \centering
  \tablesetup
  \small
  \setlength{\tabcolsep}{2.5pt}
  \caption{\textbf{Human preference studies.} Share of completed 2AFC trials preferring \name{}, with 95\% two-way cluster-bootstrap intervals in brackets (600 comparisons per study; see \Cref{supp:preference}).}
  \label{tab:stats-human}
  \resizebox{\linewidth}{!}{%
  \begin{tabular}{@{}lcccc@{}}
    \toprule
    \rowcolor{tabhead}\headcol{\name vs.} & \headcol{$n$} & \headcol{Structure} & \headcol{Realism} & \headcol{Instruction} \\
    \midrule
    \rowcolor{tabgroup}\multicolumn{5}{@{}l}{\grouplabel{Realistic scenes}} \\
    Translucent colored object boxes & 150 & 0.80 {\scriptsize[0.66, 0.93]} & 0.76 {\scriptsize[0.60, 0.91]} & 0.78 {\scriptsize[0.62, 0.92]} \\
    VACE, boxes & 150 & 0.88 {\scriptsize[0.75, 0.97]} & 0.88 {\scriptsize[0.74, 0.98]} & 0.89 {\scriptsize[0.79, 0.98]} \\
    VACE, optical flow & 150 & 0.82 {\scriptsize[0.68, 0.93]} & 0.73 {\scriptsize[0.57, 0.86]} & 0.86 {\scriptsize[0.73, 0.96]} \\
    LooseControlVideo & 150 & 0.87 {\scriptsize[0.75, 0.96]} & 0.78 {\scriptsize[0.62, 0.90]} & 0.92 {\scriptsize[0.82, 0.99]} \\
    \midrule
    \rowcolor{tabgroup}\multicolumn{5}{@{}l}{\grouplabel{Real-video editing (600 trials; Edit / Keep / Realism)}} \\
    LooseControlVideo & 300 & 0.84 {\scriptsize[0.70, 0.95]} & 0.79 {\scriptsize[0.66, 0.90]} & 0.72 {\scriptsize[0.58, 0.85]} \\
    VACE, boxes & 300 & 0.85 {\scriptsize[0.73, 0.95]} & 0.72 {\scriptsize[0.58, 0.85]} & 0.74 {\scriptsize[0.59, 0.87]} \\
    \bottomrule
  \end{tabular}}
\end{table}

\begin{table}[!ht]
  \centering
  \tablesetup
  \small
  \setlength{\tabcolsep}{2.5pt}
  \caption{\textbf{VLM judge preferences.} Share of 2AFC comparisons preferring \name{}, with 95\% Wilson intervals in brackets. Motion graphics are judged on all 150 held-out clips alongside the ground-truth reference render.}
  \label{tab:stats-vlm}
  \label{tab:preference-mg}
  \resizebox{\linewidth}{!}{%
  \begin{tabular}{@{}lcccc@{}}
    \toprule
    \rowcolor{tabhead}\headcol{\name vs.} & \headcol{$n$} & \headcol{Structure} & \headcol{Realism / Quality} & \headcol{Instruction} \\
    \midrule
    \rowcolor{tabgroup}\multicolumn{5}{@{}l}{\grouplabel{Realistic scenes}} \\
    Translucent colored object boxes & 150 & 0.59 {\scriptsize[0.51, 0.67]} & 0.56 {\scriptsize[0.48, 0.64]} & 0.57 {\scriptsize[0.49, 0.65]} \\
    VACE, boxes & 150 & 0.73 {\scriptsize[0.66, 0.80]} & 0.67 {\scriptsize[0.59, 0.74]} & 0.71 {\scriptsize[0.63, 0.77]} \\
    VACE, optical flow & 150 & 0.75 {\scriptsize[0.68, 0.82]} & 0.75 {\scriptsize[0.68, 0.82]} & 0.73 {\scriptsize[0.65, 0.79]} \\
    LooseControlVideo & 150 & 0.77 {\scriptsize[0.70, 0.83]} & 0.74 {\scriptsize[0.66, 0.80]} & 0.73 {\scriptsize[0.65, 0.79]} \\
    \midrule
    \rowcolor{tabgroup}\multicolumn{5}{@{}l}{\grouplabel{Motion graphics, with the reference render}} \\
    Translucent colored object boxes & 150 & 0.62 {\scriptsize[0.54, 0.69]} & 0.55 {\scriptsize[0.47, 0.62]} & 0.62 {\scriptsize[0.54, 0.69]} \\
    VACE, boxes & 150 & 0.90 {\scriptsize[0.84, 0.94]} & 0.70 {\scriptsize[0.62, 0.77]} & 0.88 {\scriptsize[0.82, 0.92]} \\
    VACE, flow of the reference & 150 & 0.65 {\scriptsize[0.57, 0.72]} & 0.78 {\scriptsize[0.71, 0.84]} & 0.65 {\scriptsize[0.57, 0.72]} \\
    Dense text + timeline & 150 & 0.78 {\scriptsize[0.71, 0.84]} & 0.70 {\scriptsize[0.62, 0.77]} & 0.75 {\scriptsize[0.67, 0.81]} \\
    Text with box coordinates & 150 & 0.80 {\scriptsize[0.73, 0.86]} & 0.70 {\scriptsize[0.62, 0.77]} & 0.80 {\scriptsize[0.73, 0.86]} \\
    \midrule
    \rowcolor{tabgroup}\multicolumn{5}{@{}l}{\grouplabel{Real-video editing (Edit / Keep / Realism)}} \\
    LooseControlVideo & 52 & 0.87 {\scriptsize[0.75, 0.93]} & 0.75 {\scriptsize[0.62, 0.85]} & 0.67 {\scriptsize[0.54, 0.78]} \\
    VACE, boxes & 52 & 0.69 {\scriptsize[0.56, 0.80]} & 0.44 {\scriptsize[0.32, 0.58]} & 0.48 {\scriptsize[0.35, 0.61]} \\
    \bottomrule
  \end{tabular}}
\end{table}

\begin{table}[!ht]
  \centering
  \tablesetup
  \small
  \setlength{\tabcolsep}{4pt}
  \caption{\textbf{Agreement between human raters and the VLM judge.} Evaluated on the 60 shared pairs (\nStudyItems{} scenes $\times$ 4 baselines). VLM agreement with individual human votes (\emph{Vote}) nearly matches pairwise inter-human agreement (\emph{Human}).}
  \label{tab:vlm-human}
  \resizebox{\linewidth}{!}{%
  \begin{tabular}{@{}lcccc@{}}
    \toprule
    \rowcolor{tabhead}\headcol{Question} & \headcol{Vote} & \headcol{Human} & \headcol{Majority} & \headcol{AUC} \\
    \midrule
    Structure & 0.77 {\scriptsize[0.69, 0.84]} & 0.78 & 0.83 & 0.75 {\scriptsize[0.54, 0.94]} \\
    Realism & 0.75 {\scriptsize[0.68, 0.81]} & 0.73 & 0.83 & 0.78 {\scriptsize[0.58, 0.93]} \\
    Instruction & 0.77 {\scriptsize[0.69, 0.85]} & 0.83 & 0.83 & 0.70 {\scriptsize[0.48, 0.89]} \\
    \midrule
    All & 0.76 {\scriptsize[0.72, 0.80]} & 0.78 & 0.83 & 0.74 {\scriptsize[0.62, 0.84]} \\
    \bottomrule
  \end{tabular}}
\end{table}

\subsection{Motion Graphics and Program Edits}
\label{supp:results-mg}
\label{supp:results-edits}
In our evaluation, we use 150 unseen motion-graphics clips collected externally with permissible licenses (Table~2 and \Cref{fig:comp-mg} from 64 templates which we parametrically vary. We shall release this benchmark.

On single-factor counterfactual edits under a fixed prompt and seed (Table~6), plain boxes match \name{} when the edit only shifts timing, speed, path, or size, while timed text fails to localize changes. For edits that boxes cannot express, \name{} succeeds on 100\% of spin reversals, 80\% of depth-order swaps, and 67\% of facing flips while keeping unedited entities stable. Box and text baselines show near-zero drift on facing flips only because their control inputs are blind to facing, producing the exact same video before and after the edit.

\section{Method and Implementation Details}
\label{supp:method-more}
\label{supp:data-training}
\label{supp:authoring-editing}

\subsection{Visual Programs and the DSL}
\label{supp:dsl}
\begin{figure}[t]
\centering
\includegraphics[width=\columnwidth]{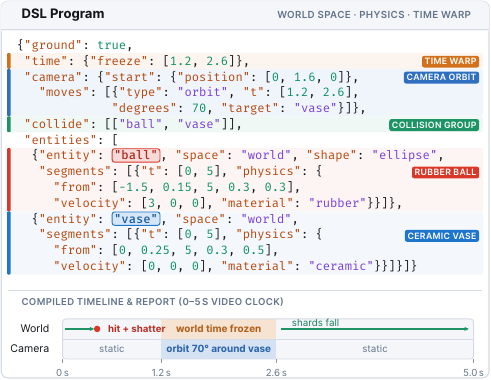}
\vspace{-1.2em}
\caption{\textbf{Minimal DSL program and compiled schedule.} A rubber ball rolls into a ceramic vase in one collision group. From 15 lines of DSL, the compiler resolves the impact and shatter on the world clock, freezes world time over $[1.2, 2.6]$\,s, and orbits the camera $70^\circ$ around the frozen shards.}
\label{fig:dsl-example}
\end{figure}

\para{Entities and coordinate spaces.}
Programs span $F = 81$ frames at 16\,fps (5\,s). Each entity $e_i \in \mathcal{E}$ lives either on the screen (default), with state $(x, y, w, h, \theta, \alpha)$ in pixels on a $1280\times720$ reference canvas, clockwise degrees, and percent opacity (defaulting to $\theta=0$, $\alpha=100$), or in 3D world space with metric state $(X, Y, Z, W, H, \theta, \alpha)$ in meters ($X$ right, $Y$ up from ground plane $Y=0$, $Z$ forward; \Cref{fig:dsl-example}). Screen and world entities can share one program, for instance keeping a title fixed on screen while a moving camera films a 3D scene behind it. Entities take role \emph{object} (including \emph{text}), \emph{effect} (lights, glows, smoke, sparks), or full-frame \emph{backdrop}, with primitive shapes rectangle, ellipse, ring, star, regular polygon, free path, or text.

\para{Timed actions.}
An entity's behavior is a list of action segments over world-time intervals $[t_0, t_1]$ in seconds. A segment interpolates linearly between states, bends along a quadratic B\'ezier curve through a control point, orbits a center, rolls without slipping, follows explicit keys, or runs proxy physics or kinematic growth rules (\Cref{supp:physics}). For rolling without slip with step $\Delta\mathbf{p}_{f'} := (\Delta x_{f'}, \Delta y_{f'})$, rotation accumulates along the path as
\begin{equation}
\label{eq:roll}
\theta(f) := \theta(f_0) + \frac{180}{\pi} \sum_{f'=f_0+1}^{f} \frac{\operatorname{sgn}(\Delta x_{f'})\,\lVert\Delta\mathbf{p}_{f'}\rVert_2}{h/2}.
\end{equation}
Segment easing $e(u)$ supports linear, cubic ease-in, ease-out, ease-in-out (default, with linear for orbits), overshoot (\emph{back}), and discrete \emph{steps}.

\para{Depth order, facing, and relations.}
Smaller depth ranks $z_i(f)$ draw in front. Screen entities change rank via timed ordering actions (\eg, passing behind another entity from 1.5\,s onward), whereas world entities take $z_i(f)$ from camera depth at every frame. Facing $\orient_i(f)$ accepts cardinal words (\emph{camera}, \emph{away}, \emph{left}, \emph{right} for $0^\circ$, $180^\circ$, $-90^\circ$, $90^\circ$ yaw), explicit $(\psi,\phi)$ keys, \emph{travel} (aligned with velocity), world compass headings, or \emph{look at} targeting another entity. Because facing is expressed relative to the camera, a stationary world entity updates its facing glyph automatically as the camera orbits around it. Parent-child attachments compose local transforms as $\state_c(f) := \state_p(f) \oplus \state_c^{\mathrm{loc}}(f)$ before flattening to per-frame states.

\para{Camera, time warps, and operators.}
The camera $\cam$ defaults to eye height $(0, 1.6, 0)$\,m with focal length $\focal = 1100$\,px ($\approx 60^\circ$ horizontal field of view) and composes timed moves in video time: dolly, truck, and pedestal (meters); pan, tilt, and roll (degrees); zoom (focal-length multiplier); dolly zoom (scaling $\focal$ with target distance so the subject keeps its screen size); orbit, crane, and look-at (referencing a 3D point or moving entity); whip pan; handheld shake; and explicit camera keys. Moves apply in order on the pose left by earlier moves. The time warp $\warp$ maps video frames to entity world time via a constant rate, reversal, freeze interval, rate ramp, explicit $(t_{\mathrm{video}}, t_{\mathrm{world}})$ keys, or presets (slow motion, ping-pong, zig-zag, steps, loop), globally or per entity ($\warp_i := \warp_i^e \circ \warp$), while leaving $\cam(f)$ on video time. Compiled keyframes can also be edited directly by pure operators $\op: \prog \mapsto \prog'$: spatial operators (shift, mirror, scale path or size, reverse spin) transform keyframe values in place, while temporal operators (speed, delay, ease, reverse, repeat, stagger) resample dense curves at fractional frames and re-simplify within tight tolerances ($0.6$\,px, $0.6^\circ$, $1\%$).

\subsection{Compiler, Projection, and Keyframes}
\label{supp:compilation}
\para{World-clock evaluation.}
The compiler evaluates every entity's segments on the world clock and samples them at $\tau = \warp_i(f)$ for each output frame $f \in \{0,\dots,F-1\}$. Curved segments replace the linear blend of Eq.~(3) with the quadratic B\'ezier curve $(1-e(u))^2\mathbf{q}_a + 2(1-e(u))e(u)\mathbf{q}_c + e(u)^2\mathbf{q}_b$ through control point $\mathbf{q}_c$. Spin offsets add to $\theta$, while facing, depth rank, and blur are evaluated on separate channels so independent actions compose cleanly. Under slow motion, physical and curved trajectories are sampled at fractional world times rather than quantized frames, keeping slowed arcs smooth.

\para{Pinhole camera and billboard projection.}
A camera $\cam(f) := (\mathbf{t}, \psi_c, \phi_c, \rho_c, \focal)$ with position $\mathbf{t} \in \mathbb{R}^3$, pan $\psi_c$, tilt $\phi_c$, roll $\rho_c$, and focal length $\focal$ transforms a world point $\mathbf{X} = (X, Y, Z)^\top$ into camera coordinates $(X', Y', d)^\top := \mathbf{R}_{\psi_c,\phi_c}(\mathbf{X} - \mathbf{t})$ and projects it onto the canvas as
\begin{equation}
\label{eq:pinhole}
\proj_{\cam}(\mathbf{X}) := \mathbf{u}_0 + \frac{\focal}{d}\,\mathbf{R}_{\rho_c}\!\begin{bmatrix} X' \\ -Y' \end{bmatrix},
\end{equation}
where $\mathbf{u}_0$ is the canvas center, $\mathbf{R}_{\psi_c,\phi_c}$ rotates by yaw and pitch, and $\mathbf{R}_{\rho_c}$ rolls the image plane (points behind the near plane $d < 0.3$\,m are clipped). For a world-space part with trajectory $\mathbf{X}_{ij}(t)$ and metric dimensions $(W_{ij}, H_{ij})$, Eq.~(4) evaluates billboards facing the camera:
\begin{equation}
\label{eq:compile3d}
\begin{aligned}
(x,y) &:= \proj_{\cam(f)}\!\big(\mathbf{X}_{ij}(\warp_i(f))\big),\\
(w,h) &:= \frac{\focal(f)}{d_{ij}(f)}(W_{ij},H_{ij}),\quad z_i(f) := d_{ij}(f),
\end{aligned}
\end{equation}
with image-plane rotation $\theta + \rho_c(f)$ and world facing rotated by $\mathbf{R}_{\psi_c,\phi_c}$ into camera-relative $(\psi_i(f), \phi_i(f))$. Because $d_{ij}(f)$ is camera-axis depth rather than Euclidean distance, a dolly scales boxes by inverse depth and creates parallax across layers, whereas a zoom scales $\focal(f)$ uniformly. World scenes, physics, camera moves, and time warps therefore compile into the exact same 2D keyframe format as 2D motion-graphics templates, requiring no extra 3D or camera heads in the video generator.

\para{Proxy physics and fracture.}
Physical actions step sphere proxies at $\Delta t = 1/480$\,s under gravity using material constants (referenced directly or via object aliases such as \emph{porcelain vase} or \emph{pool ball}). Under gravity-only bouncing, restitution $e$ gives successive bounce heights $h_{n+1} = e^2 h_n$ and flight durations $T_{n+1} = e T_n$; rolling resistance brings slow bodies to rest below $0.35\,\mathrm{m/s}$, and bodies with density below $1$ float under water drag. When a breakable material strikes a surface faster than $1.6\,\mathrm{m/s}$ at world time $t_{\mathrm{hit}}$, the compiler ends the intact part at $t_{\mathrm{hit}}$ and spawns $M$ fragment parts $p_{ij}$ sharing entity color $\hue_i$, integrated forward from the impact point so freezes and rewinds (Fig.~1 and \Cref{fig:dsl-example}) apply coherently across intact and shattered states.

\para{Keyframe format and simplification.}
Compiled parts store integer keyframes $\kf = \{[f_k, x_k, y_k, w_k, h_k, \theta_k, \alpha_k]\}_{k=1}^{K}$ on the 16\,fps grid, interpolated linearly for $f_k \le f \le f_{k+1}$ as
\begin{equation}
\label{eq:kf-interp}
\hat{\state}_{\kf}(f) := (1-\lambda)\,\state_k + \lambda\,\state_{k+1}, \qquad \lambda := \frac{f - f_k}{f_{k+1} - f_k},
\end{equation}
with the part absent outside $[f_1, f_K]$ or wherever $\alpha = 0$. Dense compiled curves $\state(f)$ are reduced to the smallest keyframe set within per-channel tolerance $\boldsymbol{\delta} := (3\,\mathrm{px}, 3\,\mathrm{px}, 4\,\mathrm{px}, 4\,\mathrm{px}, 2^\circ, 6\%)$:
\begin{equation}
\label{eq:rdp}
\kf^\ast := \arg\min_{\kf}|\kf|\;\text{s.t.}\;\max_{f}\lVert(\state_f\!-\!\hat{\state}_{\kf,f})\!\oslash\!\boldsymbol{\delta}\rVert_\infty \le 1,
\end{equation}
where $\state_f := \state(f)$ and $\hat{\state}_{\kf,f} := \hat{\state}_{\kf}(f)$. We solve \Cref{eq:rdp} greedily via recursive subdivision~\cite{ramer1972iterative,douglas1973algorithms}: starting from each visible span's endpoints, we split at the frame with the largest normalized per-channel error (measured at the same frame $f$ rather than perpendicular curve distance) until all channels lie within $\boldsymbol{\delta}$. Both frames bordering any visibility change are kept so entrances, exits, and cuts stay frame-exact. Holds and uniform moves reduce to two endpoint keys, while eased, curved, or physical trajectories keep intermediate keys only where curvature requires them.

\subsection{Control Rasterization and Vocabulary}
\label{supp:rasterization}
\label{supp:cues}
\label{supp:raster-more}
\para{Identity colors and primitive compositing.}
Each entity $e_i$ receives one of twelve HSV identity colors indexed by slot $k_i \in \{0,\dots,11\}$,
\begin{equation}
\label{eq:hsv}
\hue_i := \operatorname{hsv}\!\big(k_i/12,\ 0.85,\ 1 - 0.2\,(k_i \bmod 2)\big),
\end{equation}
named \emph{red}, \emph{orange}, \emph{yellow}, \emph{lime}, \emph{green}, \emph{teal}, \emph{cyan}, \emph{azure}, \emph{blue}, \emph{purple}, \emph{magenta}, and \emph{pink}. Alternating brightness separates adjacent hues; when color words or pixel hues are available, entities take the nearest unused hue so control colors stay intuitive. Control videos are drawn at the program's aspect ratio (960\,px long side) and cropped and resized to $832\times480$ alongside the target video. Over local coordinates $(u,v) \in [0,1]^2$ of an oriented primitive with interior $\Omega$ and 2\,px boundary $\partial\Omega$, pixel color and blend weight are
\begin{equation}
\label{eq:raster-comp}
F:=(0.45+0.55u)\hue_i,\;\; W:=\alpha(\mathbf{1}_{\partial\Omega}+\beta\mathbf{1}_{\Omega\setminus\partial\Omega}),
\end{equation}
with $\beta = 0.35$ for solid objects and $\beta = 0$ for outline-only \emph{effect} entities, composited back to front in decreasing depth rank $z_i(f)$ via $\mathbf{C}_f \leftarrow (1 - W) \odot \mathbf{C}_f + W \odot F$. The local $u$-gradient and a white radial tick from the center to the local top edge disambiguate rotation $\theta$ even on discs and rings. Text entities draw literal glyphs fitted to their box, and full-frame backdrops draw as a frame border.

\begin{table}[t]
  \centering
  \tablesetup
  \small
  \setlength{\tabcolsep}{3pt}
  \caption{\textbf{Control vocabulary and supervision.} Each program term maps to a distinct visual cue in the rasterized control video (\emph{Trained}: \yes{}~supervised on template renders, \no{}~applied zero-shot at inference).}
  \label{tab:vocabulary}
  \label{tab:cue-sources}
  \resizebox{\linewidth}{!}{%
  \begin{tabular}{@{}lllc@{}}
    \toprule
    \rowcolor{tabhead}\headcol{Term} & \headcol{Rasterization} & \headcol{Control} & \headcol{Trained} \\
    \midrule
    $\hue_i$, shape, $\ell_i$ & color, primitive, glyphs & identity, form, text & \yes \\
    Parts $p_{ij}$ & primitives of one color & count, coarse pose & \yes \\
    $(x, y, w, h)$ & position, extent & layout, path, scale & \yes \\
    $\theta$ & shading, hand, spin arc & rotation, spin & \yes \\
    $\alpha$ & opacity & fade & \yes \\
    Key intervals & temporal support & onset, speed, easing & \yes \\
    $z_i(f)$ & order, gutter, dashes & occlusion & \yes \\
    $\orient_i(f)$ & arrow, $\odot$, $\otimes$ & facing, turning & \yes \\
    Motion & ghost trails & speed, echo & \yes \\
    Effect entities & outline only & light, effects & \yes \\
    Camera $\cam(f)$ & projected motion & viewpoint & \some \\
    Ground plane & ground grid & horizon & \some \\
    Blur keys $(t, \sigma)$ & Gaussian blur & focus & \no \\
    Physics, $\warp$ & induced motion & contacts, time & \yes \\
    \bottomrule
  \end{tabular}}
\end{table}

\para{Conditioning cues.}
The cues in \Cref{tab:vocabulary} draw deterministically on top of the base raster (and reproduce it bit-for-bit when disabled). Where two solid entities overlap by at least 12\% of the smaller box for $\ge 3$ frames, a 5\,px black gutter outside the front outline separates the silhouettes, and the occluded portion of the back outline and rotation tick is dashed with a 7\,px period; text glyphs are never dashed or cut so words stay legible. Facing $(\psi,\phi)$ defines camera-space direction $\mathbf{d} := (\sin\psi\cos\phi,\ -\sin\phi,\ \cos\psi\cos\phi)$ ($z$ toward the camera), drawn at the entity center as a white, black-outlined 3D arrow scaled to $\sqrt{w h}$: solid when $d_z \ge 0$, hollow and dashed when $d_z < 0$, collapsing to a filled disc with a dot ($\odot$) when facing the camera ($d_z > 0.6$) and a hollow ring with a cross ($\otimes$) when facing away ($d_z < -0.6$). Angular speeds above $3^\circ$/frame add a 3-frame fading white arc behind the rotation tick (matching one VAE temporal stride), fast translation echoes faint outlines 2, 4, and 6 frames back, continuous media (\eg, pours, smoke, puddles) draw moving internal white dashes, dots, or surface ripples so flow reads inside stationary boxes, ground planes draw $Y=0$ at 1.5\,m grid spacing with a bright horizon behind all entities, and defocus blurs the entity layer with a Gaussian of radius $\sigma(f)$.

\para{Cue supervision.}
Because Wan2.2-Fun-Control is pretrained on dense spatial conditions, our adapters only learn the conventions of this vocabulary. Beyond standard 2D templates, dedicated After Effects renders supervise 3D and relational cues with exact ground truth (\Cref{tab:vocabulary}): compositions with native 3D layers rendered under moving cameras (including freezes) supervise perspective projection; rigged character templates give exact per-frame 3D facing; and multi-layer 2D compositions with depth swaps and echo layers supervise occlusion gutters, dashed back outlines, and ghost trails. Cues are dropped at random during training so plain primitives remain supported. Only ground grids, Gaussian focus blur, and internal flow textures are absent from training (where camera motion uses sparse world points and blur widths are unrecorded) and act zero-shot through the base model's spatial priors.

\subsection{Motion-Graphics Data Pipeline}
\label{supp:mgdata}
\label{supp:extraction}
\para{Templates and controlled variations.}
From roughly 70k stock After Effects projects and MOGRT packages (unpacked into After Effects compositions so every template uses one renderer), we rank compositions by resolution, duration, active layer count, nesting, and preview motion, and render the main composition headlessly (\Cref{fig:mg-data}). Static backgrounds, controllers, adjustment layers, cameras, lights, mattes, and guides are excluded from foreground entities. Because a single render captures only one layout and timing while independent random jitter breaks visual design, we vary parameters in coherent profiles across content (text strings, images, logos, icons), layout (bounded shifts, scale, spacing, alignment), motion (entrance direction, linear/arced/orbital paths, spin sense, displacement), timing (onset, duration, speed, stagger, hold, exit), easing, and authored style or palette presets, preserving parent-child rigs and rejecting clips where text clips out of frame. Each template family yields up to 15 five-second clips, plus single-factor counterfactuals (\eg, early, middle, and late anchors at 0.08, 2.27, and 4.45\,s, or reversed spin) whenever timing controls fit the complete event inside the 5\,s window.

\para{Exact ground-truth extraction and filtering.}
Alongside each RGB render, we export per-frame composed layer transforms and render a flat-color identity pass assigning a unique RGB color to each layer. Visibility and bounding boxes come from the pixel-exact ID pass wherever masks, warps, or parenting displace pixels from authored layer bounds, while amodal bounds, aspect ratio, rotation, and opacity come from composed transforms when visible pixels agree (holding the nearest valid state if an ID frame drops out). Sub-layers of an articulated character or linked group merge into parts $p_{ij}$ of one entity, static full-frame plates move to the background prompt, and moving full-frame wipes stay as backdrop transitions. Since one Wan~2.2 VAE spatial cell at $480\times832$ spans $0.064\%$ of the frame ($30\times52$ grid), we retain only entities covering at least $0.15\%$ of the frame ($0.08\%$ for text), filling $\ge 5\%$ of their box, and visible for at least 6 of 81 frames ($0.375$\,s), up to 24 entities and 32 parts per entity. Gemma~4-31B-it~\cite{gemmateam2026gemma4technicalreport} filters clips for visual fidelity ($\sim$11k clips across $\sim$3k templates) and writes structured captions compiled into color-tagged prompts (\eg, ``[red] loading bar: thin bar...'') that quote on-screen text verbatim, omit positions and timestamps already in $\ctrl$, and fit within the 512-token UMT5 limit ($\sim$100 words median). Held-out benchmark clips (\nMGClips{} clips from \nMGTemplates{} templates) come from four disjoint stock libraries and include engine variations (rewind, freeze, slow motion, mirror, push-in) verified to differ visibly from the base render.

\subsection{Training Objective and Inference}
\label{supp:training}
\label{supp:train-more}
\label{supp:loss}
\para{Backbone and channel layout.}
We adapt Wan2.2-Fun-A14B-Control~\cite{wan2025wan,videoxfun2025}, which combines a causal 3D VAE $\vae$ (compressing time by $4\times$ after frame~0 and space by $8\times$, mapping $81\times480\times832$ video to a $21\times60\times104$ latent grid) with two 14B DiT experts specialized to high and low noise levels. Each DiT block concatenates along channels the noisy video latent $\mathbf{z}_t$ (16 channels), the encoded control video $\vae(\ctrl)$ (16 channels), a 4-channel binary mask, and 16 reference/masked-video latent channels, while UMT5 embeddings of prompt $y$ enter via cross-attention. During text-to-video training on motion graphics, the mask and reference channels are zero; at inference, supplying a start frame through the reference channels enables image-to-video generation without retraining.

\para{Objective and optimization.}
Let $\mathbf{z}_0 := \vae(\vid)$ and $\mathbf{z}_t := (1-t)\mathbf{z}_0 + t\boldsymbol{\epsilon}$ with $\boldsymbol{\epsilon}\sim\mathcal{N}(\mathbf{0},\mathbf{I})$. Freezing the backbone, we train rank-64 LoRA adapters~\cite{hu2022lora} on the query, key, value, output, and feed-forward projections of both 14B experts under the flow-matching loss~\cite{lipman2023flow}:
\begin{equation}
\label{eq:loss}
\mathcal{L} := \mathbb{E}_{t,\vid,\boldsymbol{\epsilon}}\Big[
\big\lVert \mathbf{v}_\Theta\big([\mathbf{z}_t;\,\vae(\ctrl)],t,y\big)
- (\boldsymbol{\epsilon}-\mathbf{z}_0)\big\rVert_2^2\Big].
\end{equation}
Each expert trains on its native noise range with AdamW ($\text{lr}=10^{-4}$, batch size 8 across 8 A100 GPUs) for 2k steps per expert ($\sim$45\,s/step, $\sim$30\,h total) in alternating segments so checkpoints pair matched high- and low-noise adapters.

\para{Sampling and runtime.}
Inference uses classifier-free guidance~\cite{ho2021cfg} scale 5 on text, flow shift 5, and switches from the high-noise to the low-noise expert at $t = 0.9$, running 50 steps for generation and 30 steps for real-video editing with matched per-scene seeds across methods. Compiling a program takes milliseconds and CPU rasterization under 1\,s on one core, making edits previewable immediately before the $\sim$14\,min A100 generation pass.

\subsection{Agent Loop and Start-Frame Grounding}
\label{sec:authoring}
\label{supp:agent-more}
\label{supp:grounding}
\begin{figure*}[t]
\centering
\includegraphics[width=\linewidth]{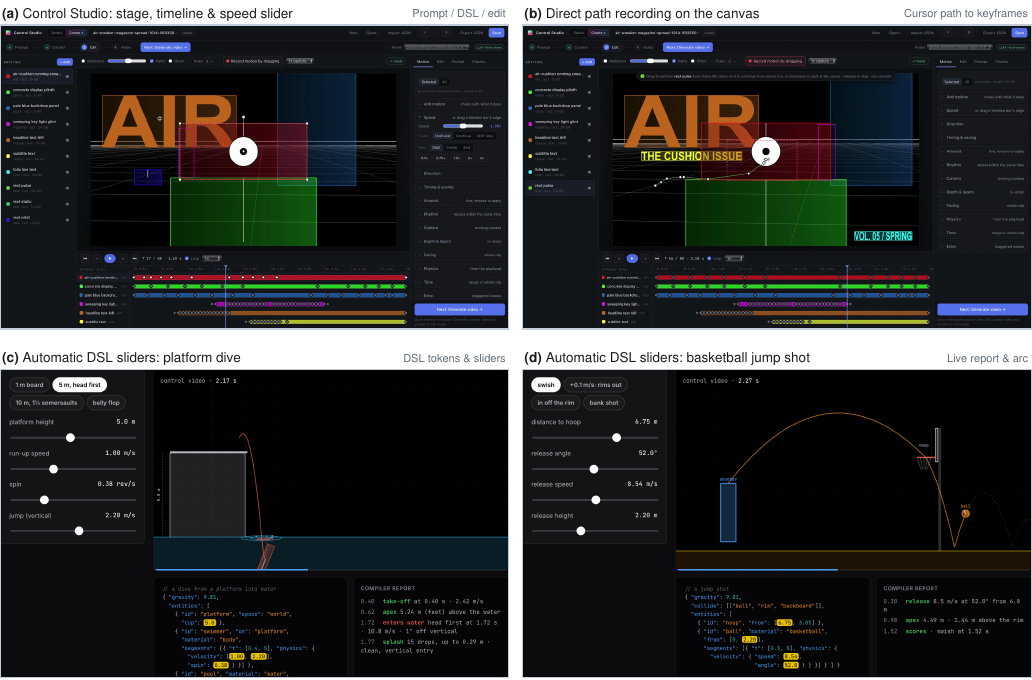}
\caption{\textbf{Interactive interface and automatic DSL parameter sliders.} \textbf{(a)}~Our UI pairs the entity list, live rasterized stage, 81-frame multi-track keyframe timeline, and motion inspector (\eg, live speed scaling and retiming). \textbf{(b)}~Users can record motion directly by dragging an entity on the canvas, converting cursor trajectory and speed into keyframes. \textbf{(c,~d)}~Because our DSL expresses physical and camera choices as typed symbolic parameters (highlighted in yellow), numeric arguments map automatically to live sliders that recompile in milliseconds and update trajectories, 3D projections, and the compiler report.}
\label{fig:ui-studio}
\end{figure*}

\para{Scene planning and prompt compilation.}
From a user request $q$, the LLM agent $\agent$ first writes a structured scene plan $\plan$ listing every entity's role (\emph{subject}, \emph{object}, \emph{text}, \emph{background}, \emph{effect}, \emph{light}, \emph{camera}), visual appearance, material, and layout hint, together with a timed staging list in seconds, visual style, palette, and camera description. Subjects, objects, text, and localized lights or effects are drawn in the control video under distinct palette colors $\hue_i$, whereas global backgrounds and atmosphere stay in text. The prompt $y$ is compiled deterministically from $\plan$ in the exact training format, binding each drawn entity to its color tag within the UMT5 token limit.

\para{Iterative compilation and compiler report.}
Given $\plan$, the agent writes $\src^{(0)}$ and refines it over up to five turns and five valid compiles:
\begin{equation}
\label{eq:agent}
\src^{(k+1)} := \agent\big(\plan,\ \src^{(k)},\ \raster(\prog^{(k)}),\ r^{(k)}\big),
\end{equation}
where $\prog^{(k)} := \compile(\src^{(k)})$. Each compile returns an 8-frame rasterized contact sheet (plus on-demand frame inspection) and the compiler report $r^{(k)}$. Rather than reading 3D contacts or depth order off 2D frames alone, the agent inspects $r^{(k)}$ for per-entity visibility spans, start/end states, speeds, facing, and active cues; every pairwise overlap with its frame interval, front/back order, swap frame, and full-cover duration; exact contact timestamps (hits, touches, pushes, catches); and unplaced plan entities. Generic physics diagnostics also check $\prog^{(k)}$ directly, flagging solid-body interpenetration at equal depth, resting bodies moving without a cause, missing gravitational acceleration or growing bounces, material mismatches (\eg, clay rebounding or glass surviving a hard impact whole), and multi-entity motion under a camera move that violates single-camera parallax.

\para{Start-frame grounding.}
For image-to-video tasks, the agent never estimates pixel coordinates from the image: a VLM proposes rough regions for the entities to animate, Grounding DINO~\cite{liu2024groundingdino} snaps each proposal to the overlapping detection, and SAM~\cite{kirillov2023sam} fits a tight mask inside it to set frame-0 states.

\subsection{Interactive UI and Automatic DSL Sliders}
\label{supp:ui}
\para{Canvas, timeline, and motion recording.}
Our pipeline allows compilation and rasterization to finish in under a second on CPU, therefore, users can author or refine visual programs interactively before invoking the video generator (\Cref{fig:ui-studio}a). Our UI links an entity list, the live rasterized stage, an 81-frame multi-track timeline, and an operator inspector. On the stage, dragging, resizing, or rotating any box inserts or updates keyframes at the playhead (or shifts the entire trajectory with modifier keys), while cue toggles preview depth gutters, 3D facing arrows, spin arcs, and ground grids live. Selecting an entity and arming \emph{Record motion} (\Cref{fig:ui-studio}b) captures freehand cursor paths in real time at $0.25\times$--$2\times$ playback rate and simplifies them into keyframes via \Cref{eq:rdp}. Users can also pause the LLM agent mid-loop, adjust its program on the stage or timeline, and hand it back.

\para{Automatic parameter sliders from the DSL.}
In dense representations such as point tracks, optical flow, or per-frame 3D boxes, high-level edits like changing launch speed, bending an arc, or adjusting platform height require recomputing dozens of frames simultaneously. Because our DSL represents scenes through compact symbolic parameters, numeric arguments (onset, duration, speed multiplier, travel distance, spin rate, platform height, launch speed, release angle, camera orbit, or freeze window) map automatically to live sliders, and discrete choices (material preset, easing profile, or retiming mode) map to menus (\Cref{fig:ui-studio}c,d). Each slider drag re-applies the change to the program state captured at drag start so scrubbing back and forth never accumulates drift. Moving one slider immediately recompiles downstream consequences across the scene: adjusting platform height, run-up speed, or spin in \Cref{fig:ui-studio}c updates the parabolic trajectory, water-entry angle, and splash in the compiler report, while adjusting hoop distance, release speed, or release angle in \Cref{fig:ui-studio}d updates the shot arc, rim clearance, and swish timestamp.

\subsection{Real-Video Editing}
\label{supp:editing-more}
\para{Program extraction from source video.}
Each input video is standardized to $F=81$ frames at 16\,fps and $832\times480$. Grounding DINO~\cite{liu2024groundingdino} detects visible objects on frames 0, 40, and 72 so late-entering subjects are captured; one anchor box is chosen per entity and tracked across the clip with SAM~2~\cite{ravi2025sam2}. Tracks convert into screen-space states (Eq.~(5)) and simplify into keyframes (\Cref{eq:rdp}). Every prominent object in the scene receives a box, not only the edited subject: unchanged boxes tell the generator which objects stay put while the edited box moves relative to them. Diffuse light pools and spotlights, which segmentation misses, are tracked by brightness thresholding and added as unfilled \emph{effect} entities (\Cref{fig:edits-light}).

\para{Local edits and masked-video conditioning.}
For entity edits (moving, rerouting, turning, scaling, adding, removing, swapping depth order, relighting, or rack focus), the source and edited programs share canvas, frame rate, and camera. At each frame, the edit mask is the union of the original and edited boxes of modified entities, dilated by 24--32\,px and pooled causally to the 21 VAE latent frames (frame~0 alone, then groups of four). Frames before the edit diverges remain unmasked. The source clip, filled with mid-gray inside the mask, enters Fun-Control's 16 masked-video channels alongside the 4 mask channels, while the edited control video enters the 16 control channels, requiring no editing-specific fine-tuning. Whenever frame~0 is unchanged by the edit, frame~0 is also passed through the reference start-image channels to preserve subject identity and scene exposure; removals omit the start image because the removed object is visible on frame~0.

\para{Camera and time-warp edits.}
Camera moves and time warps (\eg, bullet-time freezes, orbits, cranes, dolly zooms) regenerate the full frame. Tracked 2D entities are lifted onto ground plane $Y=0$ as world-space billboards under a static eye-level camera, keeping lifts whose reprojection matches the original tracks within 25\,px so an identity edit reproduces the source control. The requested camera move or time warp $\warp$ is then appended, with orbit, crane, and dolly-zoom targets placed on the frame-0 optical axis at the subject's estimated depth so frame~0 aligns with the source start image. Edit prompts follow the training format (summary, style, color-tagged active entities, and edited camera clause), with color tags stripped for zero-shot baselines.

\section{Evaluation Details}
\label{supp:eval-more}

\subsection{Baselines and Metrics}
\label{supp:benchmarks}
\label{supp:baselines-more}
\label{supp:metrics}
\label{supp:metrics-more}
\label{supp:authoring-more}
\label{supp:edits-more}
\label{supp:edit-bench}
\para{Baseline control formatting.}
Object-box baselines merge multi-part entities, fracture fragments, and particle groups into one box per object, omitting tool layers such as paint brushes. VACE uses black 2\,px outlines on white, zero-shot Fun-Control uses white 2\,px outlines on black (with color tags stripped from prompts), and our fine-tuned box baseline draws flat translucent colored boxes without outlines, glyphs, rotation ticks, or cues. Text baselines append a quantized timeline (\eg, ``0.0s [E1] at middle left, small'') and optional box coordinates (in percent of frame) to the prompt. In real-video editing (Table~5), LCV composites oriented 3D boxes with its default mask expansion (0.5, kernel 7), while VACE draws edited box outlines inside the dilated union of original and edited boxes (gray fill for removals, full-frame regeneration for camera moves).

\para{Realistic-scene benchmark.}
The 150 realistic and cinematic prompts were independently authored by an LLM tasked with writing diverse, controllable video-generation scenarios—spanning camera motion, physical interactions, VFX, space and time-- without access to our DSL specification, compiler, or control vocabulary; without any post-hoc filtering. The 15 human-study scenes are stratified across all ten categories in \Cref{tab:real-categories}.

\para{Tracking and similarity metrics.}
Following Sec.~4, Grounding DINO + SAM~2 tracks each entity and SigLIP (so400m)~\cite{zhai2023siglip} checks identity on up to 8 cropped frames ($\ge 16$\,px) against scene distractors and two flat-box decoys, requiring at least half of crops to match its own phrase to count toward \emph{mIoU} (missed tracks score zero). \emph{Path} is mean centroid error in percent of frame diagonal, and \emph{Direction} checks whether net motion ($\ge 4\%$ diagonal) lies within $45^\circ$ of the program. \emph{Onset} matches appearances and exits within 16 frames (misses capped at 16; frame~0 and frame~80 boundaries excluded), \emph{Timing} compares midpoint arrival frames, and \emph{Order} is pairwise ordering accuracy for events at least 4 frames apart. \emph{Spin} estimates internal Farneback optical-flow rotation (centroid motion subtracted) on turns $\ge 45^\circ$, scoring correct when sign matches and rotation exceeds $10^\circ$. \emph{Z-order} checks whether the programmed front entity retains the greater visible fraction during overlaps, and \emph{Persist} checks recovery ($\ge 0.3$ IoU on at least 4 of 8 frames) after $\ge 50\%$ occlusion. Spin and Z-order are automated proxies (flow inside the tracked mask; relative visible area of two masks) and depend on segmentation quality; we use them to compare methods under the same tracker rather than as absolute accuracies. Motion graphics add Apple Vision OCR (best frame across the 85 text clips), 32-frame V-JEPA~2~\cite{assran2025vjepa2} cosine similarity, and per-frame DINOv2~\cite{oquab2024dinov2} CLS similarity, alongside VBench~\cite{huang2024vbench} aesthetic and imaging scores on realistic scenes. Real-video editing measures \emph{Background PSNR} outside boxes dilated by 24\,px on the 37 local edits and \emph{Seam} as the PSNR drop from $>48$\,px outside each method's mask to the 0--16\,px boundary band (36 local edits, excluding global focus).

\para{Authoring and program-edit protocols.}
In Table~4 (\nAuthScenes{} scenes), every method receives the same scene plan and up to five model turns and five compiles, all rendered by our rasterizer: \emph{DSL, no compiler} restricts authoring to 2D screen segments without physics, world projection, camera moves, or time warps; \emph{Keyframes} writes part, depth, and facing keys directly; \emph{Keyframes + compiler} continues failing keyframe runs with $r^{(k)}$ and physics diagnostics for up to four revisions; and \emph{From scratch} writes per-frame boxes across all 81 frames. A scene is correct when its final per-frame boxes pass all 1--5 automated scene checks (contact timing, $\ge 25$\,px post-hit motion within 24 frames, non-interpenetration, parabolic gravitational acceleration, bounce decay, material behavior, depth swaps, time warps, and single-camera rigid parallax), \emph{Output tokens} count all generated tokens, including reasoning traces. In Table~6, single-factor edits apply a 1.5\,s shift, swapped start times, $3\times$ speed, reversed or rerouted paths, 55\% scale, reversed spin, flipped facing (inspected at 0.5, 2.5, and 4.5\,s), swapped depth order, or swapped focus under fixed prompts and seeds.

\subsection{User Studies and VLM Evaluation}
\label{supp:preference}
\label{supp:study-interface}
\label{supp:vlm-judge}
\label{supp:stats}
\begin{table}[!ht]
  \centering
  \tablesetup
  \small
  \setlength{\tabcolsep}{3pt}
  \caption{\textbf{Overview of human and VLM preference studies.} Each trial compares \name{} against a baseline across three questions.}
  \label{tab:study-counts}
  \resizebox{\linewidth}{!}{%
  \begin{tabular}{@{}llcccc@{}}
    \toprule
    \rowcolor{tabhead}\headcol{Study} & \headcol{Judge} & \headcol{Items} & \headcol{Baselines} & \headcol{Raters} & \headcol{Trials} \\
    \midrule
    Realistic scenes (Table~3) & Human & 15 scenes & 4 & 20 & 600 \\
    Realistic scenes (Table~3) & VLM & 150 scenes & 4 & 1 & 600 \\
    Motion graphics (\Cref{tab:preference-mg}) & VLM & 150 clips & 5 & 1 & 750 \\
    Real-video editing (Table~5) & Human & 15 clips & 2 & 20 & 600 \\
    Real-video editing (Table~5) & VLM & 52 clips & 2 & 1 & 104 \\
    Agreement (\Cref{tab:vlm-human}) & Human + VLM & 60 pairs & 4 & 20 + VLM & 600 \\
    \bottomrule
  \end{tabular}}
\end{table}
All user-study clips are encoded identically ($832\times480$, 81 frames, 16\,fps), anonymized, and shown side by side in randomized order with synchronized playback, scrubbing, and half-speed controls, unlocking answers only after full playback (\Cref{tab:study-counts}). Realistic generation compares \name{} with four baselines across 15 scenes (20 raters, 600 trials) on Structure, Realism, and primary Instruction following; Realism asks how plausible the requested motion looks given the description (requested stylized or non-physical effects count as intended); real-video editing shows the labeled source clip beside two candidate edits across 15 clips and two baselines (20 raters, 600 trials) on Edit completion, Keep (background preservation), and Realism. Human 95\% confidence intervals use a 10{,}000-draw two-way (participant $\times$ item) cluster bootstrap, tested against 0.5 with a participant-level sign test; VLM proportions use Wilson intervals and exact binomial tests, with Holm correction across each table. Gemini~3.1~Pro evaluates blind, side-randomized video pairs natively at 8\,fps without ties using the prompts in \Cref{supp:prompts}; for real-video editing, it first summarizes how each candidate edit differs from the source clip independently without seeing the instruction before scoring the three criteria.

\section{Gallery}
\label{supp:gallery}
\begin{figure*}[p]
\centering
\includegraphics[width=\linewidth]{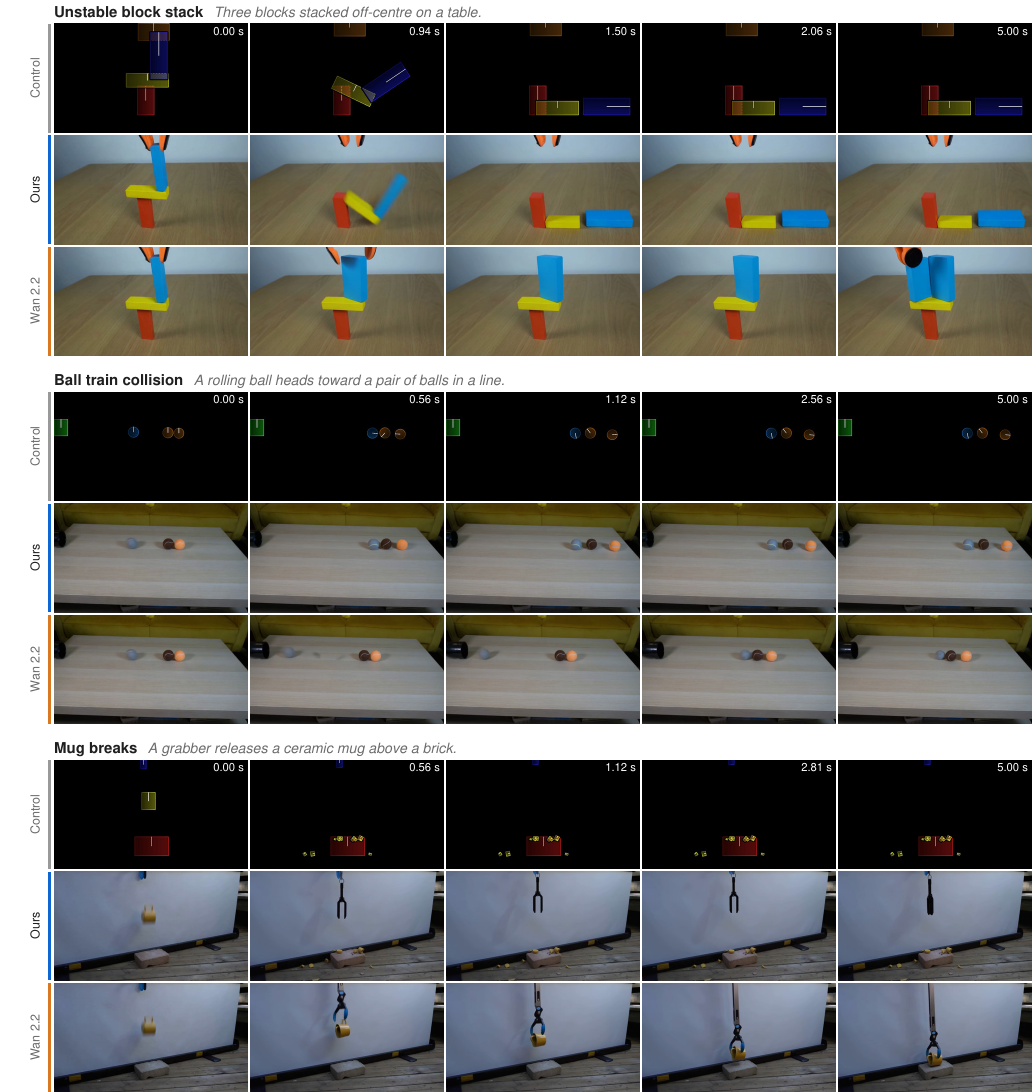}
\caption{\textbf{Comparison with base Wan~2.2 on Physics-IQ Verified.} Compiled control and output of \name{} alongside Wan~2.2 from the same start frame and seed. Without a program, Wan~2.2 leaves the off-centre stack standing, loses the rolling ball before it reaches the pair, and keeps holding the mug instead of releasing it.}
\label{fig:piq-wan22}
\end{figure*}

\begin{figure*}[p]
\centering
\includegraphics[width=\linewidth]{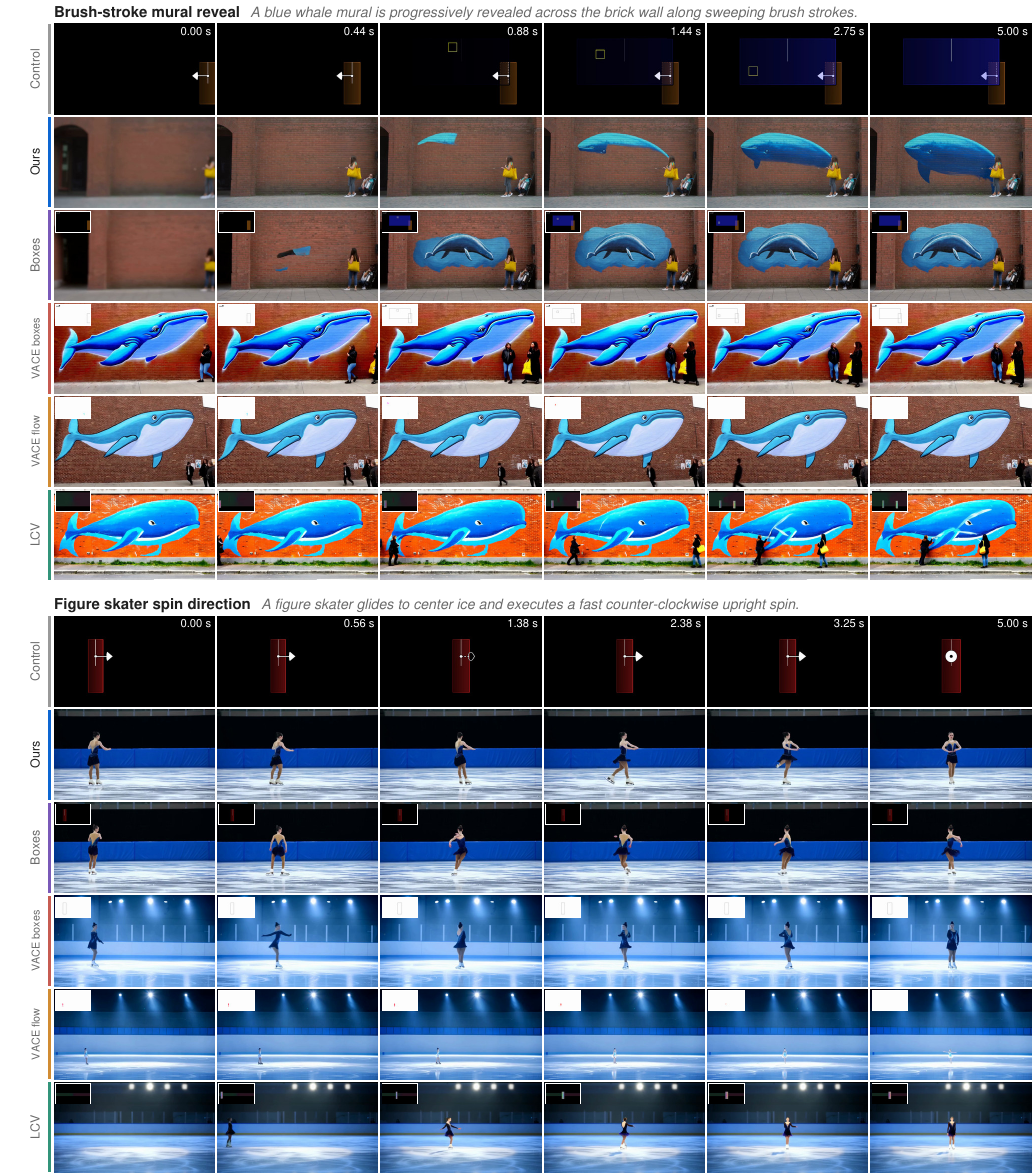}
\caption{\textbf{Additional comparisons on realistic generation.} Layout as in \Cref{fig:comp-t2v-a}. \name{} paints the whale mural progressively along the brush strokes (\emph{Brush-stroke mural reveal}) and drives a counter-clockwise spin at center ice (\emph{Figure skater spin}), whereas baselines reveal the mural statically on frame~0 or stall.}
\label{fig:comp-t2v-b}
\end{figure*}

\begin{figure*}[p]
\centering
\includegraphics[width=\linewidth]{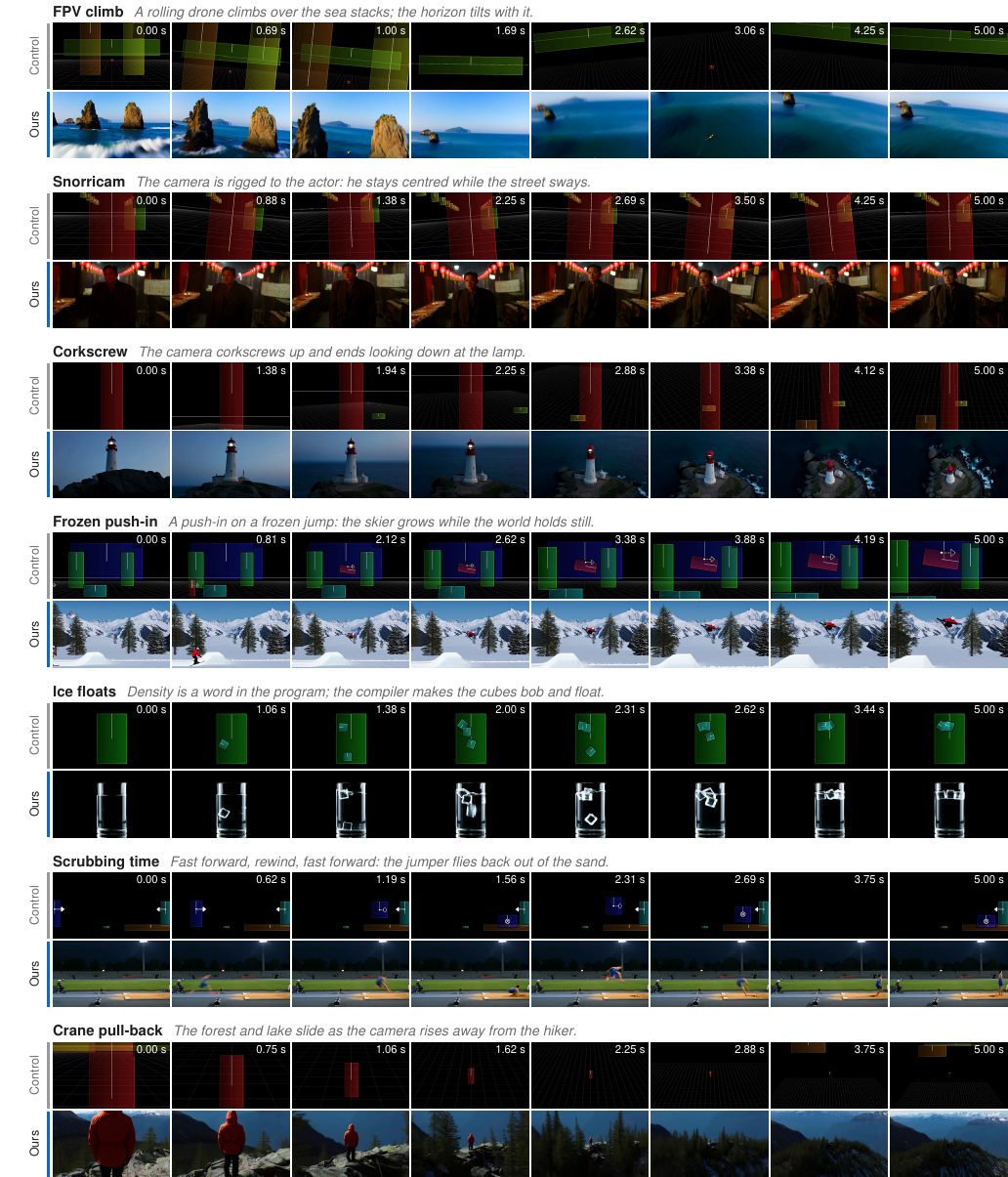}
\caption{\textbf{Controlled generation: camera, time, and physics.} Compiled control video (top) and generated video (bottom) across an FPV climb with a rolling horizon, a snorricam rig, a corkscrew climb, a frozen push-in, floating ice cubes, scrubbed time, and a crane pull-back.}
\label{fig:t2v-a}
\end{figure*}

\begin{figure*}[p]
\centering
\includegraphics[width=\linewidth]{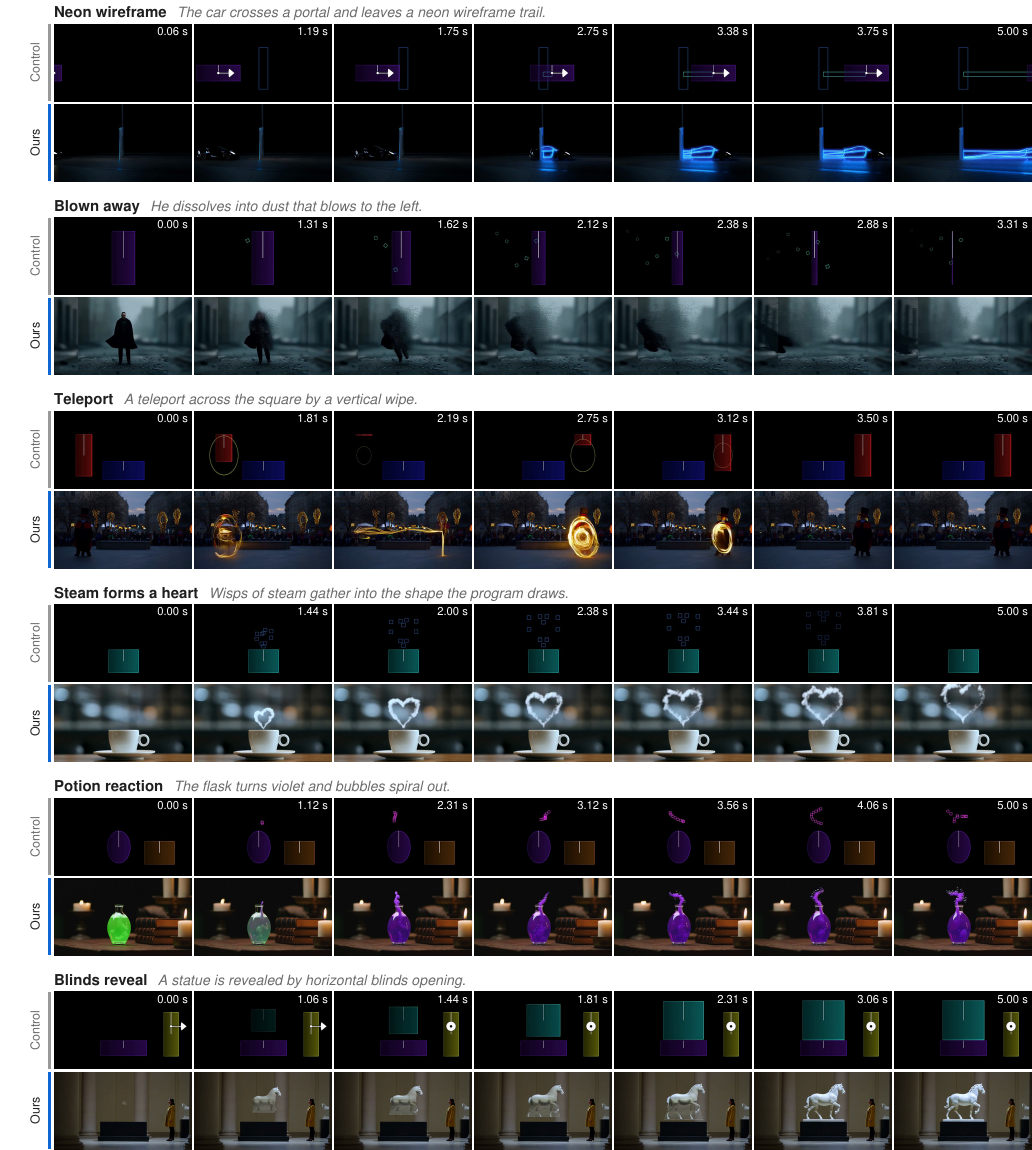}
\caption{\textbf{Controlled generation: visual effects and transitions.} Compiled control video (top) and generated output (bottom) for a neon wireframe trail, dust disintegration, a vertical-wipe teleport, steam forming a heart, a potion reaction, and a blinds reveal.}
\label{fig:t2v-b}
\end{figure*}

\begin{figure*}[p]
\centering
\includegraphics[width=\linewidth]{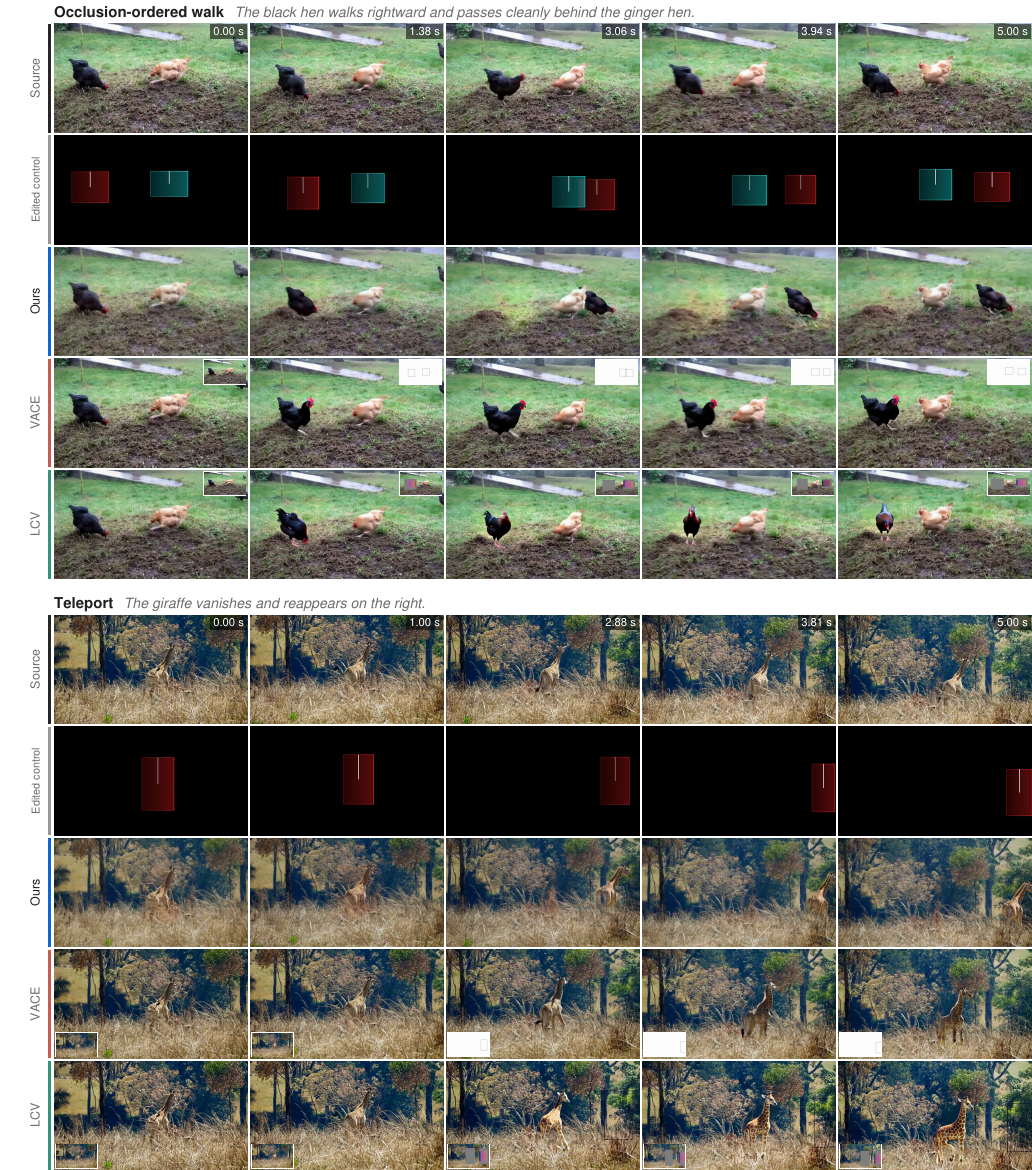}
\caption{\textbf{Comparison on real-video editing.} Source clip, our edited control and output, and outputs of VACE and LooseControlVideo with their control inputs inset. \name{} routes the black hen behind the ginger hen (\emph{Occlusion-ordered walk}) and moves the giraffe to its new position in one cut (\emph{Teleport}), whereas VACE often barely alters the clip and LCV distorts or pastes subjects.}
\label{fig:comp-edit-b}
\end{figure*}

\begin{figure*}[p]
\centering
\includegraphics[width=\linewidth]{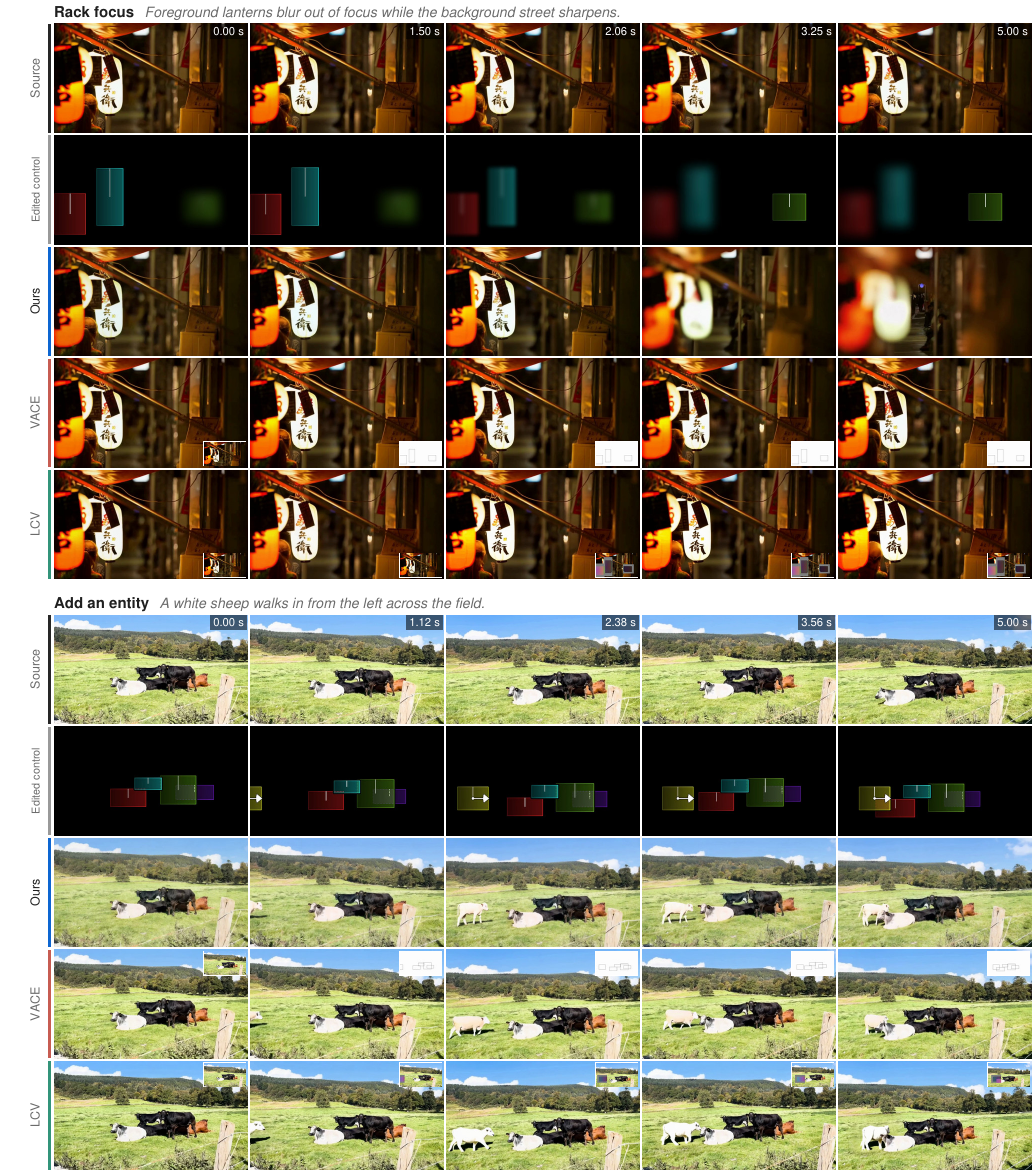}
\caption{\textbf{Additional comparisons on real-video editing.} Layout as in \Cref{fig:comp-edit-b}. \name{} pulls focus from foreground lanterns to the street behind (\emph{Rack focus}) and walks a new sheep into the herd from the left (\emph{Add an entity}).}
\label{fig:comp-edit-a}
\end{figure*}

\begin{figure*}[p]
\centering
\includegraphics[width=\linewidth]{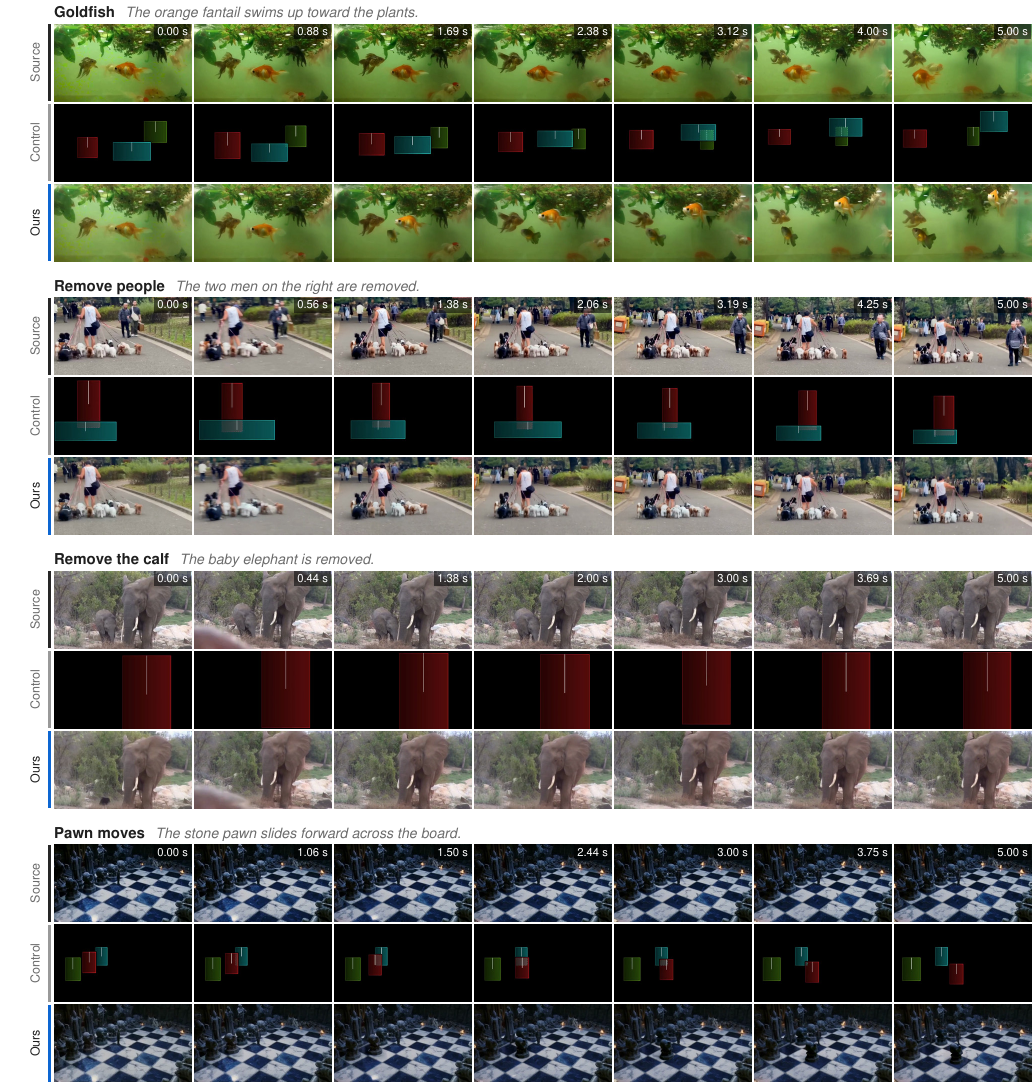}
\caption{\textbf{Real-video editing: manipulation and removal.} Source video, edited control, and our edited output for guiding a goldfish upward, removing passers-by and an elephant calf, and advancing a chess pawn.}
\label{fig:edits-b}
\end{figure*}

\begin{figure*}[p]
\centering
\includegraphics[width=\linewidth]{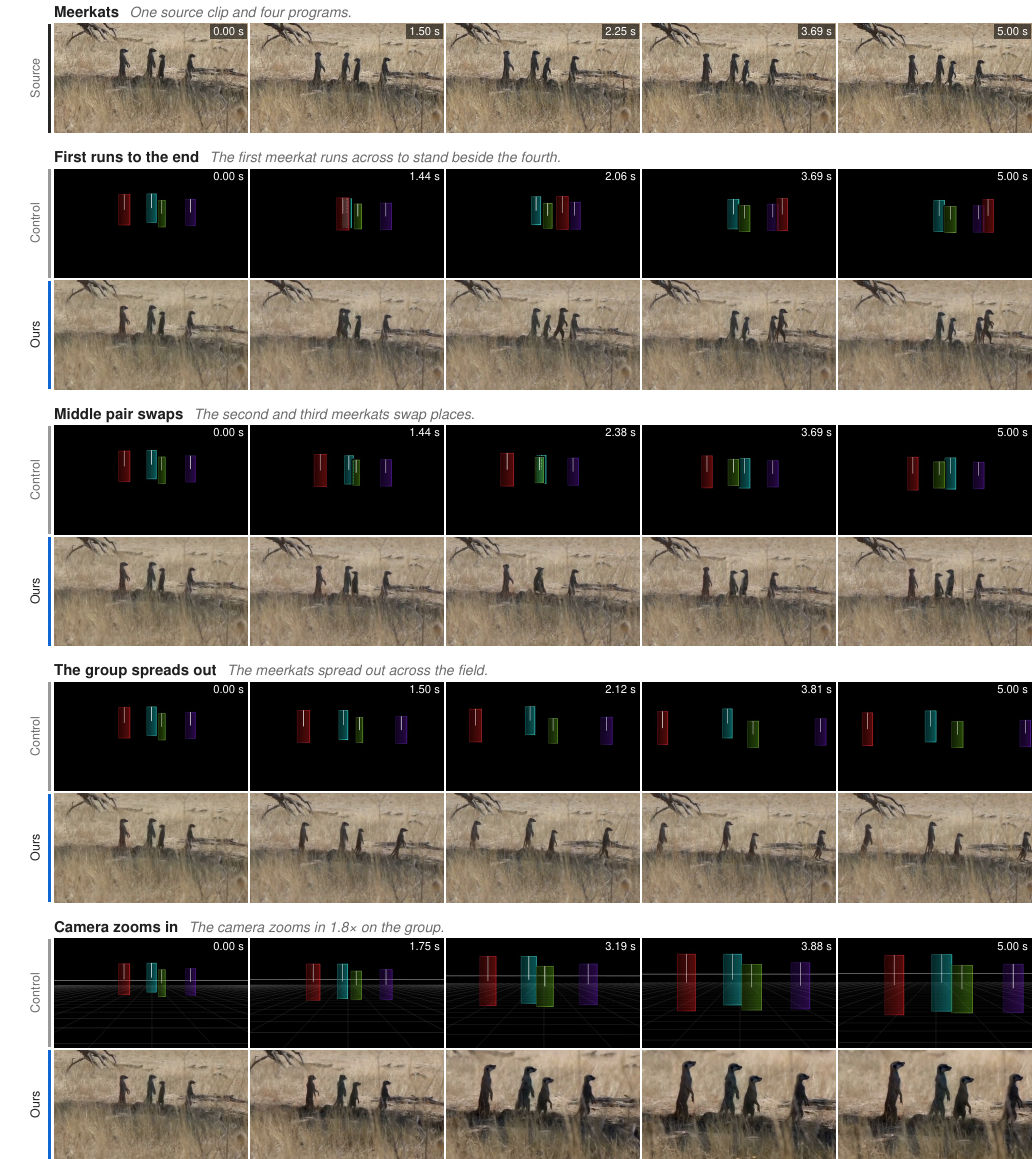}
\caption{\textbf{Multiple program edits on one video.} Editing the extracted program independently changes which meerkat runs, swaps the middle pair, spreads the group apart, or zooms the camera in.}
\label{fig:edits-meerkats}
\end{figure*}

\begin{figure*}[p]
\centering
\includegraphics[width=\linewidth]{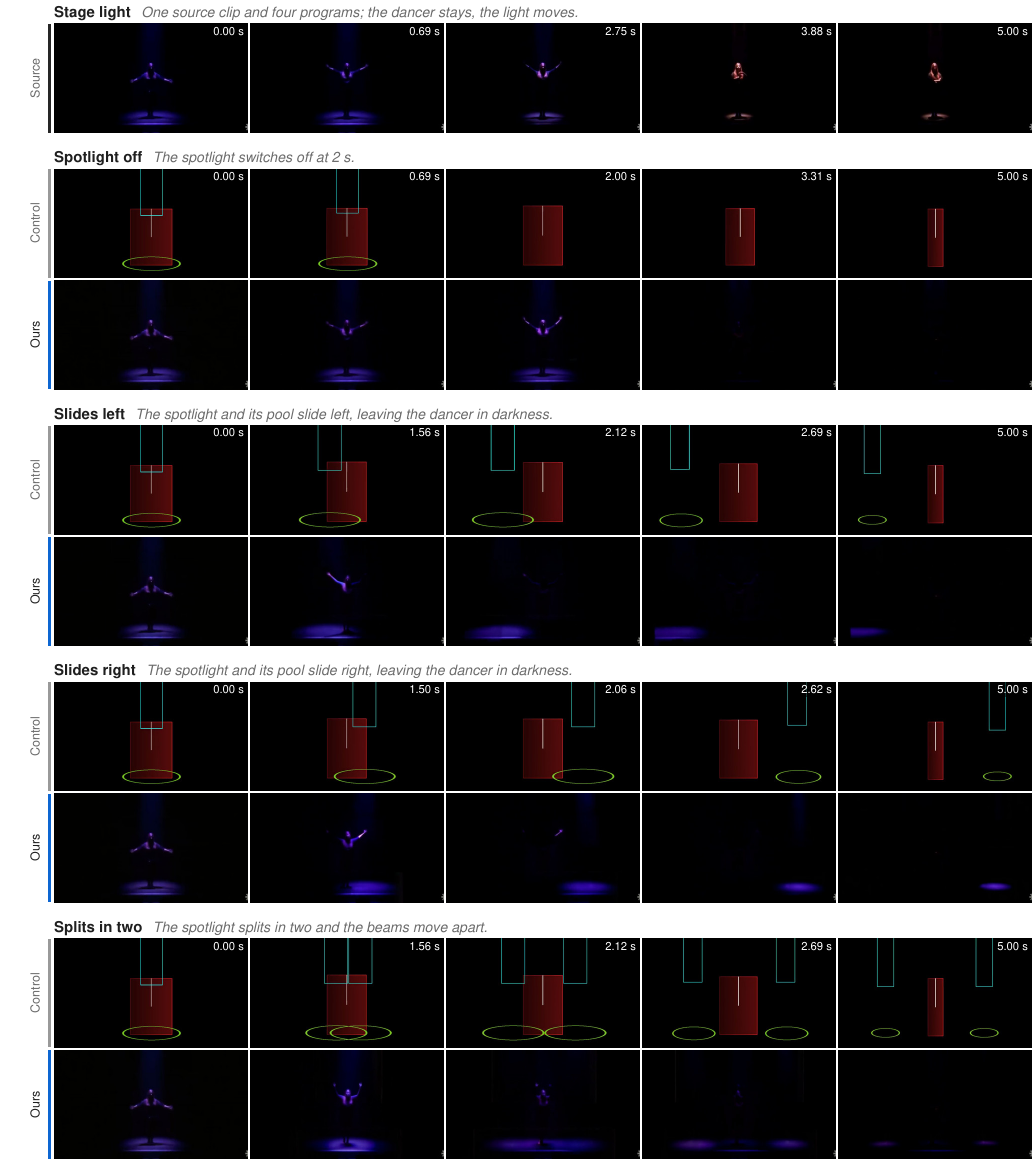}
\caption{\textbf{Stage relighting via an effect entity.} Modeling the spotlight as an unfilled effect entity lets us switch it off, slide it across the stage, or split it in two while keeping the dancer anchored.}
\label{fig:edits-light}
\end{figure*}

\begin{figure*}[p]
\centering
\includegraphics[width=\linewidth]{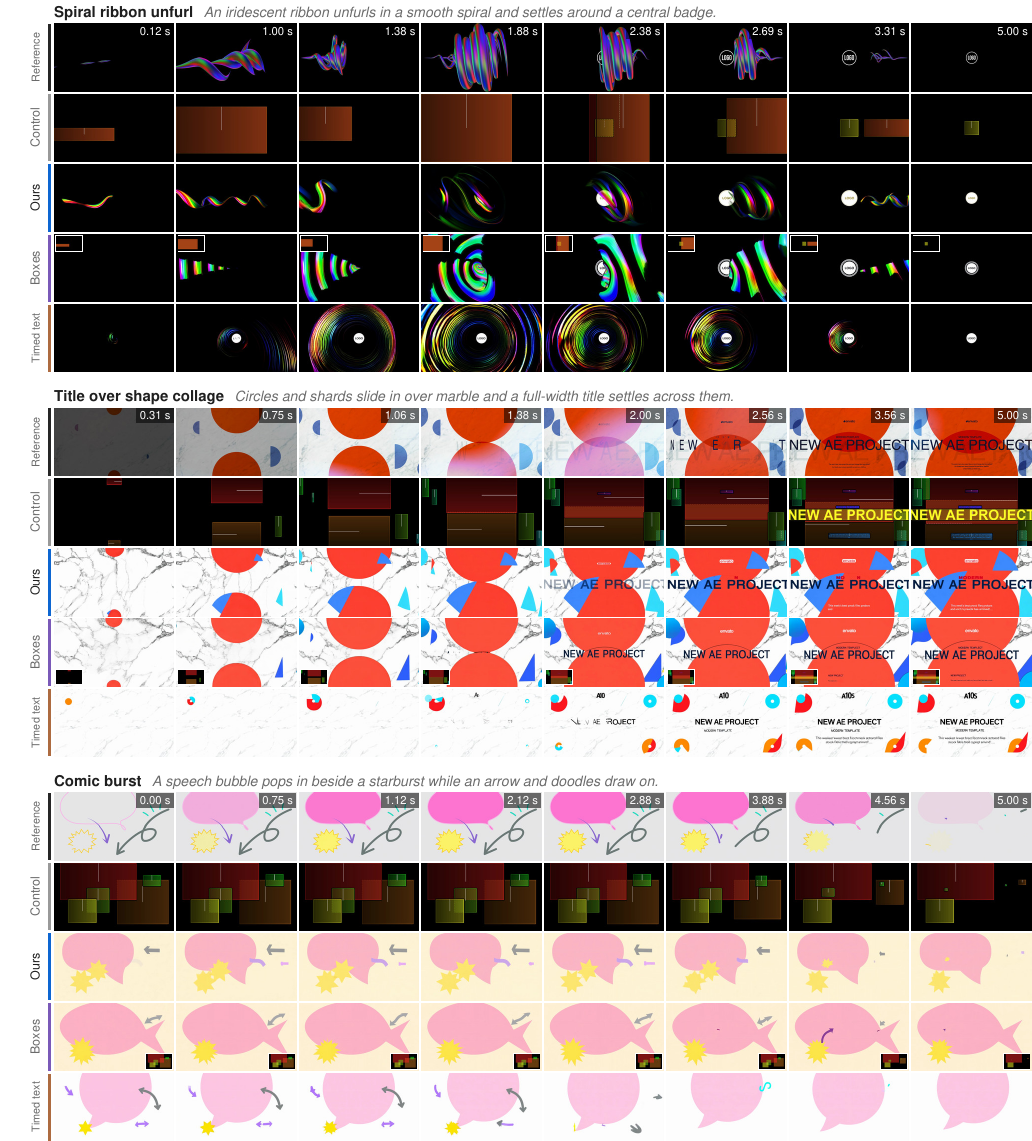}
\caption{\textbf{Comparison on held-out motion graphics.} Ground-truth reference render, extracted control video, \name{}, fine-tuned boxes (control inset), and timed text. \name{} keeps the spiral unfurling, the full-width title over the shape collage, and the speech-bubble shape, which boxes turn into a fish-like silhouette.}
\label{fig:comp-mg}
\end{figure*}

\begin{figure*}[p]
\centering
\includegraphics[width=\linewidth]{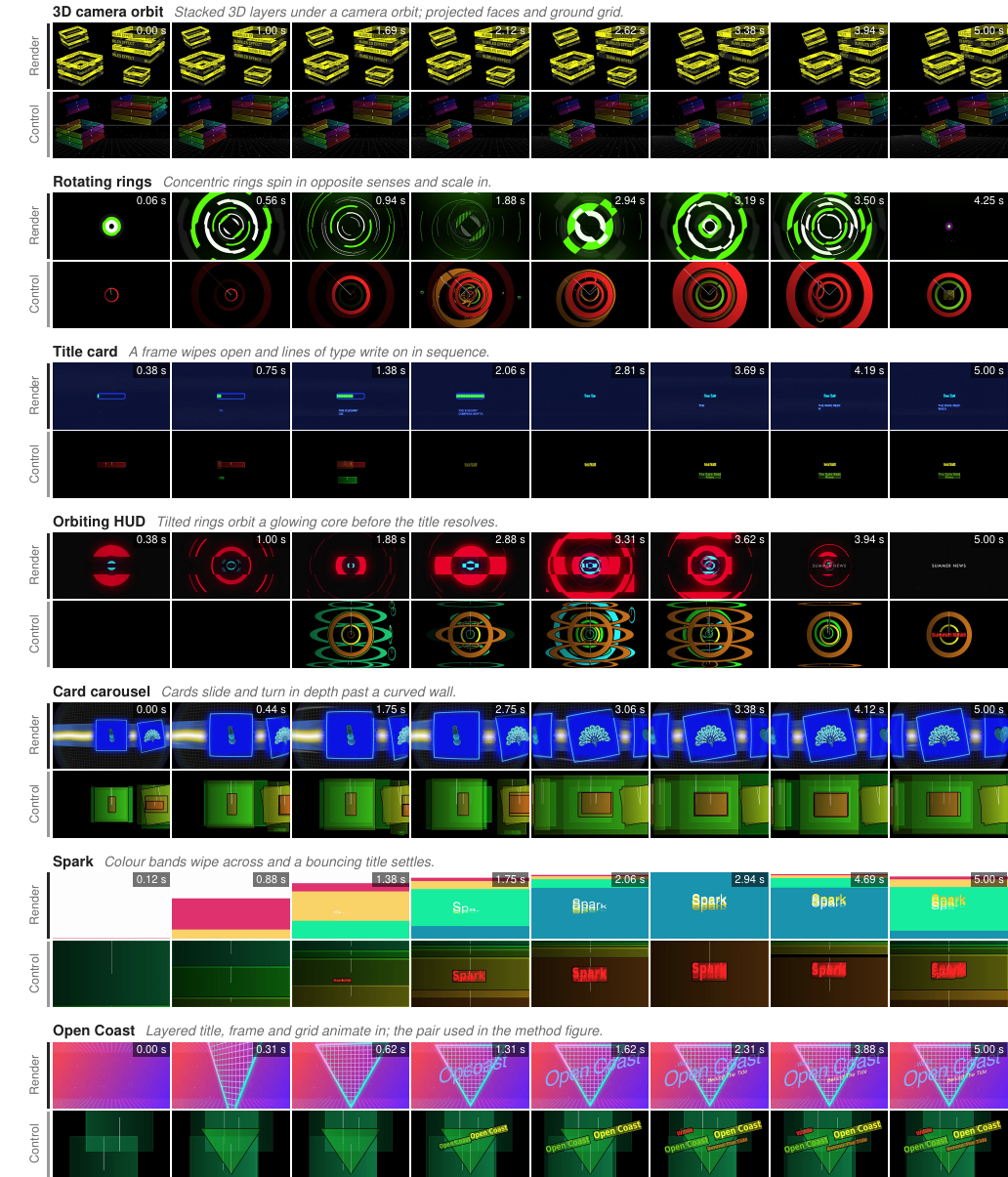}
\caption{\textbf{Motion-graphics training data and extracted controls.} After Effects renders and the control videos extracted from their exact keyframes: a 3D camera orbit with projected faces and ground grid, rotating rings, layered typography, cards turning in depth, wipes, and the training pair of Figure~2. The same examples are on the \href{https://program2video.github.io}{project webpage}.}
\label{fig:mg-data}
\end{figure*}

Additional comparisons and qualitative examples referenced in the sections above: Physics-IQ comparisons against base Wan~2.2 (\Cref{fig:piq-wan22}), realistic generation (\Cref{fig:comp-t2v-b,fig:t2v-a,fig:t2v-b}), real-video editing (\Cref{fig:comp-edit-b,fig:comp-edit-a,fig:edits-b,fig:edits-meerkats,fig:edits-light}), held-out motion graphics (\Cref{fig:comp-mg}), and motion-graphics training data (\Cref{fig:mg-data}). Full videos are available on the \href{https://program2video.github.io}{project webpage}.

\FloatBarrier

\onecolumn
\section{VLM Judge Prompts}
\label{supp:prompts}
\Cref{fig:prompt-real,fig:prompt-mg,fig:prompt-authoring} give the exact system and user prompt templates passed to Gemini~3.1~Pro for 2AFC evaluation on realistic generation, held-out motion graphics, and control-video authoring.

{\parindent=0pt
\vspace{0.4em}
{\fontsize{6.1}{7.0}\selectfont
\begin{verbatim}
You are an expert motion designer in a user study. You see two videos made by two controllable video generators from the same
detailed DESCRIPTION. They are given as two separate videos: first video A, then video B. Watch both
completely, frame by frame where needed. Answer three questions:
1. STRUCTURE AND MOTION: which video follows the description's structure and motion better? Judge only where each described
thing is, how it moves (path, direction, speed), when and in what order things happen, which way things turn and face, what is
in front of or behind what, hidden things coming back, and how the camera moves.
2. MOTION REALISM GIVEN THE PROMPT: which video makes the requested motion more convincing? The description may ask for effects
or for physics that do not happen in reality (a waterfall flowing upward, time reversed or frozen, a magic or VFX effect, slow
motion): doing exactly what is asked is NOT unrealistic. Judge whether the requested motions, effects and contacts look
believable, continuous and coherent, with things keeping their shape and identity. A video that avoids, weakens or replaces the
requested motion or effect is less convincing, however natural it looks. 
3. Which video follows the CRITICAL INSTRUCTION better? Judge only that instruction.
Things the description does not mention do not count. Both videos may be imperfect: choose the closer one. Every answer must be
"A" or "B"; there is no tie.
Return JSON only: {"q1": "A|B", "q1_reason": "one sentence", "q2": "A|B", "q2_reason": "one sentence", "q3": "A|B",
"q3_reason": "one sentence"}

[user message]  <video A> <video B>
DESCRIPTION both videos were made from: {prompt}    CRITICAL INSTRUCTION: {critical instruction}
\end{verbatim}}
\vspace{-0.8em}
\captionof{figure}{\textbf{VLM judge prompt for realistic scenes.} Evaluates Structure, Realism, and primary Instruction following (Table~3).}
\label{fig:prompt-real}

\vspace{0.7em}
{\fontsize{6.1}{7.0}\selectfont
\begin{verbatim}
You are an expert motion designer in a user study. You first see the REFERENCE: the original motion-graphics video a detailed
DESCRIPTION was written from. Then you see two attempts, A and B, made by two controllable video generators from that
description alone, without seeing the reference. Watch all three completely, frame by frame where needed. Answer three questions:
1. STRUCTURE AND MOTION: which attempt is closer to the reference in structure and motion? Compare which elements are there and
where, how each one animates (path, direction, scale, rotation, reveal, transition), in what order things enter, move and leave,
what is layered in front of what, and how the camera moves. only the ORDER of events counts (what comes before what).
2. MOTION-GRAPHICS QUALITY: which attempt is closer to the reference as a piece of motion graphics? Compare the typography (the
given text, legible and spelled right), crisp shapes, the layout and its balance, the smoothness of the animation, and elements
keeping their shape and identity; flicker, smearing, morphing or garbled text count against an attempt.
3. Which attempt follows the CRITICAL INSTRUCTION better, as the reference shows it?
Before answering, go through the elements the description lists, one by one: for each, note which attempt shows it animating
more like the reference (where it is, how it moves, enters or leaves, in what order relative to the others, and what it is in
front of; not the exact time), "A", "B" or "neither". Base question 1 on the count of these elements, and question 3 on the
elements the critical instruction names. Neither attempt can copy the reference exactly: choose the closer one. Every answer
must be "A" or "B"; no tie.
Return JSON only: {"elements": [{"element": "name", "closer": "A|B|neither"}], "q1": "A|B", "q1_reason": "one sentence",
"q2": "A|B", "q2_reason": "one sentence", "q3": "A|B", "q3_reason": "one sentence"}
\end{verbatim}}
\vspace{-0.8em}
\captionof{figure}{\textbf{VLM judge prompt for motion graphics.} Compares two candidate generations against the ground-truth reference render (\Cref{tab:preference-mg}).}
\label{fig:prompt-mg}

\vspace{0.7em}
{\fontsize{6.1}{7.0}\selectfont
\begin{verbatim}
You compare two control videos made for the same scene PLAN. A control video draws each entity of the scene as a translucent
box in that entity's own colour (the plan lists the colours); a box drawn over another is in front (a thin black outline
separates a nearer box from a farther one where they cross). Glyphs inside a box: a white line or hand shows its rotation (it
turns when the thing rolls or spins); an arrow shows the way the thing faces; a filled disc with a dark dot means it faces the
camera, a hollow ring with a cross means it faces away, and a dashed arrow points away from the camera. As the camera moves
around a thing, these facing glyphs change accordingly. Facing glyphs are relative to the camera: a thing that passes a camera
turning from a fixed spot to follow it first faces the camera, then sideways, then away, and that is correct. A grid, when
present, is the ground plane seen by the camera and moves with it. A video model will later turn the control video into a
real-looking video, so the control video must already show what a real camera would film.
Work in three steps.
1. From the plan, write down its requirements: every key staging event with its time (who does what, when); every interaction
(a struck body starts to move only when it is touched and moves away from what hit it; solid bodies never pass through each
other); gravity and materials (falling things speed up, bounces get lower, glass breaks into pieces, rubber bounces, heavy
things barely bounce, light things drift); time effects (freeze, slow motion, rewind, loop) where the plan asks for them; and
the camera (when the camera moves, everything that stands still must move together as one rigid scene filmed by one moving
camera: nearer things shift more than farther ones and nothing slides on its own).
2. For each requirement, watch both videos closely and decide whether video A meets it and whether video B meets it. Boxes can
be small when the camera is far away: look closely before deciding. Boxes are the bounding boxes of bodies of any shape, so at
the moment of a contact they may overlap a little: that is a touch. Two bodies pass through each other only if one ends up on
the far side of the other without bouncing off, or if they keep overlapping for many frames.
3. The winner is the video that meets more of the requirements, the physical and camera ones counting at least as much as the
timing ones. Answer "tie" only if both meet the same requirements equally well.
Judge motion, timing, contacts and camera only, never the colours, box sizes or drawing style.
Return JSON only: {"requirements": [{"text": "...", "A": true | false, "B": true | false}], "winner": "A" | "B" | "tie",
"confidence": 1-5, "why": "one or two sentences"}
\end{verbatim}}
\vspace{-0.8em}
\captionof{figure}{\textbf{VLM judge prompt for control-video authoring.} Compares two compiled control videos against the scene plan (Table~4).}
\label{fig:prompt-authoring}
}

\twocolumn
\raggedbottom
\phantomsection\label{supp:refs}
\makeatletter
\ifnum\value{NAT@ctr}>0\relax
{\small
\newcommand{\supp@lbibitem}[2][]{\stepcounter{NAT@ctr}\item[\@biblabel{\the\c@NAT@ctr}\hfill]\ignorespaces}
\IfFileExists{\jobname.bbl}{%
  \setcounter{NAT@ctr}{0}%
  \let\@lbibitem\supp@lbibitem
  \def\bibitem{\@ifnextchar[\supp@lbibitem{\stepcounter{NAT@ctr}\item[\@biblabel{\the\c@NAT@ctr}\hfill]\ignorespaces\@gobble}}%

}{}
}
\fi
\makeatother

\end{document}